\documentclass{article}

\PassOptionsToPackage{table}{xcolor}
\usepackage{microtype}
\usepackage{graphicx}
\usepackage{subcaption}
\usepackage{booktabs}
\usepackage{hyperref}

\usepackage[preprint]{icml2027}
\usepackage[T1]{fontenc}
\usepackage{amsmath}
\usepackage{amssymb}
\usepackage{enumitem}
\usepackage{inconsolata}
\usepackage{multirow}
\usepackage[most]{tcolorbox}
\usepackage{amsmath, amssymb, amsthm}
\theoremstyle{plain}
\newtheorem{theorem}{Theorem}[section]
\newtheorem{proposition}[theorem]{Proposition}
\newtheorem{corollary}[theorem]{Corollary}
\newtheorem{lemma}[theorem]{Lemma}
\usepackage{hyperref}

\usepackage{algorithm}
\usepackage{algorithmic}
\theoremstyle{definition}

\newtheorem{assumption}[theorem]{Assumption}

\theoremstyle{remark}
\newtheorem{remark}[theorem]{Remark}

\definecolor{c1frame}{HTML}{2A7B6F}
\definecolor{c1back}{HTML}{F4FAF8}
\definecolor{c2frame}{HTML}{3C5488}
\definecolor{c2back}{HTML}{F4F6FB}
\definecolor{advred}{HTML}{C0392B}
\definecolor{subbox}{HTML}{FFFFFF}

\icmltitlerunning{The Price of Decoupling Recommendation and Exploration in Hybrid Policy Identification}

\begin{document}

\twocolumn[
  \icmltitle{The Price of Decoupling Recommendation and Exploration in Hybrid Policy Identification}

  \begin{icmlauthorlist}
    \icmlauthor{Kaixiang Wang}{sjtu}
    \icmlauthor{Zhaojiacheng Zhou}{sjtu}
    \icmlauthor{Junjie Li}{sjtu}
    \icmlauthor{Jiong Lou}{sjtu}
    \icmlauthor{Jie Li}{sjtu}
  \end{icmlauthorlist}

  \icmlaffiliation{sjtu}{Shanghai Jiao Tong University, Shanghai, China}

  \icmlcorrespondingauthor{Jie Li}{lijiecs@sjtu.edu.cn}

  \vskip 0.3in
]

\printAffiliationsAndNotice{}

\begin{abstract}
In fixed-confidence ($\delta$) $\epsilon$-optimal policy identification, selecting a recommendation endogenously determines which alternatives must be refuted. Given $n$ free offline trajectories, standard two-stage methods commit to an offline-favored policy before online certification. Near the certification boundary $n = \lfloor L/I + \kappa\sqrt{L} \rfloor$ ($L = \log(1/\delta)$, offline rate $I$), where stochastic log-likelihood deficits dominate, we establish the exact $\sqrt{L}$-scale online episode complexity for horizon-$H$ partially covered tabular MDPs over the randomized Markov policy simplex. Through covered-face transport, zero-cost policy shifts reallocate historical evidence across failure branches, and residual-direction duality characterizes the optimal joint limit $c_J$. Preserving asymptotic offline-score optimality (\textsc{AF}) incurs a universal \emph{price of decoupling} $1 \le c_{\mathrm{AF}}/c_J \le \bar{d}/I \le H\log(1/p_{\min})/I$ (for minimum transition probability $p_{\min}$), which simplifies to $d_*/d_{\mathrm{bal}}$ under a single residual direction. We prove this ceiling is independently sharp in $\Theta(1/I)$ and $\Theta(H)$, and design parameter-free \textsc{AS-U-MIR} algorithms that match the optimal limits. Across $55{,}500$ certified trajectories, experiments confirm theoretical convergence and uncover a negative-transfer paradox: partial offline data inflates decoupled costs over $10\times$, while joint learning improves monotonically.
\end{abstract}

\section{Introduction}
\label{sec:intro}

Hybrid policy identification seeks an $\epsilon$-optimal policy with error probability at most $\delta$, combining $n$ free offline trajectories from a fixed behavior policy with paid online episodes in an unknown Markov decision process (MDP). Unlike pure offline reinforcement learning (RL), online interaction closes coverage gaps \citep{jin2021pessimism,rashidinejad2021bridging}. Unlike pure online exploration, logged trajectories supply stochastic likelihood evidence upfront, and only added episodes incur cost \citep{kaufmann2016complexity,garivier2016optimal,almarjani2021navigating}. Because any $\epsilon$-optimal policy is valid, an algorithm adaptively chooses both exploration policies and its final recommendation, endogenously deciding which alternative environments to refute. While hybrid methods exploit offline logs to accelerate learning \citep{song2023hybrid,wagenmaker2023leveraging,li2023reward}, two-stage pipelines typically decouple the task by committing to an offline-favored policy before certification. Testing whether decoupling is optimal requires comparing coupled and decoupled rules under the same $(\epsilon,\delta)$-PAC guarantee, partial-coverage log, and episodic model.

Existing theory leaves a sharp gap at the offline certification boundary. With $L = \log(1/\delta)$ and optimal offline rate $I$, first-order analyses replace realized log-likelihoods with expectations and predict zero online cost once $n \approx L/I$, missing the exact $\sqrt{L}$-scale online complexity driven by historical fluctuations in the critical window $n = \lfloor L/I + \kappa\sqrt{L} \rfloor$. Prior work spans three disjoint regimes: hybrid RL coverage bounds are minimax or up-to-constant \citep{wagenmaker2023leveraging,li2023reward,wu2026unified}; pure-online multi-answer and MDP identification operate at the $\Theta(L)$ scale without historical deficits \citep{degenne2019pure,poiani2026pure,kone2026optimal}; and offline-aided best-arm or sequential-testing studies fix a discrete answer without continuous policy adjustment \citep{agrawal2023optimal,bandyopadhyay2025optimal,liu2026sequential}. Characterizing this continuous-policy critical window faces two structural barriers: under partial coverage, worst-case unvisited transitions lie on domain boundaries where interior KKT curvature fails; and lower bounds against decoupled rules cannot apply change-of-measure to data-dependent alternatives when algorithms adaptively explore and revise recommendations post-hoc while preserving offline scores.

We introduce \emph{covered-face transport geometry} to overcome these obstacles within a randomized oracle $Q$ built on realized historical log-likelihoods in horizon-$H$ partially covered tabular MDPs over the randomized Markov policy simplex $\mathcal{W} = \prod_{h,s}\Delta(\mathcal{A}_{h,s})$. Transporting active boundary alternatives strictly along covered parameter faces yields exact first-order evidence gradients $\Gamma$ without uncovered-direction curvature. In the critical window $n = \lfloor L/I + \kappa\sqrt{L} \rfloor$, a $\Theta(\sqrt{L}/n)$ policy perturbation $v$ in the tangent cone $\mathcal{T}$ reallocates $\Theta(\sqrt{L})$ historical evidence at zero online cost, coupling with achievable occupancy flows $\omega \in \mathcal{M}(P)$ via the signed constraint $tK(\omega) + \Gamma v \ge z$. Polar-cone dualization isolates residual directions $\mathcal{R}$ unabsorbable by policy adjustment: joint design attains $c_J = \mathbb{E}[\max_{r\in\mathcal{R}}[r^\top z]_+/d(r)]$, whereas preserving asymptotic offline-score optimality (\textsc{AF})---even allowing adaptive exploration and post-hoc revisions---incurs the universal \emph{price of decoupling} $1 \le c_{\mathrm{AF}}/c_J \le \bar{d}/I \le H\log(1/p_{\min})/I$ (exact as $d_*/d_{\mathrm{bal}}$ under a single residual direction).

Two questions follow: is the ceiling $H\log(1/p_{\min})/I$ tight independently in both $1/I$ and $H$, and can parameter-free $(\epsilon,\delta)$-PAC algorithms match these limits without knowing the true model, $I$, $\kappa$, or minimum state reachability? We answer both affirmatively. Within a fixed compact box and tolerance, a zero-coverage two-arm family drives $c_{\mathrm{AF}}/c_J = d_*/I_\eta = \Theta(\eta^{-2})$ to diverge with bounded $c_J$, while a fixed-$I$ multi-step chain achieves $\Theta(H)$ amplification. Algorithmically, \textsc{AS-U-MIR} and its offline-locked variant combine row-wise $\operatorname{Dirichlet}(\mathbf{1})$ mixture martingales \citep{howard2020time,kaufmann2021mixture}, visitation-weighted optimistic Bellman pilot exploration, and conservative occupancy pushforward with non-increasing-deadline replanning to match optimal limits under identical sampling permissions and error budgets.

Our main contributions are threefold:
\begin{enumerate}[leftmargin=1.8em,itemsep=1pt,topsep=2pt]
    \item \textbf{General critical information geometry and decoupling ceiling.} Via covered-face transport, strictified grids, and stopped martingales, we establish the exact $\sqrt{L}$-scale online complexity for partially covered tabular MDPs (extending to compact continuous active sets) and prove the universal ceiling $1 \le c_{\mathrm{AF}}/c_J \le \bar{d}/I \le H\log(1/p_{\min})/I$, which simplifies to $d_*/d_{\mathrm{bal}}$ under a single residual direction (Theorem~\ref{thm:main}).
    \item \textbf{Dual sharpness and parameter-free matching algorithms.} We prove independent tightness of the ceiling in $\Theta(1/I)$ (fixed-box two-arm family) and $\Theta(H)$ (fixed-$I$ multi-step chain; Theorem~\ref{thm:sharpness}), and show that \textsc{AS-U-MIR} and its \textsc{AF}-compliant locked variant match optimal limits without true-model inputs or $A^H$ pilot overhead (Proposition~\ref{prop:upper}).
    \item \textbf{Numerical verification and negative-transfer paradox.} Across $55{,}500$ 128-bit MPFR-certified trajectories with zero errors on the minimal separation family, experiments confirm asymptotic convergence, \textsc{AF} deficit equalization, twin-environment robustness, and a $13.9\times$ negative-transfer jump under partial offline logs (Section~\ref{sec:experiments}, Appendix~\ref{app:exp_details}).
\end{enumerate}
\section{Related Work}
\label{sec:related}

Table~\ref{tab:related_comparison} positions our results against the closest existing theoretical frameworks; a more detailed theorem-level comparison appears in Appendix~\ref{app:lim_lit}.

\begin{table*}[t]
\centering
\caption{Comparison of online sample-complexity guarantees in pure-exploration and hybrid RL. Our results establish exact $\sqrt{L}$-scale critical-window complexity and the decoupling price over $\mathcal{W}=\prod_{h,s}\Delta(\mathcal{A}_{h,s})$ (theorem-level audit in Appendix~\ref{app:lim_lit}).}
\label{tab:related_comparison}
\vspace{2pt}
\small
\setlength{\tabcolsep}{4.5pt}
\resizebox{\textwidth}{!}{%
\begin{tabular}{@{}llll@{}}
\toprule
\multicolumn{4}{@{}l}{\textbf{Prior pure-exploration and hybrid RL results}} \\
\midrule
Result & Complexity / Theoretical Contribution & Setting \& Algorithm Class & Reference \\
\midrule
Upper \& lower & Exact $\Theta(L)$ via joint answer--allocation KL design & Pure-online multi-/infinite-answer bandits & \citealp{degenne2019pure,poiani2026pure} \\
Upper \& lower & Instance-optimal $\Theta(L)$ episodic BPI & Pure-online tabular MDPs & \citealp{kone2026optimal} \\
Upper \& lower & Joint coverage bounds (high-prob.\ / minimax, up-to-const.) & Hybrid $\epsilon$-optimal RL; partial coverage & \citealp{wagenmaker2023leveraging} \\
Upper & Unified hybrid bounds under shifted dynamics (non-exact) & Hybrid tabular MDPs; shifted offline data & \citealp{wu2026unified} \\
Upper \& lower & Exact $\Theta(L)$ online cost via offline--online KL allocation & Unique-arm BAI with free offline logs & \citealp{agrawal2023optimal} \\
Boundary noise & Zero-sampling boundary noise \& top-two analysis & Unique-arm BAI with free logs (fixed answer) & \citealp{bandyopadhyay2025optimal} \\
\midrule
\multicolumn{4}{@{}l}{\textbf{This work: Critical-window hybrid policy identification in partially covered tabular MDPs ($n = \lfloor L/I + \kappa\sqrt{L}\rfloor$, $\mathcal{W} = \prod_{h,s}\Delta(\mathcal{A}_{h,s})$)}} \\
\midrule
\textbf{General lower \& dual} & $c_J = \mathbb{E}[\max_{r\in\mathcal{R}}[r^\top z]_+/d(r)]$; $1 \le c_{\mathrm{AF}}/c_J \le \bar{d}/I \le H\log(1/p_{\min})/I$ & All globally $(\epsilon,\delta)$-PAC \& \textsc{AF} rules (BPC-F) & Thm.~\ref{thm:main} \\
\textbf{SR \& dual sharpness} & Exact $c_J = m_\kappa/d_*$, $c_{\mathrm{AF}} = m_\kappa/d_{\mathrm{bal}}$; tight in $\Theta(1/I)=\Theta(\eta^{-2})$ and $\Theta(H)$ & Single residual direction; fixed box \& $H$-step chain & Thms.~\ref{thm:main}, \ref{thm:sharpness} \\
\textbf{New upper} & Matching $c_J$ and \textsc{AF} ceiling (exact under SR); global $(\epsilon,\delta)$-PAC & Parameter-free \textsc{AS-U-MIR} \& locked variant & Prop.~\ref{prop:upper}; Alg.~\ref{alg:as_u_mir} \\
\bottomrule
\end{tabular}}
\vspace{-4pt}
\end{table*}

\paragraph{Offline-aided pure exploration and sequential testing.}
Active hypothesis testing traces back to \citet{chernoff1959sequential} and controlled multihypothesis sensing \citep{nitinawarat2013controlled}, with recent second-order asymptotics capturing Gaussian fluctuations across fixed testing streams \citep{liu2026sequential}. In bandits with free historical logs, \citet{agrawal2023optimal} establish first-order expected sample complexity via joint offline--online KL allocation, while subsequent works address biased or heterogeneous offline sources \citep{yang2025best,he2025learning} and boundary noise near the zero-sampling threshold \citep{bandyopadhyay2025optimal}. Because these studies target a unique optimal arm or fixed discrete hypotheses, the recommendation space lacks continuous tangent directions, so neither zero-cost evidence reallocation nor a decoupling gap arises.

\paragraph{Hybrid RL and partial offline coverage.}
Pure offline RL addresses incomplete coverage via pessimism \citep{jin2021pessimism,rashidinejad2021bridging,uehara2022pessimistic}, whereas offline-to-online pipelines use logged trajectories to accelerate fine-tuning empirically \citep{ball2023efficient,nakamoto2023calql} and theoretically \citep{xie2021policy,song2023hybrid,tan2024hybrid}. For instance-dependent hybrid exploration, \citet{wagenmaker2023leveraging} formulate joint offline--online coverage complexity in linear MDPs, and \citet{wu2026unified} unify shifted-dynamics tabular hybrid learning (see also \citealp{li2023reward}). While these works establish polynomial coverage gains under partial coverage, they yield minimax or up-to-constant high-probability bounds rather than exact $\sqrt{L}$-scale critical-window constants, and do not quantify the cost of committing to an offline-selected policy before certification.

\paragraph{Multi-answer pure exploration and MDP policy identification.}
Building on fixed-confidence bandit lower bounds \citep{kaufmann2016complexity,garivier2016optimal}, subsequent work shows that endogenous answer selection strictly reduces sample complexity in multiple-answer \citep{degenne2019pure,katzsamuels2020true}, $\epsilon$-best-answer \citep{jourdan2022choosing}, infinite-answer \citep{poiani2026pure}, and structured cost-aware or post-action-context settings \citep{wang2021fast,wu2025cost,chen2025optimal,shahverdikondori2026pure}. Parallel advances in tabular MDP best-policy identification characterize navigation-constrained visitation-flow complexities \citep{almarjani2021navigating,menard2021fast,wagenmaker2022beyond,tirinzoni2022near,kone2026optimal,lazzaro2026nonasymptotic,essakine2026tight}. However, these purely online $\Theta(L)$-scale frameworks do not capture how realized historical deficits couple with covered-face transport under partial coverage to produce an unbounded decoupling penalty.

\paragraph{Algorithmic primitives.}
Our sequential certification and planning use time-uniform mixture martingales \citep{howard2020time,kaufmann2021mixture}. We combine row-wise $\operatorname{Dirichlet}(\mathbf{1})$ predictive certificates, visitation-weighted optimistic Bellman pilot exploration, and conservative occupancy-flow replanning with an independent fallback to match optimal critical-window limits without knowing true transitions, $I$, $\kappa$, or minimum reachability.

\section{Problem Formulation}
\label{sec:setting}

 This section We define the MDP model, PAC, and \textsc{AF}.

\subsection{Model, Occupancy Flows, and Joint PAC}
\label{sec:model}

Consider a finite-horizon ($H$) tabular MDP with known initial distribution $\rho_0$, finite state spaces, known legal action sets $\mathcal{A}_{h,s}$, and known deterministic rewards $r_h(s,a) \in [0,1]$. The model class $\Theta$ is a product of compact polyhedral domains for each independent stage-state-action transition row $P_h(\cdot\mid s,a)$, sharing a known common support with minimum transition probability $p_{\min} > 0$ (known deterministic transitions and structurally unreachable rows are permitted). Write $P = P^\theta$ for the true model and $P^\lambda$ for an alternative ($\theta, \lambda \in \Theta$). Before online interaction, the learner receives a free dataset $D_n$ of $n$ i.i.d.\ complete trajectories generated under $P^\theta$ by a fixed, known, replayable behavior policy $b$; we do \emph{not} assume full offline coverage.

The deployment recommendation space is the randomized Markov product simplex $\mathcal{W} = \prod_{h,s}\Delta(\mathcal{A}_{h,s})$ (parameterized in free coordinates of its affine hull), evaluated by expected return $V_\lambda(w)$ from $\rho_0$, with optimal value $V_\lambda^* = \max_{a \in \Pi_{\mathrm{det}}} V_\lambda(a)$ over deterministic Markov policies $\Pi_{\mathrm{det}}$. For fixed tolerance $\epsilon > 0$, define the failure branches, strict failure set, and closed failure set by
\begin{equation}
\label{eq:failure_sets}
\begin{aligned}
f_a(w,\lambda) &= V_\lambda(a) - V_\lambda(w) - \epsilon \qquad (a \in \Pi_{\mathrm{det}}), \\
\mathcal{B}(w) &= \bigl\{\lambda \in \Theta : \exists\, a \in \Pi_{\mathrm{det}},\ f_a(w,\lambda) > 0\bigr\}, \\
\mathcal{B}_0(w) &= \bigl\{\lambda \in \Theta : \exists\, a \in \Pi_{\mathrm{det}},\ f_a(w,\lambda) \ge 0\bigr\}.
\end{aligned}
\end{equation}
Thus $\lambda \notin \mathcal{B}(w)$ iff $V_\lambda^* - V_\lambda(w) \le \epsilon$, so exact $\epsilon$-gap policies remain valid.

Each online episode~$t \ge 1$ executes an arbitrary history-dependent randomized policy from $\rho_0$ at unit cost (no generative model or mid-episode resets), with fresh environment randomness independent of $D_n$. Let $\mathcal{F}_t$ be the episode-boundary filtration generated by $D_n$, online episodes $1,\dots,t$, and private randomness used through episode~$t$. Given integer $n \ge 0$ and $\delta \in (0, 1/2)$, an algorithm must stop at an $\mathcal{F}_t$-stopping time $\tau \ge 0$ (allowing $\tau = 0$) that is almost surely finite under every $\lambda \in \Theta$, and output an $\mathcal{F}_\tau$-measurable $\widehat{w} \in \mathcal{W}$ satisfying the joint $(\epsilon, \delta)$-PAC guarantee
\begin{equation}
\label{eq:joint_pac}
\forall \lambda \in \Theta: \qquad \mathbb{P}_\lambda\big(\lambda \in \mathcal{B}(\widehat{w})\big) \le \delta,
\end{equation}
integrated jointly over $D_n$, online episodes, and private randomness (unconditional on $D_n$), with the \emph{same} fixed input $n$ and algorithm evaluated across all $\lambda \in \Theta$. Online cost is $\mathbb{E}_\theta[\tau]$; algorithms receive neither $\theta$ nor instance-specific constants.

Under $P = P^\theta$, the achievable occupancy-flow polytope $\mathcal{M}(P)$ consists of all stage-state-action measures $\omega \ge 0$ satisfying $\sum_a \omega_1(s,a) = \rho_0(s)$ and $\sum_a \omega_{h+1}(s,a) = \sum_{s',a'} \omega_h(s',a') P_h(s\mid s',a')$ ($h < H$). Every episodic exploration policy induces $\omega \in \mathcal{M}(P)$ (including the offline occupancy $\omega_b^P$), and conversely normalizing $\pi_h(a\mid s) = \omega_h(s,a)/\sum_{a'}\omega_h(s,a')$ realizes $\omega$ under $P$. By the trajectory KL chain rule,
\begin{equation}
\label{eq:kl_flow}
D_\omega(\theta,\lambda) = \sum_{h,s,a} \omega_h(s,a)\,\operatorname{KL}\!\big(P_h^\theta(\cdot\mid s,a)\,\Vert\,P_h^\lambda(\cdot\mid s,a)\big),
\end{equation}
with offline rate $D_b := D_{\omega_b^P}$. Common positive support ensures per-step KL and log-likelihood ratios are bounded by $B_0 := \log(1/p_{\min})$ (at most $H B_0$ per episode). Define the realized historical log-likelihood ratio, population offline rate, and realized offline score by
\begin{equation}
\label{eq:offline_scores}
\begin{aligned}
Z_n^\theta(\lambda) &= \log\frac{P_\theta^b(D_n)}{P_\lambda^b(D_n)}, \\
J(w) = \inf_{\lambda \in \mathcal{B}(w)} D_b(\theta,\lambda), &\qquad M_n(w) = \inf_{\lambda \in \mathcal{B}(w)} Z_n^\theta(\lambda),
\end{aligned}
\end{equation}
and set $I = \max_{w \in \mathcal{W}} J(w)$. We study non-trivial instances with $0 < I < \infty$ (with $\inf \varnothing = +\infty$, ensuring $\mathcal{B}(w) \neq \varnothing$ for all $w$). Openness of strict failure makes $J$ and $M_n$ upper semicontinuous on compact $\mathcal{W}$, so maxima are attained. Under a fixed measurable tie-breaking rule, let $w_{\mathrm{off}} \in \arg\max_{w \in \mathcal{W}} M_n(w)$, which is computable without knowing $\theta$ because $\log P_\theta^b(D_n)$ is a common additive constant across all $(w,\lambda)$.

\subsection{Critical Window, \textsc{AF}, and \textsc{BPC-F}}
\label{sec:critical_af}

Fix a true model $\theta \in \Theta$ and critical offset $\kappa \in \mathbb{R}$. Letting $L = \log(1/\delta)$, we scale the offline log along the certification boundary as
\begin{equation}
\label{eq:critical_window}
n = \big\lfloor L/I + \kappa\sqrt{L} \big\rfloor,
\end{equation}
taking $\delta \downarrow 0$ ($O_\theta, o_\theta$ constants may depend on $(\theta, \kappa)$). Define the pointwise optimal expected online cost
\begin{equation}
\label{eq:t_star}
T^*(\theta, n, \epsilon, \delta) = \inf_{\mathsf{A}\text{ satisfying \eqref{eq:joint_pac}}} \mathbb{E}_\theta[\tau_{\mathsf{A}}],
\end{equation}
over all globally $(\epsilon,\delta)$-PAC algorithms $\mathsf{A}$, with critical coefficient $c_J = \lim_{\delta \downarrow 0} T^*/\sqrt{L}$ (existence proved in Theorem~\ref{thm:main}). To quantify the cost of preserving offline certification optimality without freezing the recommendation, let \textsc{AF} (\emph{asymptotically offline-score optimal}) be the class of sequences $\{\mathsf{A}_\delta\}$ satisfying \eqref{eq:joint_pac} uniformly over $\Theta$ such that, at the fixed target $\theta$ along \eqref{eq:critical_window},
\begin{equation}
\label{eq:af_def}
\Delta_n := M_n(w_{\mathrm{off}}) - M_n(\widehat{w}) \ge 0, \qquad \frac{\Delta_n}{\sqrt{L}} \xrightarrow{\mathbb{P}_\theta} 0.
\end{equation}
Members of \textsc{AF} allow arbitrary adaptive exploration, post-hoc recommendation revisions, and vanishing-probability fallback. Its optimal critical coefficient is defined over sequences by
\begin{equation}
\label{eq:c_af}
c_{\mathrm{AF}} = \inf_{\{\mathsf{A}_\delta\} \in \textsc{AF}} \liminf_{\delta \downarrow 0} \frac{\mathbb{E}_\theta[\tau_{\mathsf{A}_\delta}]}{\sqrt{L}}.
\end{equation}

Because common support and fixed $b$ make the set of rows with positive offline visitation independent of $\lambda \in \Theta$, partition the unknown transition rows as $\lambda = (c, u)$ into offline-covered ($c$) and uncovered ($u$) rows; then $D_b(\theta, (c,u)) =: D(c)$ depends only on $c$, is convex and smooth, and satisfies $D(c_\theta) = 0$.

\begin{assumption}[Finite-Active Covered-Face Regularity, \textsc{BPC-F}]
\label{assump:bpcf}
At the true model $\theta \in \Theta$ with $0 < I < \infty$:
\begin{enumerate}[leftmargin=1.6em,itemsep=1pt,topsep=2pt]
    \item \emph{(Unique maximizer)} $w^*$ uniquely maximizes $J$ on $\mathcal{W}$, with polyhedral tangent cone $\mathcal{T} = T_{\mathcal{W}}(w^*)$.
    \item \emph{(Finite active boundary points and covered-face transport)} Let $I_0 := \min_{\lambda \in \mathcal{B}_0(w^*)} D(c)$ (without presupposing $I_0 = I$). There are finitely many branch-labeled minimizers $(a_j, c_j, u_j)$ ($j \in [J_0]$) attaining $I_0$. At each $(a_j, c_j, u_j)$, there exists a bidirectional direction $d_j$ in the minimal face of the covered parameter polytope containing $c_j$ such that $\partial_c f_{a_j}(w^*, c_j, u_j)\,d_j \neq 0$ (moving only $c$, not $u$), and $D, f_{a_j}$ have continuous bounded second derivatives locally.
    \item \emph{(First-order cusp)} With facewise multipliers $\mu_j \ge 0$ and evidence gradients $g_j = -\mu_j \nabla_w f_{a_j}(w^*, c_j, u_j)$ (Section~\ref{sec:main_theorem}), there exists $a_* > 0$ such that $\min_{j \in [J_0]} g_j^\top v \le -a_* \|v\|$ for all $v \in \mathcal{T}$.
\end{enumerate}
\end{assumption}

Crucially, Assumption~\ref{assump:bpcf} requires neither interiority of active alternatives $\lambda_j^* = (c_j, u_j)$ nor offline KL curvature along uncovered rows $u$; extension to compact continuous active sets is established in the appendix.
\section{Main Result and Information Geometry}
\label{sec:main_result}

 In this section we state our main complexity theorems and proof mechanism.

\begin{figure*}[t]
\centering
\includegraphics[width=0.9\textwidth]{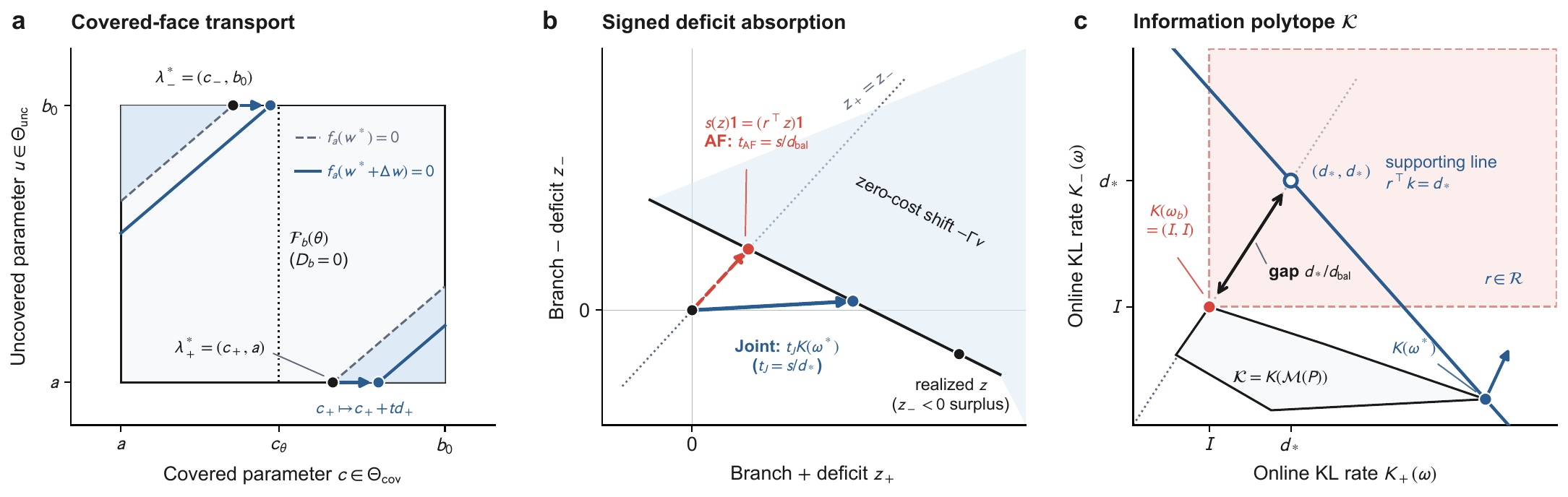}
\caption{Information geometry of the decoupling penalty. \textbf{(a)}~Covered-face transport in $\Theta = \Theta_{\mathrm{cov}} \times \Theta_{\mathrm{unc}}$: perturbing $w^*$ moves boundary alternatives $\lambda_+^*=(c_+,a)$ and $\lambda_-^*=(c_-,b_0)$ strictly along covered faces with $u \in \{a, b_0\}$ fixed. \textbf{(b)}~Deficit absorption $tK(\omega)+\Gamma v \ge z$: a zero-cost shift $-\Gamma v$ trades branch surplus ($z_-<0$) against deficit, so joint design stops along $K(\omega^*)$ at $t_J = s/d_*$, whereas \textsc{AF} is forced onto the equalized target $s(z)\mathbf{1}=(r^\top z)\mathbf{1}$ at $t_{\mathrm{AF}} = s/d_{\mathrm{bal}}$. \textbf{(c)}~KL polytope $\mathcal{K}$: $K_1 = (I, I)$ caps the balanced rate at $d_{\mathrm{bal}} = I$, while the supporting hyperplane $r^\top k = d_*$ yields the ratio $d_*/d_{\mathrm{bal}}$.}
\label{fig:geometry}
\vspace{-4pt}
\end{figure*}

\subsection{General Critical Complexity and Residual Duality}
\label{sec:main_theorem}

Under Assumption~\ref{assump:bpcf}, let $\lambda_j^* = (c_j, u_j)$ ($j \in [J_0]$) be the active boundary alternatives, $K_j(\omega) = D_\omega(\theta, \lambda_j^*)$ their episodic KL rates under $\omega \in \mathcal{M}(P)$, and $\Gamma \in \mathbb{R}^{J_0 \times d}$ the matrix with rows $g_j^\top$ in free coordinates of $\operatorname{aff}\mathcal{W}$ ($d = \dim\operatorname{aff}\mathcal{W}$). Let $X \in \mathbb{R}^{J_0}$ be the single-trajectory historical log-likelihood ratio vector at $(\lambda_j^*)_{j=1}^{J_0}$. As proved below, $I_0 = I$ and $\mathbb{E}_\theta[X] = I\mathbf{1}$, so $K(\omega_b^P) = I\mathbf{1}$. Draw $G \sim \mathcal{N}(0, \operatorname{Cov}_\theta(X)/I)$ and define the Gaussian and realized deficits $z = -\kappa I\mathbf{1} - G$ and $z_L = (L\mathbf{1} - (Z_n^\theta(\lambda_j^*))_j)/\sqrt{L}$.

Rescaling policy perturbations as $v = n(w - w^*)/\sqrt{L} \in \mathcal{T}$ and online episode budgets as $t \ge 0$ (in $\sqrt{L}$ units) yields the local signed programs
\begin{equation}
\label{eq:local_lp}
\begin{aligned}
\mathcal{H}(z, v) &= \min_{t \ge 0,\,\omega \in \mathcal{M}(P)} \bigl\{t : t K(\omega) + \Gamma v \ge z\bigr\}, \\
\mathcal{C}(z) &= \min_{v \in \mathcal{T}} \mathcal{H}(z, v), \quad s(z) = \min_{v \in \mathcal{T}} \max_{j \in [J_0]} (z_j - g_j^\top v).
\end{aligned}
\end{equation}
With polar cone $\mathcal{T}^\circ = \{a : a^\top v \le 0\ \forall v \in \mathcal{T}\}$, define the normalized residual directions and achievable rates
\begin{equation}
\label{eq:rates}
\begin{aligned}
\mathcal{R} &= \bigl\{r \in \Delta_{J_0} : \Gamma^\top r \in \mathcal{T}^\circ\bigr\}, \\
d(r) &= \max_{\omega \in \mathcal{M}(P)} r^\top K(\omega), \qquad \bar{d} = \max_{r \in \mathcal{R}} d(r),
\end{aligned}
\end{equation}
where $K(\omega_b^P) = I\mathbf{1}$ implies $I \le d(r) \le H B_0$ for every $r \in \mathcal{R}$.

\begin{theorem}[General Critical Complexity and Decoupling Ceiling]
\label{thm:main}
Under Section~\ref{sec:model} and Assumption~\ref{assump:bpcf} (\textsc{BPC-F}), for every fixed $\kappa \in \mathbb{R}$ along $n = \lfloor L/I + \kappa\sqrt{L} \rfloor$ as $\delta \downarrow 0$:
\begin{enumerate}[leftmargin=1.6em,itemsep=1pt,topsep=2pt]
\item \emph{(Joint complexity and residual duality)} The optimal joint critical coefficient exists and satisfies
\begin{equation}
\label{eq:main_coeffs}
c_J = \lim_{\delta \downarrow 0} \frac{T^*}{\sqrt{L}} = \mathbb{E}[\mathcal{C}(z)],
\quad
\mathcal{C}(z) = \max_{r \in \mathcal{R}} \frac{[r^\top z]_+}{d(r)},
\end{equation}
with $s(z) = \max_{r \in \mathcal{R}} r^\top z$.
\item \emph{(Universal price of decoupling)} The optimal \textsc{AF} critical coefficient obeys $c_J \le c_{\mathrm{AF}} \le \mathbb{E}[[s(z)]_+]/I$ (with $c_{\mathrm{AF}} = 0$ if $c_J = 0$), and whenever $c_J > 0$,
\begin{equation}
\label{eq:universal_ceiling}
1 \le \frac{c_{\mathrm{AF}}}{c_J} \le \frac{\bar{d}}{I} \le \frac{H\log(1/p_{\min})}{I}.
\end{equation}
\item \emph{(Single residual direction, \textsc{SR})} If $w^* \in \operatorname{ri}(\mathcal{W})$, $J_0 = d + 1$, $\operatorname{rank}(\Gamma) = d$, and the unique normalized left null vector $r \in \Delta_{J_0}$ ($\Gamma^\top r = 0$) satisfies $r > 0$, then with $d_* = d(r)$, $d_{\mathrm{bal}} = \max_{\omega \in \mathcal{M}(P)} \min_j K_j(\omega)$, and $m_\kappa = \mathbb{E}[(-\kappa I - r^\top G)_+]$,
\begin{equation}
\label{eq:sr_coeffs}
c_J = \frac{m_\kappa}{d_*}, \qquad c_{\mathrm{AF}} = \frac{m_\kappa}{d_{\mathrm{bal}}}.
\end{equation}
\end{enumerate}
Parameter-free sequential algorithms (\textsc{AS-U-MIR} and its offline-locked variant, Section~\ref{sec:algorithms}) match \eqref{eq:main_coeffs}, the ceiling in \eqref{eq:universal_ceiling}, and both limits in \eqref{eq:sr_coeffs} uniformly over $\Theta$ without knowing $(\theta, I, \kappa)$.
\end{theorem}

Theorem~\ref{thm:main} extends directly to compact continuous active sets $\mathcal{A}$ by replacing $\mathcal{R}$ with dual probability measures $\mu$ on $\mathcal{A}$ satisfying $\int g_\alpha\,d\mu \in \mathcal{T}^\circ$ (Appendix~\ref{app:continuous}).

\paragraph{Covered-face transport and first-order cusp.}
Moving each closed minimizer $\lambda_j^*$ along its covered-face direction $d_j$ yields strictly failing models arbitrarily close to $\lambda_j^*$, proving $I_0 = I$ and $f_{a_j}(w^*, \lambda_j^*) = 0$. Minimality of $D(c)$ on the minimal covered face $E_{c_j}$ gives a unique multiplier $\mu_j \ge 0$ with $\operatorname{proj}_{E_{c_j}}\nabla D(c_j) = \mu_j \operatorname{proj}_{E_{c_j}}\nabla_c f_{a_j}(w^*, \lambda_j^*)$. Perturbing $w = w^* + \Delta w$ transports $\lambda_j^*$ along $d_j$ by $-\nabla_w f_{a_j}^\top \Delta w / (\partial_c f_{a_j}\cdot d_j) + O(\|\Delta w\|^2)$ while fixing $u_j$ (Figure~\ref{fig:geometry}a), yielding exact evidence gradients $g_j = -\mu_j \nabla_w f_{a_j}(w^*, \lambda_j^*)$ and local expansion $J(w) = I + \min_j g_j^\top(w - w^*) + o(\|w - w^*\|) \le I - (a_*/2)\|w - w^*\|$.

\paragraph{Signed deficits and polar-cone duality.}
In \eqref{eq:local_lp}, the signed constraint $tK(\omega) + \Gamma v \ge z$ preserves branch surpluses ($z_j < 0$) so zero-cost shifts $-\Gamma v$ trade surplus against deficit before truncation. Conic LP duality over scaled flows $y = t\omega$ yields \eqref{eq:main_coeffs} and the sandwich $[s(z)]_+/\bar{d} \le \mathcal{C}(z) \le \mathcal{H}(z,v) \le [s(z)]_+/I$ for any offline-optimal shift $v \in \arg\min_{v'\in\mathcal{T}}\max_j(z_j - g_j^\top v')$. Under \textsc{SR}, $\mathcal{R} = \{r\}$ is a singleton and $\Gamma v_0(z) = z - (r^\top z)\mathbf{1}$ defines a unique equalizing shift $v_0(z)$ with sharp loss
\begin{equation}
\label{eq:exact_loss}
\max_{j \in [J_0]}(z_j - g_j^\top v) - s(z) \ge a_*\|v - v_0(z)\|.
\end{equation}
Preserving offline score optimality therefore forces the equalized target $s(z)\mathbf{1}$ at rate $d_{\mathrm{bal}}$, whereas joint design exploits the supporting hyperplane $r^\top k = d_*$ (Figure~\ref{fig:geometry}b--c).

\subsection{Dual Sharpness and Proof Mechanism}
\label{sec:proof_mech}

The ceiling \eqref{eq:universal_ceiling} is tight in both $1/I$ and $H$.

\begin{theorem}[Dual Sharpness in $1/I$ and $H$]
\label{thm:sharpness}
Fix $(a, b_0, \epsilon) = (1/10, 9/10, 1/10)$ ($p_{\min} = 1/10$) and let $d(x,y) = x\log\frac{x}{y} + (1-x)\log\frac{1-x}{1-y}$ be Bernoulli KL (Appendix~\ref{app:separation}).
\begin{enumerate}[leftmargin=1.6em,itemsep=1pt,topsep=2pt]
\item \emph{(Fixed-box $\Theta(1/I)$ divergence)} On the $H=2$ zero-coverage Bernoulli box $\Theta = [a, b_0]^2$ ($\mathcal{W} = [0,1]$, $b$ always selects action~$1$), set $w_0 = (1 + 1/\sqrt{2})/2$, $w_\eta = w_0 + \eta$, $c_+(w) = a + \epsilon/(1-w)$, $c_-(w) = b_0 - \epsilon/w$, and $\theta_\eta = (p_\eta, b_0 - \eta^2)$, where $p_\eta = \log\frac{1-c_-}{1-c_+} / (\log\frac{c_+}{c_-} + \log\frac{1-c_-}{1-c_+})$ equates $d(p_\eta, c_\pm(w_\eta)) =: I_\eta$. For all $\eta \in (0, \eta_0)$, \textsc{BPC-F} and \textsc{SR} hold with $d_{\mathrm{bal}} = I_\eta$ and $c_{\mathrm{AF}}/c_J = d_*/I_\eta = \bar{d}/I_\eta$. Fixing $(\eta, \kappa)$, taking $\delta \downarrow 0$, and then $\eta \downarrow 0$ yields
\begin{equation}
\label{eq:eta_asymp}
I_\eta \sim C_I \eta^2, \quad d_* \to d_0 > 0, \quad \operatorname{Var}(r^\top G) \to \frac{16}{9},
\end{equation}
\begin{equation}
\label{eq:unbounded_ratio}
\lim_{\eta \downarrow 0} \eta^2 \frac{c_{\mathrm{AF}}(\theta_\eta, \kappa)}{c_J(\theta_\eta, \kappa)} = \frac{d_0}{C_I} > 0,
\end{equation}
with $C_I = 256/17$, $r_+^0 = (3 - 2\sqrt{2})/6$, and $d_0 = r_+^0 (4/5)\log 9$ ($c_J \to 4/(3\sqrt{2\pi}\,d_0) \approx 10.58$, $\eta^2 c_{\mathrm{AF}} \to 0.0353$).
\item \emph{(Fixed-$I$ $\Theta(H)$ horizon amplification)} For any integer $m \ge 1$ and $H = 2m + 1$, consider $\Theta = [a, b_0]^{m+1}$ where root action~$1$ (covered by $b$) has one terminal $\operatorname{Ber}(c)$ reward in $\{0,1\}$ and root action~$2$ (uncovered) traverses $m$ independent $\operatorname{Ber}(u_i)$ transitions with reward $1/m$ or $0$ each. At $w^* = 6/7$, $p = \log(13/12)/\log(52/47)$, and $q_i = b_0$, \textsc{BPC-F} and \textsc{SR} hold with $m$-independent $I > 0$, $\operatorname{Var}(r^\top G) > 0$, $d_{\mathrm{bal}} = I$, and $d_* = \max\{I, m r_+ (4/5)\log 9\}$ (for unique \textsc{SR} weight $r = (r_+, 1 - r_+)^\top$). Fixing $(m, \kappa)$, taking $\delta \downarrow 0$, and then $m \to \infty$ gives
\begin{equation}
\label{eq:horizon_sharp}
\lim_{m \to \infty} \frac{1}{H}\frac{c_{\mathrm{AF}}}{c_J} = \frac{r_+(4/5)\log 9}{2I} > 0.
\end{equation}
\end{enumerate}
\end{theorem}

\begin{corollary}[Arbitrary Offline-Committed Recommendations]
\label{cor:twin_offline}
In Theorem~\ref{thm:sharpness}(1), pair $\theta_{\eta,\mathrm{U}} = (p_\eta, b_0 - \eta^2)$ with $\theta_{\eta,\mathrm{D}} = (p_\eta, a + \eta^2)$ (identical offline laws). For any $(\epsilon,\delta)$-PAC sequence $\{\mathsf{A}_\delta\}$ matching an arbitrary offline-measurable recommendation $\widetilde{w}_\delta(D_n, U_{\mathrm{off}})$ up to $n(\widehat{w} - \widetilde{w}_\delta)/\sqrt{L} \xrightarrow{\mathbb{P}_\theta} 0$ under both models---without assuming \textsc{AF}---and any $\eta \in (0, \eta_0)$, $\kappa \in \mathbb{R}$,
\begin{equation}
\label{eq:twin_lb}
\liminf_{\delta \downarrow 0}\frac{\max\big(\mathbb{E}_{\theta_{\eta,\mathrm{U}}}[\tau],\,\mathbb{E}_{\theta_{\eta,\mathrm{D}}}[\tau]\big)}{\sqrt{L}} \ge \frac{m_\kappa}{I_\eta},
\end{equation}
while \textsc{AS-U-MIR} attains limit $m_\kappa/d_*^{\mathrm{U}}$ as $\delta \downarrow 0$, which stays $O(1)$ as $\eta \downarrow 0$ (Appendix~\ref{app:sep_I}).
\end{corollary}

\paragraph{Proof mechanism for PAC lower bounds.}
The lower bounds avoid applying change-of-measure to random alternatives via three steps (Appendices~\ref{app:geometry}--\ref{app:lower_bound}). First, stopping-time change-of-measure on pre-fixed $\lambda \in \Theta$ gives $\mathbb{P}_\theta(\lambda \in \mathcal{B}(\widehat{w}),\, F_\tau^\theta(\lambda) < L - h) \le e^{-h}$ for the full-path log-likelihood ratio $F_\tau^\theta(\lambda)$; a finite outer cover enforces $\mathbb{P}_\theta(\widehat{w} \in U) \to 1$ whenever $\mathbb{E}_\theta[\tau] = O_\theta(\sqrt{L})$. Second, a pre-fixed $\xi_L$-net on $\Theta$ ($\xi_L = (n+L+2)^{-2}$), covered-face strictification, and Lipschitz transfer yield $F_\tau^\theta(\lambda) \ge L - O(\log L) - o_p(1)$ across all low-information closed alternatives failing $\widehat{w} \in U$ with probability $1 - O_\theta(L^{-5})$. Third, centering online counts gives a uniform stopped martingale $W_\tau(\lambda)$ with $\mathbb{E}_\theta[\sup_{\lambda\in\Theta}|W_\tau(\lambda)|] = O_\theta(L^{1/4})$, yielding the empirical constraint
\begin{equation}
\label{eq:emp_constraint}
\frac{1}{\sqrt{L}}\sum_{t=1}^{\tau} K(\omega_t) + \Gamma v_{\mathrm{out},n} \ge z_L - o_p(1)\mathbf{1}.
\end{equation}
Left-multiplying \eqref{eq:emp_constraint} by any $r \in \mathcal{R}$ yields $c_J \ge \mathbb{E}[\mathcal{C}(z)]$. Under \textsc{SR}, \eqref{eq:exact_loss} forces any \textsc{AF} sequence to obey $v_{\mathrm{out},n} = v_0(z_L) + o_p(1)$, equalizing all deficits in \eqref{eq:emp_constraint} to $s(z_L) + o_p(1)$; Cauchy--Schwarz with $\sup_L \mathbb{E}_\theta\|z_L\|^2 < \infty$ passes both bounds to expectations.

\section{Parameter-Free Matching Algorithms}
\label{sec:algorithms}

We construct parameter-free \textsc{AS-U-MIR} variants matching Theorem~\ref{thm:main} (proofs in Appendices~\ref{app:oracle}--\ref{app:algorithms}).

\subsection{Full-Sample Mixture Certification and PAC Safety}
\label{sec:cert_safety}

Both algorithms share the same certificate, pilot, confidence sets, replanning rule, fallback, and sampling permissions; they differ solely in the main-phase candidate set $\mathcal{W}_X$, set to $\mathcal{W}_J = \mathcal{W}$ for the joint rule and $\mathcal{W}_{\mathrm{AF}} = \{w_{\mathrm{off}}\}$ for the locked rule (computed from $D_n$ via \eqref{eq:offline_scores}).

For each unknown stage-state-action transition row $r = (h, s, a)$ with known support size $d_r$, the algorithm pools all offline, pilot, and main-phase transitions in chronological order into counts $(N_{r,o})$ ($N_r = \sum_o N_{r,o}$) and places an independent sequential $\operatorname{Dirichlet}(1,\dots,1)$ predictive kernel $\widetilde{P}_r(o) = (N_{r,o}+1)/(N_r + d_r)$ (known rows with $|\Theta_\iota|=1$ cancel identically). Its cumulative predictive probability is $\mathsf{M}_r = (d_r - 1)!\prod_o N_{r,o}! / (N_r + d_r - 1)!$. Define the full-sample mixture log-likelihood ratio at online episode~$t$ by
\begin{equation}
\label{eq:mix_lik}
S_t^{\mathrm{mix}}(\lambda) = \sum_r \log \frac{\mathsf{M}_r}{\prod_o P_r^\lambda(o)^{N_{r,o}}}.
\end{equation}
With threshold $B = L + \log 2$, the main certificate permits stopping and outputting $w \in \mathcal{W}_X$ only if
\begin{equation}
\label{eq:main_cert}
\inf_{\lambda' \in \mathcal{B}(w)} S_t^{\mathrm{mix}}(\lambda') \ge B.
\end{equation}
Under any fixed $\lambda \in \Theta$, each one-step predictive-to-true ratio has conditional expectation $1$ prior to observing the next state, while initial-state, behavior, and adaptive action kernels cancel; hence $\exp(S_t^{\mathrm{mix}}(\lambda))$ is a nonnegative martingale starting at $1$ before reading $D_n$. By Ville's inequality, the probability of an erroneous main-phase output is at most $e^{-B} = \delta/2$ uniformly over $\Theta$, regardless of how $\widehat{w}$ is selected from the data.

To guarantee almost sure termination and global PAC safety, we cap the main phase at $M = 2m + \lceil L\log(L+e) \rceil$ episodes (with pilot length $m$ below). If the main phase ends without passing \eqref{eq:main_cert}, an independent fallback executes $m_f = O_{H,D,\epsilon}(L + 1)$ fresh episodes of the visitation-weighted optimistic Bellman exploration below (ignoring prior data, with error budget $\delta/2$) to drive worst-case policy value error below $\epsilon$, and outputs the optimal Markov policy of the estimated model. Conditional on triggering, the fallback fails with probability at most $\delta/2$, yielding \eqref{eq:joint_pac} uniformly over $\Theta$.

\begin{figure*}[t]
\centering
\includegraphics[width=0.9\textwidth]{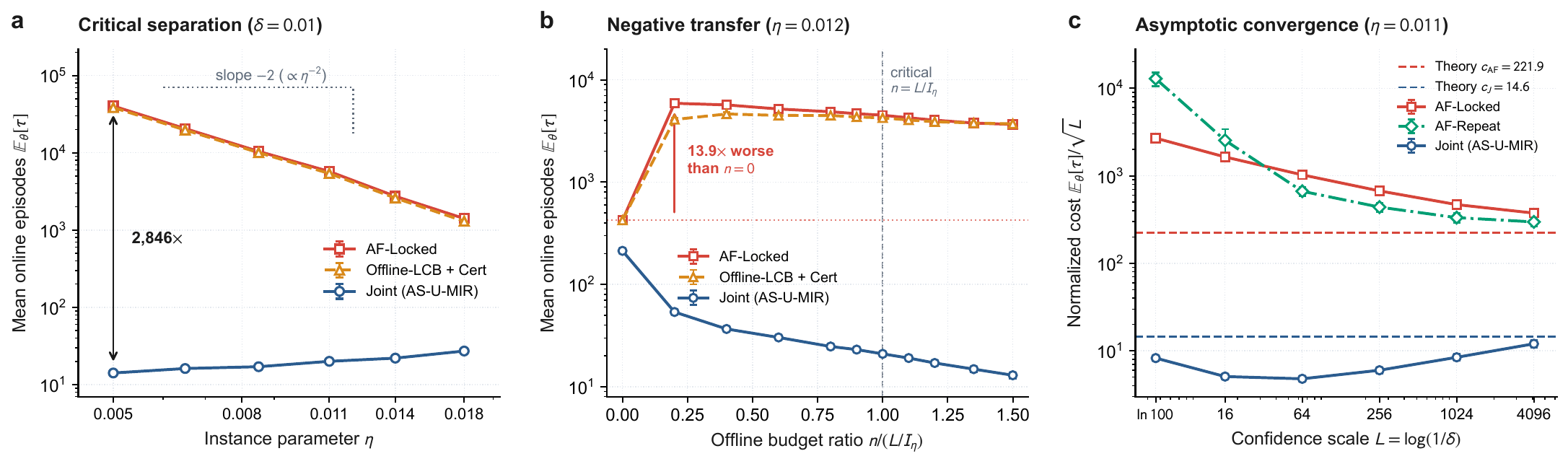}
\caption{Empirical verification on $\Theta=[1/10,9/10]^2$, $\epsilon=1/10$ ($500$ paired runs/point; 95\% CIs). \textbf{(a)}~Critical separation ($\delta=0.01$, $\kappa=0$): \textsc{AF-Locked} and \textsc{Offline-LCB+Cert} diverge as $\eta \downarrow 0$ (up to $2{,}846\times$ over \textsc{Joint} at $\eta=0.005$), while \textsc{Joint} stays $O(1)$. \textbf{(b)}~Negative transfer ($\eta=0.012$, $\delta=0.01$): $20\%$ of the critical log inflates \textsc{AF-Locked} $13.9\times$ over $n=0$, while \textsc{Joint} decreases monotonically. \textbf{(c)}~Asymptotic convergence ($\eta=0.011$, $\kappa=0$): as $L$ grows to $4096$, normalized costs approach $c_J = 14.57$ and $c_{\mathrm{AF}} = 221.9$ (dashed).}
\label{fig:experiments}
\vspace{-4pt}
\end{figure*}

\subsection{Optimistic Pilot, Pushforward, and Replanning}
\label{sec:replanning}

At every episode boundary (including $t=0$), the algorithm checks \eqref{eq:main_cert} over $\mathcal{W}_X$. If uncertified, it runs a pilot of up to $m = \max(1, \lceil (L\log(L+e))^{1/3} \rceil)$ episode pairs, alternating $b$ with visitation-weighted optimistic exploration (checking \eqref{eq:main_cert} after each episode). Let $D$ be the number of stage-state-action rows $\iota = (h,s,a)$, $\ell = \log(C_{\mathrm{dim}}(n + HM + M + 2)^2(L+e)^6)$, and $\beta_{k,\iota} = \min\{2, d_\iota\sqrt{\ell/(N_{k,\iota}\vee 1)}\}$ ($\beta_{k,\iota}=0$ on known rows). Intersecting unknown-row $L_1$ balls (radius $\beta_{k,\iota}$) with $\Theta$ fixes known rows and forms nested $\mathcal{P}_k$. Each optimistic pilot episode executes a Markov policy attaining
\begin{equation}
\label{eq:opt_pilot}
U_k = \max_{P' \in \mathcal{P}_k,\ \pi\text{ Markov}} \sum_\iota \omega_\iota^{P',\pi} \beta_{k,\iota},
\end{equation}
via finite-horizon optimistic Bellman recursion. By monotonicity of $U_k$ and Azuma concentration, completing $m$ optimistic episodes achieves $U_{\mathrm{end}} \le C(1+4H)(d_{\max}\sqrt{DH}+H)\sqrt{\ell/m}$ with probability $1 - O_\theta(L^{-5})$, controlling error across all reachable policies without $A^H$ enumeration or minimum reachability.

For any $\widehat{P}_k \in \mathcal{P}_k$ and Markov policy $\pi$, pushing occupancy error forward yields $\|\omega_h^{P,\pi} - \omega_h^{\widehat{P}_k,\pi}\|_1 \le 2\sum_{j<h,s,a}\omega_j^{\widehat{P}_k,\pi}(s,a)\beta_{k,j,s,a}$. With KL Lipschitz constant $C_K = 1 + B_0$, the row penalty $\gamma_{k,\iota} = 2[C_K + (H - h(\iota))B_0]\beta_{k,\iota}$ ensures that the true KL dominates the conservative estimate on $\{P \in \mathcal{P}_k\}$. Writing $S_t^{\mathrm{mix}}(\lambda) = F_t^\theta(\lambda) + R_t^{\mathrm{code}}$, the coding offset obeys $R_t^{\mathrm{code}} \ge -\overline{R}$ deterministically and $\sup_{t\le M} R_t^{\mathrm{code}} \le a_0\ell$ ($a_0 = 2$) with probability $1 - e^{-a_0\ell}$ by Ville's inequality; combined with all-interval Azuma concentration over $0 \le k \le k+t \le M$, this gives the safety margin $h(t) = \overline{R} + a_0\ell + A_0\sqrt{t\ell} + 1$.

At online step~$k$, the planning oracle selects the smallest integer $0 \le t \le M - k$ admitting $w \in \mathcal{W}_X$ and a scaled flow $y \in t\mathcal{M}(\widehat{P}_k)$ satisfying, for all $\lambda \in \mathcal{B}(w)$,
\begin{equation}
\label{eq:plan_oracle}
S_k^{\mathrm{mix}}(\lambda) + \sum_\iota y_\iota\bigl[\operatorname{KL}(\widehat{P}_{k,\iota}\Vert P_\iota^\lambda) - \gamma_{k,\iota}\bigr] \ge B + h(t).
\end{equation}
If feasible with $t > 0$, the algorithm normalizes $y$ into a Markov policy $\pi$, sets deadline $d = k + t$, and subsequently adopts a new plan only when $k + t_{\mathrm{new}} \le d$ (triggering fallback if infeasible or uncertified at $d$ or $M$). Simultaneous all-interval concentration guarantees that the final accepted plan certifies \eqref{eq:main_cert} by its deadline on the good event, bounding $\tau$ by the initial feasible deadline.

\subsection{Randomized Oracle Repair}
\label{sec:upper_bounds}

To link \textsc{AS-U-MIR} to Section~\ref{sec:main_result}, define the true-model randomized oracle
\begin{equation}
\label{eq:rand_oracle}
\begin{aligned}
Q(w) &= \inf_{t \ge 0,\,\omega \in \mathcal{M}(P)}\bigl\{t : Z_n^\theta(\lambda) + t D_\omega(\theta,\lambda) \ge L, \\
&\qquad\qquad\qquad\qquad \forall \lambda \in \mathcal{B}(w)\bigr\},
\end{aligned}
\end{equation}
with $Q = \min_{w \in \mathcal{W}} Q(w)$ and truncated proxy $\widetilde{Q}_{\mathrm{off}} = \min\{Q(w_{\mathrm{off}}), L\}$.

\begin{proposition}[Oracle Limits and Matching Upper Bounds]
\label{prop:upper}
Both \textsc{AS-U-MIR} ($\mathcal{W}_J$) and its locked variant ($\mathcal{W}_{\mathrm{AF}}$) stop almost surely and satisfy \eqref{eq:joint_pac} uniformly over $\Theta$. Under Assumption~\ref{assump:bpcf} (\textsc{BPC-F}) and fixed $\kappa \in \mathbb{R}$ along \eqref{eq:critical_window},
\begin{equation}
\label{eq:upper_match}
\begin{aligned}
\lim_{\delta \downarrow 0} \frac{\mathbb{E}_\theta[\tau_J]}{\sqrt{L}} &= \lim_{\delta \downarrow 0} \frac{\mathbb{E}_\theta[Q]}{\sqrt{L}} = \mathbb{E}[\mathcal{C}(z)], \\
\limsup_{\delta \downarrow 0} \frac{\mathbb{E}_\theta[\tau_{\mathrm{AF}}]}{\sqrt{L}} &\le \frac{\mathbb{E}[[s(z)]_+]}{I}.
\end{aligned}
\end{equation}
Under \textsc{SR}, the locked variant further satisfies $\lim_{\delta\downarrow 0} \mathbb{E}_\theta[\tau_{\mathrm{AF}}]/\sqrt{L} = \lim_{\delta\downarrow 0} \mathbb{E}_\theta[\widetilde{Q}_{\mathrm{off}}]/\sqrt{L} = m_\kappa/d_{\mathrm{bal}}$. In both cases, $\mathbb{P}_\theta(\widehat{w} \neq w_{\mathrm{off}}) = O_\theta(L^{-4}) \to 0$, so the locked variant belongs to \textsc{AF}.
\end{proposition}

\paragraph{Proof sketch.}
Uniform local expansion of \eqref{eq:rand_oracle} via covered-face transport yields $Q/\sqrt{L} - \mathcal{C}(z_L) \xrightarrow{\mathbb{P}_\theta} 0$ (and $\widetilde{Q}_{\mathrm{off}}/\sqrt{L} - [r^\top z_L]_+/d_{\mathrm{bal}} \xrightarrow{\mathbb{P}_\theta} 0$ under \textsc{SR}), giving the oracle limits by uniform integrability (Appendix~\ref{app:oracle}). On the high-probability event $\mathcal{G}$ ($\mathbb{P}_\theta(\mathcal{G}^c) = O_\theta(L^{-4})$) combining typical logs, confidence sets, two-sided coding offsets, all-interval concentration, and pilot accuracy \eqref{eq:opt_pilot}, let $Q_p$ be the residual oracle after $p = 2m$ pilot episodes. Merging the offline, pilot, and optimal residual flows produces a repair policy $g$ with uniform KL rate $a_\theta > 0$ against all failing models. Markovizing $Q_p$ plus $o_\theta(\sqrt{L})$ repair episodes of $g$ and pushing forward under $\widehat{P}_p$ yields a feasible plan in \eqref{eq:plan_oracle}. Non-increasing deadlines ensure $\tau_X \le Q_p + o_\theta(\sqrt{L})$ on $\mathcal{G}$ (with $\widehat{w} = w_{\mathrm{off}}$ for the locked variant), while $\mathcal{G}^c$ contributes $o(1)$ to expectation (Appendix~\ref{app:algorithms}).

\section{Numerical Verification}
\label{sec:experiments}

We validate Theorems~\ref{thm:main}--\ref{thm:sharpness}, Corollary~\ref{cor:twin_offline}, and Proposition~\ref{prop:upper} on the minimal separation family ($\Theta = [1/10, 9/10]^2$, $\epsilon = 1/10$) over $34{,}500$ paired runs ($500$/setting; $55{,}500$ with Appendix~\ref{app:exp_details} twin controls). Certificates \eqref{eq:main_cert} at $B = L + \log 2$ are verified via 128-bit MPFR directed-rounding lower bounds, yielding $0$ empirical PAC errors. To probe main-phase certification without premature small-$L$ fallback, runs pair \eqref{eq:main_cert} with pilot-free optimistic-KL sampling and pre-specified simulation caps $M_{\mathrm{emp}}$ (Appendix~\ref{app:exp_details}). We compare \textsc{Joint} (optimistic weighted-KL over $\mathcal{W}$), \textsc{AF-Locked}, \textsc{Offline-LCB+Cert} (pessimistic offline policy under \eqref{eq:main_cert}), and \textsc{AF-Repeat} (certifying $w_{\mathrm{off}}$ via action~$1$ only).

\paragraph{Diverging decoupling penalty and negative transfer.}
Figure~\ref{fig:experiments}a evaluates $n = \lfloor L/I_\eta \rfloor$ ($\delta=0.01$) over $\eta \in [0.005, 0.018]$. While \textsc{Joint} needs only $27.2 \pm 0.7$ to $14.2 \pm 0.3$ episodes, \textsc{AF-Locked} surges from $1{,}410.6 \pm 42.7$ ($51.8\times$) to $40{,}270.2 \pm 992.3$ ($2{,}846\times$), mirrored by \textsc{Offline-LCB+Cert} ($38{,}472.3 \pm 886.9$, $2{,}719\times$). At this small $L$, the gap exceeds $d_*/I_\eta$ with log-log slope $-2.61$: the $1/I_\eta \propto \eta^{-2}$ bottleneck amplifies both the stochastic deficit and the coding offset $\log(n+1) = \Theta(\log(1/\eta)) > L = \ln 100$. Figure~\ref{fig:experiments}b sweeps $n/(L/I_\eta)$ at $\eta=0.012$: adding $20\%$ of the critical log ($n=314$) triggers severe negative transfer, inflating \textsc{AF-Locked} by $13.9\times$ ($5{,}899.2$ vs.\ $424.4$ at $n=0$) and \textsc{Offline-LCB+Cert} by $9.6\times$, while \textsc{Joint} drops monotonically from $212.9$ to $53.7$ and reaches $12.9$ at $1.5\,L/I_\eta$.

\begin{table}[t]
\centering
\caption{Normalized online cost $\mathbb{E}_\theta[\tau]/\sqrt{L}$ (mean $\pm$ SE) at $\eta = 0.011$, $\kappa = 0$ ($500$ paired runs per $L$). \textbf{Ratio} reports \textsc{AF-Locked}/\textsc{Joint}; theoretical limits are $c_J = 14.57$ and $c_{\mathrm{AF}} = 221.9$ ($d_*/I_\eta = 15.2\times$). Empirical PAC error is $0$ throughout, and \textsc{AF-Locked} triggers $0.0\%$ fallback at every $L$.}
\label{tab:convergence}
\vspace{2pt}
\setlength{\tabcolsep}{3.5pt}
\resizebox{\columnwidth}{!}{%
\begin{tabular}{rcccc}
\toprule
$L$ & \textsc{Joint} & \textsc{AF-Locked} & \textsc{AF-Repeat} & Ratio \\
\midrule
$\ln 100$ & $8.26 \pm 0.20$ & $2688.9 \pm 73.1$ & $12849.6 \pm 1192.6$ & $325.5\times$ \\
$16$ & $5.09 \pm 0.15$ & $1639.0 \pm 55.6$ & $2536.8 \pm 443.0$ & $322.3\times$ \\
$64$ & $4.79 \pm 0.16$ & $1023.9 \pm 37.4$ & $664.7 \pm 38.8$ & $213.6\times$ \\
$256$ & $6.00 \pm 0.23$ & $671.2 \pm 29.4$ & $438.1 \pm 26.9$ & $111.8\times$ \\
$1024$ & $8.43 \pm 0.38$ & $468.1 \pm 22.7$ & $332.3 \pm 19.7$ & $55.5\times$ \\
$4096$ & $12.03 \pm 0.58$ & $374.4 \pm 18.3$ & $297.0 \pm 16.8$ & $31.1\times$ \\
\midrule
\textbf{Theory} & $\mathbf{14.57}$ & $\mathbf{221.9}$ & $\mathbf{221.9}$ & $\mathbf{15.2\times}$ \\
\bottomrule
\end{tabular}}
\vspace{-4pt}
\end{table}

\paragraph{Asymptotic convergence and finite-$L$ behavior.}

Figure~\ref{fig:experiments}c and Table~\ref{tab:convergence} isolate the asymptotic regime at $\eta = 0.011$ as $L$ scales from $\ln 100$ to $4096$. Both \textsc{AF-Locked} and \textsc{AF-Repeat} descend monotonically toward $c_{\mathrm{AF}} = 221.9$ as the relative coding overhead $\log(n+1)/(I_\eta\sqrt{L})$ vanishes; at small $L$, \textsc{AF-Repeat} triggers $11.8\%$ fallback, whereas \textsc{AF-Locked} maintains $0.0\%$ fallback throughout. Conversely, \textsc{Joint} approaches $c_J = 14.57$ from below ($12.03 \pm 0.58$ at $L=4096$): at moderate $L$, larger downward shifts $|w - w^*|$ exploit the strict convexity of $d(p_\eta, c_-(w))$ beyond its first-order slope $\beta$, a non-linear gain that vanishes as shifts localize into the $O(\sqrt{L}/n)$ linear neighborhood, tightening the empirical \textsc{AF-Locked}/\textsc{Joint} ratio toward the theoretical $15.2\times$. Appendix~\ref{app:exp_details} further confirms realized policy-shift equalization ($v_{\mathrm{out},n} - v_0(z_L)$ has mean $-0.003$ and SD $0.004$ for \textsc{AF-Locked} vs.\ active downward shifts for \textsc{Joint} at $L=4096$) and worst-case twin-environment robustness.


\section{Conclusion}
\label{sec:conclusion}

At the offline certification boundary, preserving the strongest offline recommendation does not minimize online interaction. In partially covered tabular MDPs, joint design exploits covered-face policy shifts to trade historical deficits across residual directions, whereas asymptotic offline-score optimality (\textsc{AF}) incurs a universal decoupling price $1 \le c_{\mathrm{AF}}/c_J \le \bar{d}/I \le H\log(1/p_{\min})/I$ (exact as $d_*/d_{\mathrm{bal}}$ under a single residual direction). This ceiling is sharp in $\Theta(1/I)$ (fixed-box $\Theta(\eta^{-2})$ divergence) and $\Theta(H)$ (fixed-$I$ multi-step chains), with optimal limits matched by parameter-free \textsc{AS-U-MIR} variants.

\section*{Impact Statement}

This work makes a theoretical contribution to hybrid reinforcement
learning and fixed-confidence policy identification. We characterize
the optimal online interaction complexity in the presence of offline
data and establish the fundamental cost of decoupling policy selection
from online exploration. Our results provide a mathematical foundation
for designing statistically efficient learning algorithms that reduce
the need for additional environmental interactions. The potential
broader impact lies in improving the resource efficiency of sequential
decision-making systems, particularly in settings where online
interactions are costly or limited. As this work focuses on mathematical
theory, it involves no real-world deployment, personal data, or
interactions with human subjects.

\section*{AI Disclosure Statement}

The core research ideas, theoretical direction, and key research
decisions were developed and guided by the human authors. Generative
AI tools were used to assist mathematical reasoning, explore proof
strategies, refine theoretical derivations, and improve the clarity
and presentation of the manuscript. The human authors reviewed and
verified the key mathematical arguments, theoretical results, and
proof steps, and take full responsibility for the correctness,
originality, and integrity of the work.

\bibliographystyle{icml2027}
\bibliography{custom}

\newpage
\appendix
\onecolumn

\section*{Appendix Overview, Notation, and Standard Tools}

\paragraph{Asymptotic convention and constants.}
Recall the finite-horizon ($H$) tabular MDP class $\Theta$, occupancy-flow polytope $\mathcal{M}(P)$, randomized Markov policy simplex $\mathcal{W} = \prod_{h,s}\Delta(\mathcal{A}_{h,s})$, and covered-face regularity condition \textsc{BPC-F} (Assumption~\ref{assump:bpcf}) from Section~\ref{sec:setting}. Throughout Appendices~\ref{app:geometry}--\ref{app:algorithms} and~\ref{app:continuous}, we fix a model class $\Theta$, tolerance $\epsilon > 0$, behavior policy $b$, true model $\theta \in \Theta$ with $0 < I < \infty$, and critical offset $\kappa \in \mathbb{R}$, and take the high-confidence limit $\delta \downarrow 0$ ($L = \log(1/\delta) \to \infty$) along $n = \lfloor L/I + \kappa\sqrt{L} \rfloor$ (with $L \ge L_0(\theta, \kappa)$ large enough that $n \ge 1$). Secondary parameter limits ($\eta \downarrow 0$ and $m \to \infty$) are taken only in Appendix~\ref{app:separation} after the $\delta \downarrow 0$ limit at each fixed instance.

Generic constants $C > 0$ depend only on known problem parameters $(H, |\mathcal{S}|, |\mathcal{A}|, p_{\min}, \epsilon, \Theta)$, whereas constants $C_\theta > 0$ and asymptotic symbols $O_\theta(\cdot), o_\theta(\cdot)$ may depend on the fixed tuple $(\theta, \kappa)$ and may change from line to line. Algorithms never receive $\theta$, $I$, $\kappa$, or local geometric constants as inputs.

\paragraph{Unified notation and proof roadmap.}
We parameterize $\mathcal{W}$ in free coordinates of its affine hull $\operatorname{aff}\mathcal{W}$ of dimension $d = \dim\operatorname{aff}\mathcal{W}$. Under Assumption~\ref{assump:bpcf}, $\lambda_j^* = (c_j, u_j)$ ($j \in [J_0]$) are the active boundary alternatives with branch labels $a_j \in \Pi_{\mathrm{det}}$, $\Gamma \in \mathbb{R}^{J_0 \times d}$ has rows $g_j^\top$, and $K(\omega) = (K_1(\omega), \dots, K_{J_0}(\omega))^\top$ with $K_j(\omega) = D_\omega(\theta, \lambda_j^*)$. The polar cone of the polyhedral tangent cone $\mathcal{T} = T_{\mathcal{W}}(w^*)$ is $\mathcal{T}^\circ = \{a \in \mathbb{R}^d : a^\top v \le 0\ \forall v \in \mathcal{T}\}$, and $\mathcal{R} = \{r \in \Delta_{J_0} : \Gamma^\top r \in \mathcal{T}^\circ\}$ is the compact set of normalized residual directions. Square brackets $[u]_+ = \max(u, 0)$ denote the scalar positive part.

The proofs of Theorems~\ref{thm:main}--\ref{thm:sharpness} and Proposition~\ref{prop:upper} are organized without circular dependencies as follows:
\begin{itemize}
\item \textbf{Appendix~\ref{app:geometry}:} Facewise KKT multipliers, bidirectional covered-face transport (forward and reverse), low-information strictification, local KL floor, and first-order cusp expansion under \textsc{BPC-F}.
\item \textbf{Appendix~\ref{app:lp}:} Row-outcome decomposition of $Z_n^\theta$, signed-deficit CLT, conic LP strong duality over $\mathcal{R}$, the universal decoupling sandwich, and sharp \textsc{SR} equalization loss.
\item \textbf{Appendix~\ref{app:af_loc}:} Uniform composite-alternative local expansion and realized offline-score localization for $w_{\mathrm{off}}$ and arbitrary \textsc{AF} sequences.
\item \textbf{Appendix~\ref{app:lower_bound}:} Stopping-time change-of-measure, finite-cover outer localization, pre-fixed strictified grids, uniform stopped martingales, and matching joint and \textsc{AF} lower bounds.
\item \textbf{Appendix~\ref{app:oracle}:} Well-posedness, bad-log truncation $\widetilde{Q}_{\mathrm{off}}$, optimizer localization, and two-sided approximation of the randomized oracles $Q$ and $\widetilde{Q}_{\mathrm{off}}$.
\item \textbf{Appendix~\ref{app:algorithms}:} General \textsc{AS-U-MIR} pseudocode, row-wise $\operatorname{Dirichlet}(\mathbf{1})$ mixture martingales, visitation-weighted optimistic Bellman pilot exploration, occupancy pushforward, fresh PAC fallback, and matching expected upper bounds.
\item \textbf{Appendix~\ref{app:separation}:} Proof of Theorem~\ref{thm:sharpness} (fixed-box two-arm $\Theta(\eta^{-2})$ divergence and fixed-$I$ multi-step chain $\Theta(H)$ amplification) together with a multidimensional ($d=2, J_0=3$) \textsc{SR} example.
\item \textbf{Appendix~\ref{app:continuous}:} Extension of Theorem~\ref{thm:main} to compact continuous active sets $\mathcal{A}$, low-information fiber verification, and the exact residual-variance positivity criterion.
\item \textbf{Appendices~\ref{app:exp_details}--\ref{app:limitations}:} Additional numerical diagnostics, twin-environment controls, scope boundaries, and theorem-level literature audit.
\end{itemize}

\paragraph{Standard probabilistic tools.}
We repeatedly invoke four standard probability facts, verifying their hypotheses (boundedness, measurability, and stopping-time validity) at each application:
\begin{enumerate}
\item \emph{Hoeffding's inequality:} For i.i.d.\ random variables $Y_1, \dots, Y_m \in [0, 1]$ with mean $\mu$ and sum $S_m = \sum_{s=1}^m Y_s$, $\mathbb{P}(|S_m - m\mu| \ge t) \le 2\exp(-2t^2/m)$ for all $t \ge 0$.
\item \emph{Azuma--Hoeffding inequality:} If $(M_s)_{s=0}^t$ is a zero-mean martingale adapted to $(\mathcal{G}_s)_{s=0}^t$ with $M_0 = 0$ and $|M_s - M_{s-1}| \le 1$ a.s.\ for every $1 \le s \le t$, then $\mathbb{P}(|M_t| \ge u) \le 2\exp(-u^2/(2t))$ for all $u \ge 0$.
\item \emph{Ville's maximal inequality:} If $(V_t)_{t \ge 0}$ is a nonnegative martingale adapted to $(\mathcal{G}_t)_{t \ge 0}$ with $V_0 = 1$, then $\mathbb{P}(\sup_{t \ge 0} V_t \ge b) \le 1/b$ for every $b > 0$.
\item \emph{Multivariate CLT with possibly singular covariance and uniform integrability:} If $\xi_1, \xi_2, \dots \in \mathbb{R}^m$ are i.i.d.\ bounded zero-mean random vectors with covariance matrix $\Sigma = \operatorname{Cov}(\xi_1)$ (permitting $\operatorname{rank}(\Sigma) < m$), the Cram\'er--Wold device and one-dimensional Lindeberg--L\'evy CLT yield $n^{-1/2}\sum_{s=1}^n \xi_s \Rightarrow \mathcal{N}(0, \Sigma)$ as $n \to \infty$. Moreover, if $W_L \Rightarrow W_\infty$ in $\mathbb{R}^m$ with $\sup_{L \ge L_0} \mathbb{E}\|W_L\|^2 < \infty$, then for every continuous map $\psi: \mathbb{R}^m \to \mathbb{R}$ of at most linear growth ($|\psi(y)| \le C(1 + \|y\|)$), $\sup_{L \ge L_0} \mathbb{E}[\psi(W_L)^2] < \infty$ ensures uniform integrability and hence $\mathbb{E}[\psi(W_L)] \to \mathbb{E}[\psi(W_\infty)]$.
\end{enumerate}

\section{Covered-Face Transport, Strictification, and First-Order Cusp}
\label{app:geometry}

In this appendix, we derive the local variational geometry implied by Assumption~\ref{assump:bpcf} (\textsc{BPC-F}): strict-versus-closed rate equality ($I_0 = I$), facewise KKT multipliers and evidence gradients, bidirectional covered-face transport (both forward and reverse), low-information strictification, and the local first-order cusp expansion of $J(w)$.

\subsection{Facewise KKT Multipliers and Covered-Face Transport}
\label{app:geometry_transport}

Under the product structure of $\Theta$ with known common positive support ($p_{\min} > 0$) and fixed behavior policy $b$, every trajectory generated under $b$ has the same support across all $\lambda \in \Theta$, so the subset of stage-state-action rows visited with positive probability under $b$ is independent of $\lambda$. Partitioning $\Theta = \Theta_{\mathrm{cov}} \times \Theta_{\mathrm{unc}}$ accordingly into offline-covered ($c$) and uncovered ($u$) rows, both $\Theta_{\mathrm{cov}}$ and $\Theta_{\mathrm{unc}}$ are compact polytopes, and $D_b(\theta, (c, u)) = D(c)$ is convex and smooth on $\Theta_{\mathrm{cov}}$ with $D(c_\theta) = 0$.

\begin{lemma}[Closed--Strict Equality and Facewise KKT Multipliers]
\label{lem:app_face_kkt}
Under Assumption~\ref{assump:bpcf}:
\begin{enumerate}
\item \emph{(Rate equality and active boundaries)} The closed-failure minimum equals the strict-failure offline rate: $I_0 = I \in (0, \infty)$. Moreover, every active minimizer $(a_j, c_j, u_j)$ ($j \in [J_0]$) satisfies $D(c_j) = I$ and $f_{a_j}(w^*, c_j, u_j) = 0$.
\item \emph{(Facewise KKT multipliers)} For each $j \in [J_0]$, let $F_{c_j} \subseteq \Theta_{\mathrm{cov}}$ be the minimal face of $\Theta_{\mathrm{cov}}$ containing $c_j$, and let $E_{c_j} := \operatorname{span}(F_{c_j} - c_j)$ be its parallel linear subspace. There exists a unique multiplier $\mu_j \ge 0$ such that
\begin{equation}
\label{eq:app_face_kkt}
\operatorname{proj}_{E_{c_j}} \nabla D(c_j) = \mu_j \operatorname{proj}_{E_{c_j}} \nabla_c f_{a_j}(w^*, c_j, u_j).
\end{equation}
\end{enumerate}
\end{lemma}

\begin{proof}
\emph{Part 1.} Since $\mathcal{B}(w^*) \subseteq \mathcal{B}_0(w^*)$, we immediately have $I_0 = \min_{\lambda \in \mathcal{B}_0(w^*)} D(c) \le \inf_{\lambda \in \mathcal{B}(w^*)} D(c) = J(w^*) = I$. Conversely, pick any active minimizer $(a_j, c_j, u_j)$ attaining $I_0$. If $f_{a_j}(w^*, c_j, u_j) > 0$, then $(c_j, u_j) \in \mathcal{B}(w^*)$ directly, so $I \le D(c_j) = I_0$. If $f_{a_j}(w^*, c_j, u_j) = 0$, Assumption~\ref{assump:bpcf}(2) supplies a unit direction $d_j \in E_{c_j}$ such that (replacing $d_j$ by $-d_j$ if needed) $\nabla_c f_{a_j}(w^*, c_j, u_j)^\top d_j > 0$. Because $c_j$ lies in the relative interior $\operatorname{ri}(F_{c_j})$, $c_j + t d_j \in F_{c_j} \subseteq \Theta_{\mathrm{cov}}$ for all sufficiently small $|t|$. For small $t > 0$, Taylor expansion gives $f_{a_j}(w^*, c_j + t d_j, u_j) = t \nabla_c f_{a_j}(w^*, c_j, u_j)^\top d_j + o(t) > 0$, whence $(c_j + t d_j, u_j) \in \mathcal{B}(w^*)$. Continuity of $D$ yields $I \le \lim_{t \downarrow 0} D(c_j + t d_j) = D(c_j) = I_0$. Thus $I_0 = I \in (0, \infty)$ and $D(c_j) = I$ for every $j \in [J_0]$.

Now suppose for contradiction that $f_{a_j}(w^*, c_j, u_j) > 0$ for some $j \in [J_0]$. Consider the segment $c(t) := (1 - t) c_j + t c_\theta \in \Theta_{\mathrm{cov}}$ ($t \in (0,1)$). By continuity of $f_{a_j}$, for small $t \in (0,1)$ we still have $f_{a_j}(w^*, c(t), u_j) > 0$, so $(c(t), u_j) \in \mathcal{B}(w^*)$. Yet convexity of $D$ and $D(c_\theta) = 0$ imply $D(c(t)) \le (1 - t) D(c_j) + t D(c_\theta) = (1 - t) I < I$, contradicting $I = \inf_{\lambda \in \mathcal{B}(w^*)} D(c)$. Therefore $f_{a_j}(w^*, c_j, u_j) = 0$ for all $j \in [J_0]$.

\emph{Part 2.} Fix $j \in [J_0]$ and write $g_D := \operatorname{proj}_{E_{c_j}} \nabla D(c_j)$ and $g_f := \operatorname{proj}_{E_{c_j}} \nabla_c f_{a_j}(w^*, c_j, u_j)$. Since $d_j \in E_{c_j}$ satisfies $g_f^\top d_j = \nabla_c f_{a_j}(w^*, c_j, u_j)^\top d_j > 0$, we have $g_f \neq 0$. Because $c_j \in \operatorname{ri}(F_{c_j})$, every vector $h \in E_{c_j}$ with $g_f^\top h > 0$ satisfies $c_j + t h \in F_{c_j}$ and $f_{a_j}(w^*, c_j + t h, u_j) = t g_f^\top h + o(t) > 0$ for all sufficiently small $t > 0$. Minimality of $D(c_j)$ over $\mathcal{B}_0(w^*)$ yields $D(c_j + t h) \ge D(c_j)$ and hence $g_D^\top h \ge 0$. For any $h \in E_{c_j}$ with $g_f^\top h = 0$, applying this inequality to $h + \xi d_j$ and $-h + \xi d_j$ ($\xi > 0$) and letting $\xi \downarrow 0$ gives $g_D^\top h = 0$. Thus $g_D$ is orthogonal to $E_{c_j} \cap \{g_f\}^\perp$, which implies $g_D = \mu_j g_f$ for a unique scalar $\mu_j \in \mathbb{R}$. Testing with $h = d_j$ yields $\mu_j = (g_D^\top d_j) / (g_f^\top d_j) \ge 0$, proving \eqref{eq:app_face_kkt}.
\end{proof}

Define the evidence gradient $g_j := -\mu_j \nabla_w f_{a_j}(w^*, c_j, u_j) \in \mathbb{R}^d$ ($j \in [J_0]$), where $\nabla_w$ denotes the gradient in free coordinates of $\operatorname{aff}\mathcal{W}$.

\begin{lemma}[Bidirectional Covered-Face Transport]
\label{lem:app_transport}
Under Assumption~\ref{assump:bpcf}, for each $j \in [J_0]$, normalize $d_j \in E_{c_j}$ so that $\|d_j\| = 1$ and $\nabla_c f_{a_j}(w^*, c_j, u_j)^\top d_j > 0$. There exist constants $\rho_j, t_j, m_j, C_j > 0$ such that for all $w, w' \in \mathcal{W}$ with $\|w - w^*\|, \|w' - w^*\| \le \rho_j$ and all $(c', u') \in \Theta$ with $\|(c', u') - \lambda_j^*\| \le \rho_j$:
\begin{enumerate}
\item \emph{(Polyhedral bidirectional feasibility and implicit transport)} For every $|t| \le t_j$, $c' + t d_j \in \Theta_{\mathrm{cov}}$ and $\partial_t f_{a_j}(w', c' + t d_j, u') \ge m_j > 0$. Moreover, there exists a unique $t = t_j(w, w'; c', u') \in (-t_j, t_j)$ satisfying
\begin{equation}
\label{eq:app_transport_eq}
f_{a_j}(w', c' + t d_j, u') = f_{a_j}(w, c', u'),
\qquad
|t| \le C_j \|w' - w\|.
\end{equation}
\item \emph{(Forward transport)} Setting $w = w^*$, $w' = w^* + \Delta w$ ($\|\Delta w\| \le \rho_j$), and $(c', u') = (c_j, u_j)$, the transported point $\lambda_j'(w') := (c_j + t d_j, u_j) \in \Theta$ satisfies $f_{a_j}(w', \lambda_j'(w')) = 0$, $\|\lambda_j'(w') - \lambda_j^*\| \le C_j \|\Delta w\|$, and
\begin{equation}
\label{eq:app_forward_transport}
D\big(c_j + t d_j\big) = I + g_j^\top \Delta w + O_\theta(\|\Delta w\|^2).
\end{equation}
\item \emph{(Reverse transport without rate assumptions)} For any sequence $w_k = w^* + a_k v_k \in \mathcal{W}$ with $a_k \downarrow 0$ and $(v_k)$ bounded, and any sequence $\lambda_k = (c_k, u_k) \in \Theta$ satisfying $\lambda_k \to \lambda_j^*$ and $f_{a_j}(w_k, \lambda_k) \ge 0$,
\begin{equation}
\label{eq:app_reverse_transport}
D(c_k) \ge I + a_k g_j^\top v_k + o(a_k),
\end{equation}
where the $o(a_k)$ remainder holds without assuming $\|\lambda_k - \lambda_j^*\| = O(a_k)$.
\end{enumerate}
\end{lemma}

\begin{proof}
\emph{Part 1.} Represent the compact polytope $\Theta_{\mathrm{cov}}$ by finitely many linear inequalities $\Theta_{\mathrm{cov}} = \{c : A_i^\top c \le b_i,\ i \in \mathcal{I}\}$ (encoding equality constraints as opposing inequality pairs). Let $\mathcal{I}_{\mathrm{act}}(c_j) := \{i \in \mathcal{I} : A_i^\top c_j = b_i\}$. Since $F_{c_j} = \{c \in \Theta_{\mathrm{cov}} : A_i^\top c = b_i\ \forall i \in \mathcal{I}_{\mathrm{act}}(c_j)\}$ and $d_j \in E_{c_j}$, we have $A_i^\top d_j = 0$ for every $i \in \mathcal{I}_{\mathrm{act}}(c_j)$. For every inactive index $i \notin \mathcal{I}_{\mathrm{act}}(c_j)$, $A_i^\top c_j < b_i$, so there exists a uniform slack $\eta_j > 0$ such that $A_i^\top c' \le b_i - \eta_j/2$ for all $c' \in \Theta_{\mathrm{cov}}$ with $\|c' - c_j\| \le \rho_j$ (for small $\rho_j > 0$). Setting $t_j \le \eta_j / (2 \max_{i \in \mathcal{I}} \|A_i\|)$ guarantees that for every $c' \in \Theta_{\mathrm{cov}}$ with $\|c' - c_j\| \le \rho_j$ and every $|t| \le t_j$:
\begin{itemize}
\item if $i \in \mathcal{I}_{\mathrm{act}}(c_j)$, then $A_i^\top (c' + t d_j) = A_i^\top c' \le b_i$;
\item if $i \notin \mathcal{I}_{\mathrm{act}}(c_j)$, then $A_i^\top (c' + t d_j) \le b_i - \eta_j/2 + t_j \|A_i\| \le b_i$.
\end{itemize}
Hence $c' + t d_j \in \Theta_{\mathrm{cov}}$ for all $|t| \le t_j$.

By continuous differentiability of $f_{a_j}$ near $(w^*, \lambda_j^*)$ and $\nabla_c f_{a_j}(w^*, \lambda_j^*)^\top d_j > 0$, shrinking $\rho_j, t_j > 0$ ensures $\partial_t f_{a_j}(w', c' + t d_j, u') = \nabla_c f_{a_j}(w', c' + t d_j, u')^\top d_j \ge m_j > 0$ throughout the neighborhood, while $|f_{a_j}(w', c', u') - f_{a_j}(w, c', u')| \le L_f \|w' - w\|$ for a local Lipschitz constant $L_f$. Shrinking $\rho_j$ further so that $2 L_f \rho_j < m_j t_j$, the strictly increasing function $\phi(t) := f_{a_j}(w', c' + t d_j, u')$ satisfies $\phi(-t_j) \le f_{a_j}(w', c', u') - m_j t_j < f_{a_j}(w, c', u') < f_{a_j}(w', c', u') + m_j t_j \le \phi(t_j)$. By the intermediate value theorem and strict monotonicity, there is a unique $t \in (-t_j, t_j)$ satisfying \eqref{eq:app_transport_eq}, and $m_j |t| \le |\phi(t) - \phi(0)| = |f_{a_j}(w, c', u') - f_{a_j}(w', c', u')| \le L_f \|w' - w\|$, giving \eqref{eq:app_transport_eq} with $C_j := L_f / m_j$.

\emph{Part 2.} Apply \eqref{eq:app_transport_eq} with $w = w^*$, $w' = w^* + \Delta w$, and $(c', u') = (c_j, u_j)$. Because $f_{a_j}(w^*, c_j, u_j) = 0$ (Lemma~\ref{lem:app_face_kkt}) and $|t| \le C_j \|\Delta w\|$, second-order Taylor expansion using the locally bounded second derivatives of $f_{a_j}$ gives
\[
0 = f_{a_j}(w^* + \Delta w, c_j + t d_j, u_j)
= \nabla_w f_{a_j}(w^*, \lambda_j^*)^\top \Delta w + t \big(\nabla_c f_{a_j}(w^*, \lambda_j^*)^\top d_j\big) + O_\theta(\|\Delta w\|^2),
\]
whence $t = -[\nabla_w f_{a_j}(w^*, \lambda_j^*)^\top \Delta w] / [\nabla_c f_{a_j}(w^*, \lambda_j^*)^\top d_j] + O_\theta(\|\Delta w\|^2)$. Expanding $D(c_j + t d_j)$ to second order and invoking \eqref{eq:app_face_kkt} via $\nabla D(c_j)^\top d_j = (\operatorname{proj}_{E_{c_j}} \nabla D(c_j))^\top d_j = \mu_j \nabla_c f_{a_j}(w^*, \lambda_j^*)^\top d_j$ yields
\[
D(c_j + t d_j) = I + t \nabla D(c_j)^\top d_j + O_\theta(t^2) = I - \mu_j \nabla_w f_{a_j}(w^*, \lambda_j^*)^\top \Delta w + O_\theta(\|\Delta w\|^2) = I + g_j^\top \Delta w + O_\theta(\|\Delta w\|^2),
\]
establishing \eqref{eq:app_forward_transport}.

\emph{Part 3.} For all sufficiently large $k$, $\|w_k - w^*\| = a_k \|v_k\| \le \rho_j$ and $\|\lambda_k - \lambda_j^*\| \le \rho_j$. Apply \eqref{eq:app_transport_eq} from $w = w_k$ back to $w' = w^*$ at $(c', u') = (c_k, u_k)$ to obtain $t_k \in (-t_j, t_j)$ with $|t_k| \le C_j a_k \|v_k\| = O(a_k)$ such that $c_k' := c_k + t_k d_j \in \Theta_{\mathrm{cov}}$ satisfies $f_{a_j}(w^*, c_k', u_k) = f_{a_j}(w_k, c_k, u_k) \ge 0$. Thus $(c_k', u_k) \in \mathcal{B}_0(w^*)$, which implies $D(c_k') \ge I_0 = I$. Writing
\[
0 = \big[f_{a_j}(w^*, c_k + t_k d_j, u_k) - f_{a_j}(w^*, c_k, u_k)\big] + \big[f_{a_j}(w^*, c_k, u_k) - f_{a_j}(w_k, c_k, u_k)\big]
\]
and expanding each bracket to first order around $(w^*, c_k, u_k)$ with locally bounded second derivatives gives
\[
0 = t_k \nabla_c f_{a_j}(w^*, c_k, u_k)^\top d_j - a_k \nabla_w f_{a_j}(w^*, c_k, u_k)^\top v_k + O(a_k^2).
\]
By continuity of $\nabla_c f_{a_j}$ and $\nabla_w f_{a_j}$ at $(w^*, \lambda_j^*)$ as $\lambda_k \to \lambda_j^*$ and boundedness of $(v_k)$,
\[
t_k = a_k \frac{\nabla_w f_{a_j}(w^*, \lambda_j^*)^\top v_k}{\nabla_c f_{a_j}(w^*, \lambda_j^*)^\top d_j} + o(a_k).
\]
Expanding $D(c_k') - D(c_k) = D(c_k + t_k d_j) - D(c_k)$ similarly using continuity of $\nabla D$ at $c_j$ and \eqref{eq:app_face_kkt} gives
\[
D(c_k') - D(c_k) = t_k \nabla D(c_k)^\top d_j + O(t_k^2) = t_k\big(\nabla D(c_j)^\top d_j + o(1)\big) + O(a_k^2) = -a_k g_j^\top v_k + o(a_k).
\]
Combining with $D(c_k') \ge I$ yields $D(c_k) = D(c_k') - (D(c_k') - D(c_k)) \ge I + a_k g_j^\top v_k + o(a_k)$, proving \eqref{eq:app_reverse_transport}.
\end{proof}

\subsection{Low-Information Strictification and First-Order Cusp}
\label{app:geometry_strict}

\begin{lemma}[Low-Information Strictification, Local KL Floor, and Cusp]
\label{lem:app_strict_cusp}
Under Assumption~\ref{assump:bpcf}:
\begin{enumerate}
\item \emph{(Low-information covered-face strictification)} There exist a neighborhood $U_{\mathrm{str}} \subseteq \mathcal{W}$ of $w^*$ and constants $\gamma_{\mathrm{str}}, h_0, C_{\mathrm{str}} > 0$ such that for every $w \in U_{\mathrm{str}}$, every $a \in \Pi_{\mathrm{det}}$, every $h \in (0, h_0]$, and every $\lambda = (c, u) \in \Theta$ satisfying $D(c) \le I + \gamma_{\mathrm{str}}$ and $f_a(w, \lambda) \ge -h$, there exists $\lambda' = (c', u) \in \Theta$ with $\|\lambda' - \lambda\| \le C_{\mathrm{str}} h$ and $f_a(w, \lambda') \ge h > 0$.
\item \emph{(Local offline KL floor and global uniqueness gap)} There exists a compact neighborhood $U \subseteq U_{\mathrm{str}}$ of $w^*$ in $\mathcal{W}$ such that $D(c) \ge I/2$ for every $w \in U$ and every $\lambda = (c, u) \in \mathcal{B}_0(w)$ (hence $J(w) \ge I/2$ on $U$). Moreover, for every open neighborhood $U' \subseteq U$ of $w^*$ in $\mathcal{W}$, there exists $\gamma_{U'} > 0$ such that
\begin{equation}
\label{eq:app_global_gap}
\sup_{w \in \mathcal{W} \setminus U'} J(w) \le I - \gamma_{U'}.
\end{equation}
\item \emph{(First-order expansion and cusp)} As $w \to w^*$ in $\mathcal{W}$,
\begin{equation}
\label{eq:app_J_cusp_exp}
J(w) = I + \min_{j \in [J_0]} g_j^\top(w - w^*) + o(\|w - w^*\|).
\end{equation}
Shrinking $U$ if necessary, $U = (w^* + \mathcal{T}) \cap U$, and
\begin{equation}
\label{eq:app_cusp_bound}
I - J(w) \ge \frac{a_*}{2}\|w - w^*\| \qquad (\forall w \in U).
\end{equation}
In particular, for any bounded $v \in \mathcal{T}$ and $a_L := \sqrt{L}/n \to 0$, $w^* + a_L v \in U \subseteq \mathcal{W}$ for all sufficiently large $L$.
\end{enumerate}
\end{lemma}

\begin{proof}
\emph{Part 1.} If $f_a(w, \lambda) \ge h$, take $\lambda' = \lambda$. Assume instead $-h \le f_a(w, \lambda) < h$. We claim that for sufficiently small $U_{\mathrm{str}}$, $\gamma_{\mathrm{str}} > 0$, and $h_0 > 0$, every triple $(w, a, \lambda)$ with $w \in U_{\mathrm{str}}$, $D(c) \le I + \gamma_{\mathrm{str}}$, and $|f_a(w, \lambda)| \le h_0$ satisfies $\|\lambda - \lambda_j^*\| \le \rho_j$ and $\|w - w^*\| \le \rho_j$ for some $j \in [J_0]$ with $a_j = a$ (where $\rho_j, t_j, m_j$ are from Lemma~\ref{lem:app_transport}). Otherwise, there exist sequences $w_k \to w^*$, $a_k \in \Pi_{\mathrm{det}}$, and $\lambda_k = (c_k, u_k) \in \Theta$ with $D(c_k) \le I + 1/k$ and $|f_{a_k}(w_k, \lambda_k)| \le 1/k$ that remain outside every matching transport ball. By finiteness of $\Pi_{\mathrm{det}}$ and compactness of $\Theta$, passing to a subsequence yields a fixed $a \in \Pi_{\mathrm{det}}$ and a limit $\bar{\lambda} = (\bar{c}, \bar{u}) \in \Theta$ satisfying $f_a(w^*, \bar{\lambda}) = 0$ and $D(\bar{c}) \le I = I_0$. Thus $(a, \bar{\lambda})$ is one of the active minimizers $(a_j, \lambda_j^*)$, contradicting separation from its transport ball.

Now shrink $h_0$ so that $2 h_0 / m_j \le t_j$ for all $j \in [J_0]$. Given any qualifying $(w, a_j, \lambda)$ with $-h \le f_{a_j}(w, \lambda) < h$, set $t := 2 h / m_j \in (0, t_j]$ and $c' := c + t d_j$. By Lemma~\ref{lem:app_transport}(1), $\lambda' := (c', u) \in \Theta$ and $f_{a_j}(w, \lambda') \ge f_{a_j}(w, \lambda) + m_j t \ge h > 0$, with $\|\lambda' - \lambda\| = t \le C_{\mathrm{str}} h$, where $C_{\mathrm{str}} := \max_{j \in [J_0]} (2/m_j)$.

\emph{Part 2.} If no compact neighborhood $U \subseteq U_{\mathrm{str}}$ satisfied $D(c) \ge I/2$ on $\mathcal{B}_0(w)$ for all $w \in U$, there would exist $w_k \to w^*$ and $\lambda_k = (c_k, u_k) \in \mathcal{B}_0(w_k)$ with $D(c_k) < I/2$. Passing to a convergent subsequence yields $\bar{\lambda} = (\bar{c}, \bar{u}) \in \mathcal{B}_0(w^*)$ with $D(\bar{c}) \le I/2 < I = I_0$, a contradiction. For \eqref{eq:app_global_gap}, $\mathcal{W} \setminus U'$ is compact and $J$ is upper semicontinuous on $\mathcal{W}$ (Section~\ref{sec:model}); since $w^* \notin \mathcal{W} \setminus U'$ is the unique global maximizer of $J$, $\max_{w \in \mathcal{W} \setminus U'} J(w) < I$.

\emph{Part 3.} For the upper bound in \eqref{eq:app_J_cusp_exp}, take any $w = w^* + \Delta w$ within the intersection of the balls $\|w - w^*\| \le \rho_j$. For each $j \in [J_0]$, forward transport (Lemma~\ref{lem:app_transport}(2)) yields $\lambda_j'(w) = (c_j + t d_j, u_j) \in \Theta$ with $f_{a_j}(w, \lambda_j'(w)) = 0$ and $D(c_j + t d_j) = I + g_j^\top \Delta w + O_\theta(\|\Delta w\|^2)$. Perturbing $c_j + t d_j$ by an arbitrarily small $\xi > 0$ along $d_j$ enters $\mathcal{B}(w)$, so $J(w) \le D(c_j + t d_j)$ and taking the minimum over $j \in [J_0]$ gives $J(w) \le I + \min_j g_j^\top \Delta w + O_\theta(\|\Delta w\|^2)$.

For the matching lower bound, suppose by contradiction that there exist $\eta > 0$ and $w_k \in \mathcal{W} \setminus \{w^*\}$ with $w_k \to w^*$, $a_k := \|w_k - w^*\| \downarrow 0$, and $J(w_k) < I + \min_j g_j^\top(w_k - w^*) - \eta a_k$. Set $v_k := (w_k - w^*)/a_k$ (unit vectors) and pick $\lambda_k = (c_k, u_k) \in \mathcal{B}(w_k)$ with $D(c_k) \le J(w_k) + a_k^2$ and a branch label $a_k' \in \Pi_{\mathrm{det}}$ with $f_{a_k'}(w_k, \lambda_k) > 0$. By the upper bound just proved, $D(c_k) \le I + O(a_k)$. Passing to a subsequence with constant branch label $a \in \Pi_{\mathrm{det}}$ and $\lambda_k \to \bar{\lambda} = (\bar{c}, \bar{u}) \in \Theta$, continuity gives $f_a(w^*, \bar{\lambda}) \ge 0$ and $D(\bar{c}) \le I = I_0$, so $(a, \bar{\lambda}) = (a_j, \lambda_j^*)$ for some $j \in [J_0]$. Reverse transport (Lemma~\ref{lem:app_transport}(3)) then yields $D(c_k) \ge I + a_k g_j^\top v_k + o(a_k) \ge I + \min_{j'} g_{j'}^\top(w_k - w^*) + o(a_k)$, contradicting $D(c_k) \le J(w_k) + a_k^2 < I + \min_{j'} g_{j'}^\top(w_k - w^*) - \eta a_k + a_k^2$ for large $k$. This proves \eqref{eq:app_J_cusp_exp}.

Finally, because $\mathcal{W}$ is a compact polytope, its feasible directions at $w^*$ coincide locally with the tangent cone $\mathcal{T}$: shrinking $U$ ensures $U = (w^* + \mathcal{T}) \cap U$. Applying Assumption~\ref{assump:bpcf}(3) ($\min_j g_j^\top(w - w^*) \le -a_* \|w - w^*\|$ for $w - w^* \in \mathcal{T}$) in \eqref{eq:app_J_cusp_exp} yields \eqref{eq:app_cusp_bound} after shrinking $U$ so that the $o(\|w - w^*\|)$ term is at most $(a_*/2)\|w - w^*\|$.
\end{proof}

\section{Realized Offline Fluctuations and Residual Conic Duality}
\label{app:lp}

We connect the realized historical log-likelihood ratio $Z_n^\theta$ to the Gaussian signed deficit vector and establish strong conic LP duality, the universal decoupling sandwich, and sharp \textsc{SR} equalization loss for the local programs \eqref{eq:local_lp}.

\subsection{Row-Outcome Historical Decomposition and Signed Deficit CLT}
\label{app:lp_clt}

For each stage-state-action row $(h,s,a)$ and each successor state $o$ in its known support $\operatorname{supp}_{h,s,a}$, let $N_{1,h,s,a,o}^{(m)} \in \{0,1\}$ indicate whether offline trajectory $m \in [n]$ visits $(h,s,a)$ at stage $h$ and transitions to $o$, and let $N_{n,h,s,a,o} := \sum_{m=1}^n N_{1,h,s,a,o}^{(m)}$ be the cumulative historical count. Because row indices include the stage $h$, each indicator lies in $\{0,1\}$ with mean $\mathbb{E}_\theta[N_{1,h,s,a,o}^{(m)}] = \omega_{b,h}^P(s,a) P_h^\theta(o\mid s,a)$. Define the total historical count deviation
\[
R_n := \sum_{h,s,a,o} \big|N_{n,h,s,a,o} - n\,\omega_{b,h}^P(s,a) P_h^\theta(o\mid s,a)\big|,
\]
and let $K_{\mathrm{tr}} := \sum_{h,s,a} |\operatorname{supp}_{h,s,a}|$ denote the finite number of supported row-outcome pairs. Recall $B_0 = \log(1/p_{\min})$ from Section~\ref{sec:model} and $X \in \mathbb{R}^{J_0}$, $G \sim \mathcal{N}(0, \operatorname{Cov}_\theta(X)/I)$, $z = -\kappa I\mathbf{1} - G$, and $z_L = (L\mathbf{1} - (Z_n^\theta(\lambda_j^*))_{j=1}^{J_0})/\sqrt{L}$ from Section~\ref{sec:main_theorem}.

\begin{lemma}[Historical Decomposition, Typical-Log Event, and Signed Deficit CLT]
\label{lem:app_hist_clt}
For every $n \ge 1$ and every $\lambda \in \Theta$, the realized historical log-likelihood ratio \eqref{eq:offline_scores} admits the exact decomposition
\begin{equation}
\label{eq:app_Zn_decomp}
Z_n^\theta(\lambda) = n D_b(\theta, \lambda) + \sum_{h,s,a,o} \big(N_{n,h,s,a,o} - n\,\omega_{b,h}^P(s,a) P_h^\theta(o\mid s,a)\big)\log\frac{P_h^\theta(o\mid s,a)}{P_h^\lambda(o\mid s,a)}.
\end{equation}
Consequently, for all $\lambda = (c, u), \lambda' = (c', u') \in \Theta$,
\begin{equation}
\label{eq:app_Zn_lip}
\big|Z_n^\theta(\lambda) - n D_b(\theta, \lambda)\big| \le B_0 R_n,
\qquad
\big|\big(Z_n^\theta(\lambda) - n D_b(\theta, \lambda)\big) - \big(Z_n^\theta(\lambda') - n D_b(\theta, \lambda')\big)\big| \le p_{\min}^{-1} R_n \|c - c'\|_\infty.
\end{equation}
Along $n = \lfloor L/I + \kappa\sqrt{L} \rfloor$ ($L \ge L_0$), define
\begin{equation}
\label{eq:app_Bn}
B_n := 1 + |L - nI| + R_n,
\qquad
\mathcal{E}_L := \Big\{R_n \le C_{\mathrm{log}}\sqrt{L \log(L + e)}\Big\},
\qquad
C_{\mathrm{log}} := K_{\mathrm{tr}}\sqrt{6/I}.
\end{equation}
Then $\mathbb{E}_\theta[R_n^2] = O_\theta(L)$, $\mathbb{E}_\theta[B_n^2] = O_\theta(L)$, $\mathbb{P}_\theta(\mathcal{E}_L^c) = O_\theta(L^{-6})$, $\sup_{L \ge L_0} \mathbb{E}_\theta\|z_L\|^2 < \infty$, and as $\delta \downarrow 0$,
\begin{equation}
\label{eq:app_zL_clt}
\frac{(Z_n^\theta(\lambda_j^*))_{j=1}^{J_0} - n I\mathbf{1}}{\sqrt{L}} \;\Rightarrow\; G,
\qquad
z_L \;\Rightarrow\; z = -\kappa I\mathbf{1} - G.
\end{equation}
\end{lemma}

\begin{proof}
Since the initial-state distribution $\rho_0$ and behavior policy action kernels are identical under $P^\theta$ and $P^\lambda$, they cancel in $Z_n^\theta(\lambda) = \log[P_\theta^b(D_n)/P_\lambda^b(D_n)] = \sum_{h,s,a,o} N_{n,h,s,a,o} \log[P_h^\theta(o\mid s,a)/P_h^\lambda(o\mid s,a)]$. Adding and subtracting $n\,\omega_{b,h}^P(s,a) P_h^\theta(o\mid s,a)$ in each summand and using \eqref{eq:kl_flow} directly yields \eqref{eq:app_Zn_decomp}. Common positive support implies $|\log[P_h^\theta(o\mid s,a)/P_h^\lambda(o\mid s,a)]| \le B_0$ and $|\log P_h^\lambda(o\mid s,a) - \log P_h^{\lambda'}(o\mid s,a)| \le p_{\min}^{-1}|P_h^\lambda(o\mid s,a) - P_h^{\lambda'}(o\mid s,a)|$ on every covered row (while uncovered rows have $N_{n,h,s,a,o} = \omega_{b,h}^P(s,a) = 0$), establishing \eqref{eq:app_Zn_lip}.

Because the trajectories in $D_n$ are i.i.d.\ and $N_{1,h,s,a,o}^{(m)} \in \{0,1\}$, Cauchy--Schwarz gives $\mathbb{E}_\theta[R_n^2] \le K_{\mathrm{tr}} \sum_{h,s,a,o} \operatorname{Var}_\theta(N_{n,h,s,a,o}) \le K_{\mathrm{tr}}^2 n / 4 = O_\theta(L)$. Together with $|L - nI| \le |\kappa| I \sqrt{L} + I$, this gives $\mathbb{E}_\theta[B_n^2] = O_\theta(L)$. For all sufficiently large $L$, $n \le (2/I)L$; applying Hoeffding's inequality to each of the $K_{\mathrm{tr}}$ row-outcome counts at threshold $\sqrt{(6/I) L \log(L + e)}$ and taking a union bound gives
\[
\mathbb{P}_\theta(\mathcal{E}_L^c) \le 2 K_{\mathrm{tr}} \exp\!\left(-\frac{2 (6/I) L \log(L + e)}{n}\right) \le 2 K_{\mathrm{tr}} (L + e)^{-6} = O_\theta(L^{-6}).
\]
By Lemma~\ref{lem:app_face_kkt}(1), $D_b(\theta, \lambda_j^*) = I$ for all $j \in [J_0]$. Each single-trajectory vector $X^{(m)} - I\mathbf{1} \in \mathbb{R}^{J_0}$ is bounded ($\|X^{(m)}\|_\infty \le H B_0$), i.i.d., mean zero, with covariance $\operatorname{Cov}_\theta(X)$. Since $n/L \to 1/I$ and $(L - nI)/\sqrt{L} = -\kappa I + O_\theta(L^{-1/2})$, the Cram\'er--Wold multivariate CLT and Slutsky's theorem establish \eqref{eq:app_zL_clt}. Finally, \eqref{eq:app_Zn_lip} gives $|z_{L,j}| \le (|L - nI| + B_0 R_n)/\sqrt{L} \le (1 + B_0) B_n/\sqrt{L}$, so $\sup_{L \ge L_0} \mathbb{E}_\theta\|z_L\|^2 < \infty$.
\end{proof}

\subsection{Conic LP Duality, Decoupling Sandwich, and \textsc{SR} Equalization}
\label{app:lp_programs}

Recall from \eqref{eq:local_lp}--\eqref{eq:rates} the local signed programs $\mathcal{H}(z, v)$, $\mathcal{C}(z)$, and $s(z)$, the polar cone $\mathcal{T}^\circ$, the residual direction set $\mathcal{R} = \{r \in \Delta_{J_0} : \Gamma^\top r \in \mathcal{T}^\circ\}$, and the rates $d(r) = \max_{\omega \in \mathcal{M}(P)} r^\top K(\omega)$ and $\bar{d} = \max_{r \in \mathcal{R}} d(r)$. Write
\[
A(z, v) := \max_{j \in [J_0]} (z_j - g_j^\top v),
\qquad
\mathcal{V}(z) := \arg\min_{v \in \mathcal{T}} A(z, v).
\]

\begin{lemma}[Strong Residual Duality, Universal Sandwich, and \textsc{SR} Exactness]
\label{lem:app_local_lp}
Under Assumption~\ref{assump:bpcf}, $\mathcal{R}$ is non-empty and compact, and $I \le d(r) \le \bar{d} \le H B_0$ for every $r \in \mathcal{R}$. For every $z \in \mathbb{R}^{J_0}$ and $v \in \mathbb{R}^d$:
\begin{enumerate}
\item \emph{(Attainment, bounded optimizers, and Lipschitz continuity)} The minima defining $\mathcal{H}(z, v)$, $\mathcal{C}(z)$, and $s(z)$ are finite and attained, with $\mathcal{V}(z) \neq \varnothing$. Every $v \in \mathcal{V}(z)$ obeys $\|v\| \le (2/a_*)\|z\|_\infty$, and every optimal pair $(t^*, \omega^*, v^*)$ attaining $\mathcal{C}(z)$ obeys $t^* \le [\|z\|_\infty]_+/I$ and $\|v^*\| \le a_*^{-1}(1 + H B_0 / I)\|z\|_\infty$. Moreover, for all $z, z' \in \mathbb{R}^{J_0}$ and $v, v' \in \mathbb{R}^d$,
\begin{equation}
\label{eq:app_fixed_v_lip}
\big|\mathcal{H}(z', v') - \mathcal{H}(z, v)\big| \le \frac{\|(z' - z) - \Gamma(v' - v)\|_\infty}{I},
\quad
\big|\mathcal{C}(z') - \mathcal{C}(z)\big| \le \frac{\|z' - z\|_\infty}{I},
\quad
\big|s(z') - s(z)\big| \le \|z' - z\|_\infty.
\end{equation}
\item \emph{(Residual-direction strong duality)} The programs $s(z)$ and $\mathcal{C}(z)$ admit the exact dual representations
\begin{equation}
\label{eq:app_CJ_sol}
s(z) = \max_{r \in \mathcal{R}} r^\top z,
\qquad
\mathcal{C}(z) = \max_{r \in \mathcal{R}} \frac{[r^\top z]_+}{d(r)}.
\end{equation}
\item \emph{(Universal decoupling sandwich)} For every $v \in \mathcal{V}(z)$,
\begin{equation}
\label{eq:app_sandwich}
\frac{[s(z)]_+}{\bar{d}} \le \mathcal{C}(z) \le \mathcal{H}(z, v) \le \frac{[s(z)]_+}{I}.
\end{equation}
\item \emph{(Single residual direction, \textsc{SR})} Under the \textsc{SR} condition of Theorem~\ref{thm:main}(3), $\mathcal{R} = \{r\}$ is a singleton, $\mathcal{C}(z) = [r^\top z]_+/d_*$, and $s(z) = r^\top z$. There is a unique linear equalizing shift $v_0(z) \in \mathbb{R}^d$ solving $\Gamma v_0(z) = z - (r^\top z)\mathbf{1}$, satisfying $\mathcal{V}(z) = \{v_0(z)\}$,
\begin{equation}
\label{eq:app_A_loss}
A(z, v) - s(z) = \max_{j \in [J_0]} \big(-g_j^\top(v - v_0(z))\big) \ge a_* \|v - v_0(z)\| \qquad (\forall v \in \mathbb{R}^d),
\end{equation}
and
\begin{equation}
\label{eq:app_CAF_sol}
\mathcal{H}\big(z, v_0(z)\big) = \frac{[r^\top z]_+}{d_{\mathrm{bal}}}.
\end{equation}
Furthermore, $d_* \ge d_{\mathrm{bal}} \ge I$, with $d_* = d_{\mathrm{bal}}$ iff some maximizer $\omega^* \in \mathcal{M}(P)$ of $r^\top K(\omega)$ satisfies $K_1(\omega^*) = \dots = K_{J_0}(\omega^*)$.
\end{enumerate}
\end{lemma}

\begin{proof}
\emph{Part 1.} Since $\omega_b^P \in \mathcal{M}(P)$ satisfies $K(\omega_b^P) = I\mathbf{1}$ (Lemma~\ref{lem:app_face_kkt}(1)), setting $\omega = \omega_b^P$ and $t = [A(z, v)]_+/I$ is feasible in $\mathcal{H}(z, v)$, giving $0 \le \mathcal{H}(z, v) \le [A(z, v)]_+/I$. Writing scaled occupancy flows $y = t\omega$ via the linear flow conservation constraints scaled by $t$, the feasible set of $(t, y)$ intersected with $t \le [A(z, v)]_+/I$ is non-empty and compact, so $\mathcal{H}(z, v)$ is attained.

By the cusp condition (Assumption~\ref{assump:bpcf}(3)), every $v \in \mathcal{T}$ satisfies $\max_j (-g_j^\top v) = -\min_j (g_j^\top v) \ge a_*\|v\|$, hence $A(z, v) \ge a_*\|v\| - \|z\|_\infty$. Any $v \in \mathcal{T}$ with $A(z, v) \le A(z, 0) \le \|z\|_\infty$ therefore satisfies $\|v\| \le (2/a_*)\|z\|_\infty$, so $s(z)$ is attained on a compact set and $\mathcal{V}(z)$ is non-empty and bounded. Likewise, $(t, \omega, v) = ([\|z\|_\infty]_+/I, \omega_b^P, 0)$ is feasible in $\mathcal{C}(z)$, so $\mathcal{C}(z) \le [\|z\|_\infty]_+/I$. For any feasible $(t, \omega, v)$ with $t \le \|z\|_\infty / I$, $t K(\omega) \le t H B_0 \mathbf{1}$ implies $a_*\|v\| - \|z\|_\infty \le A(z, v) \le t H B_0 \le (H B_0/I)\|z\|_\infty$, giving $\|v\| \le a_*^{-1}(1 + H B_0/I)\|z\|_\infty$ and attainment of $\mathcal{C}(z)$ on a compact set.

For \eqref{eq:app_fixed_v_lip}, let $(t, \omega)$ attain $\mathcal{H}(z, v)$ and set $\delta_t := \|[(z' - \Gamma v') - (z - \Gamma v)]_+\|_\infty / I$. By convexity of $\mathcal{M}(P)$, the merged flow $t\omega + \delta_t \omega_b^P$ equals $(t + \delta_t)\omega'$ for some $\omega' \in \mathcal{M}(P)$ (taking $\omega' = \omega_b^P$ if $t + \delta_t = 0$) and satisfies $(t + \delta_t) K(\omega') + \Gamma v' \ge z'$, whence $\mathcal{H}(z', v') \le \mathcal{H}(z, v) + \delta_t$. Interchanging $(z, v)$ and $(z', v')$ gives the first bound in \eqref{eq:app_fixed_v_lip}. Taking $\min_{v \in \mathcal{T}}$ yields $|\mathcal{C}(z') - \mathcal{C}(z)| \le \|z' - z\|_\infty / I$, and $1$-Lipschitzness of $z \mapsto A(z, v)$ in $\|\cdot\|_\infty$ yields $|s(z') - s(z)| \le \|z' - z\|_\infty$.

\emph{Part 2.} Since $\mathcal{M}(P)$ is a non-empty compact polytope, it is the convex hull of finitely many extreme points $\{\omega^{(1)}, \dots, \omega^{(E)}\}$, and $\mathcal{T}$ is a polyhedral cone. Writing $s(z) = \min_{s \in \mathbb{R},\, v \in \mathcal{T}} \{s : s\mathbf{1} + \Gamma v \ge z\}$, its Lagrangian for dual multipliers $r \in \mathbb{R}_{\ge 0}^{J_0}$ is $r^\top z + s(1 - \mathbf{1}^\top r) - (\Gamma^\top r)^\top v$. Minimizing over $s \in \mathbb{R}$ and $v \in \mathcal{T}$ imposes $\mathbf{1}^\top r = 1$ and $(\Gamma^\top r)^\top v \le 0$ for all $v \in \mathcal{T}$, i.e., $r \in \mathcal{R}$. Because the primal is finite and attained, LP strong duality yields $s(z) = \max_{r \in \mathcal{R}} r^\top z$, confirming that $\mathcal{R}$ is non-empty and compact.

Similarly, representing scaled flows $t\omega = \sum_{e=1}^E x_e \omega^{(e)}$ with $x \in \mathbb{R}_{\ge 0}^E$ and $t = \sum_{e=1}^E x_e$ writes $\mathcal{C}(z)$ as the finite-dimensional LP $\min_{x \ge 0,\, v \in \mathcal{T}} \{\mathbf{1}^\top x : \sum_{e=1}^E x_e K(\omega^{(e)}) + \Gamma v \ge z\}$. Forming the Lagrangian $u^\top z + \sum_{e=1}^E x_e(1 - u^\top K(\omega^{(e)})) - (\Gamma^\top u)^\top v$ for $u \in \mathbb{R}_{\ge 0}^{J_0}$ and applying LP strong duality gives
\[
\mathcal{C}(z) = \max_{u \ge 0}\big\{u^\top z : \Gamma^\top u \in \mathcal{T}^\circ,\ u^\top K(\omega) \le 1\ \forall \omega \in \mathcal{M}(P)\big\}.
\]
Every feasible $u$ satisfies $I(\mathbf{1}^\top u) = u^\top K(\omega_b^P) \le 1$. Any nonzero feasible $u$ decomposes uniquely as $u = \alpha r$ with $r \in \mathcal{R}$ and $0 < \alpha \le 1/d(r)$, while $u = 0$ is feasible with value $0$. Maximizing over $\alpha \in [0, 1/d(r)]$ gives $\mathcal{C}(z) = \max_{r \in \mathcal{R}} [r^\top z]_+/d(r)$, proving \eqref{eq:app_CJ_sol}. Moreover, $I = r^\top K(\omega_b^P) \le d(r) = \max_{e \in [E]} r^\top K(\omega^{(e)}) \le H B_0$ for all $r \in \mathcal{R}$, and $d(\cdot)$ is continuous on compact $\mathcal{R}$.

\emph{Part 3.} Choose $r^* \in \mathcal{R}$ attaining $s(z) = (r^*)^\top z$ and any $v \in \mathcal{V}(z)$ (so $A(z, v) = s(z)$). Combining \eqref{eq:app_CJ_sol} with $\mathcal{C}(z) \le \mathcal{H}(z, v) \le [A(z, v)]_+/I$ yields
\[
\frac{[s(z)]_+}{\bar{d}} \le \frac{[(r^*)^\top z]_+}{d(r^*)} \le \mathcal{C}(z) \le \mathcal{H}(z, v) \le \frac{[s(z)]_+}{I},
\]
which is \eqref{eq:app_sandwich}.

\emph{Part 4.} Under \textsc{SR}, $w^* \in \operatorname{ri}(\mathcal{W})$ gives $\mathcal{T} = \mathbb{R}^d$ and $\mathcal{T}^\circ = \{0\}$, so $\mathcal{R} = \{r\}$ is a singleton; hence \eqref{eq:app_CJ_sol} immediately yields $\mathcal{C}(z) = [r^\top z]_+/d_*$ and $s(z) = r^\top z$. Since $\operatorname{rank}(\Gamma) = d = J_0 - 1$ and $\Gamma^\top r = 0$, we have $\operatorname{range}(\Gamma) = \{y \in \mathbb{R}^{J_0} : r^\top y = 0\}$ and $\ker(\Gamma) = \{0\}$. Because $r^\top(z - (r^\top z)\mathbf{1}) = 0$, there is a unique $v_0(z) \in \mathbb{R}^d$ (linear in $z$) satisfying $\Gamma v_0(z) = z - (r^\top z)\mathbf{1}$. For any $v \in \mathbb{R}^d$, substituting $z - \Gamma v = s(z)\mathbf{1} - \Gamma(v - v_0(z))$ and applying Assumption~\ref{assump:bpcf}(3) gives
\[
A(z, v) - s(z) = \max_{j \in [J_0]} \big(-g_j^\top(v - v_0(z))\big) = -\min_{j \in [J_0]} g_j^\top(v - v_0(z)) \ge a_* \|v - v_0(z)\|,
\]
proving \eqref{eq:app_A_loss} and $\mathcal{V}(z) = \{v_0(z)\}$. At $v = v_0(z)$, $t K(\omega) + \Gamma v_0(z) \ge z$ reduces to $t \min_j K_j(\omega) \ge s(z)$, giving \eqref{eq:app_CAF_sol}. Finally, $I \le \min_j K_j(\omega_b^P) \le d_{\mathrm{bal}} \le d_*$; since $r_j > 0$ for all $j$ and $\mathcal{M}(P)$ is compact, $\min_j K_j(\omega) \le r^\top K(\omega)$ achieves equality at a maximizer $\omega^*$ of $r^\top K(\omega)$ iff all coordinates $K_j(\omega^*)$ coincide.
\end{proof}

\section{Composite-Alternative Expansion and \textsc{AF} Localization}
\label{app:af_loc}

In this appendix, we establish a uniform local expansion of the composite-alternative evidence functional over bounded perturbation scales and use it to localize $w_{\mathrm{off}}$ and arbitrary \textsc{AF} outputs $\widehat{w}$.

\subsection{Uniform Composite-Alternative Local Expansion}
\label{app:comp_exp}

Set $a_L := \sqrt{L}/n$ (so $n a_L = \sqrt{L}$ and $a_L = \Theta_\theta(L^{-1/2})$). For any $w \in \mathcal{W}$, define the rescaled shift
\[
v_n(w) := \frac{w - w^*}{a_L} = \frac{n(w - w^*)}{\sqrt{L}},
\qquad
v_{\mathrm{off},n} := v_n(w_{\mathrm{off}}),
\qquad
v_{\mathrm{out},n} := v_n(\widehat{w}).
\]

\begin{lemma}[Uniform Composite-Alternative Expansion]
\label{lem:app_composite_exp}
Under Assumption~\ref{assump:bpcf}, fix any $M_0 > 0$. On the event $\{R_n / \sqrt{L} \le M_0\}$, uniformly over all $v \in \mathcal{T}$ with $\|v\| \le M_0$ (so $w = w^* + a_L v \in U \subseteq \mathcal{W}$ for all sufficiently large $L$), all $t \in [0, M_0]$, and all $\omega \in \mathcal{M}(P)$,
\begin{equation}
\label{eq:app_comp_exp}
\frac{L - \inf_{\lambda \in \mathcal{B}(w)}\!\big[Z_n^\theta(\lambda) + \sqrt{L}\,t D_\omega(\theta, \lambda)\big]}{\sqrt{L}}
= \max_{j \in [J_0]}\!\big\{z_{L,j} - g_j^\top v - t K_j(\omega)\big\} + o_{\theta, M_0}(1),
\end{equation}
where the deterministic remainder $o_{\theta, M_0}(1) \to 0$ as $L \to \infty$ for fixed $(\theta, \kappa, M_0)$.
\end{lemma}

\begin{proof}
Write $\Psi_L(\lambda) := Z_n^\theta(\lambda) + \sqrt{L}\,t D_\omega(\theta, \lambda)$. By common positive support ($p_{\min} > 0$), each row KL $\operatorname{KL}(P_h^\theta(\cdot\mid s,a)\Vert P_h^\lambda(\cdot\mid s,a))$ is uniformly Lipschitz on $\Theta$ with constant at most $p_{\min}^{-1}$ in $\|\cdot\|_\infty$, so $D_\omega(\theta, \cdot)$ is uniformly Lipschitz in $\lambda$ across all $\omega \in \mathcal{M}(P)$ with a constant $C_{\mathrm{KL}} > 0$ independent of $\omega$.

\emph{Lower bound on the left-hand side of \eqref{eq:app_comp_exp}.}
For all sufficiently large $L$, $\|a_L v\| \le \min_j \rho_j$ (Lemma~\ref{lem:app_transport}). For each $j \in [J_0]$, forward transport (Lemma~\ref{lem:app_transport}(2)) yields $\lambda_j'(w) = (c_j + \tau_j d_j, u_j) \in \Theta$ satisfying $f_{a_j}(w, \lambda_j'(w)) = 0$, $\|\lambda_j'(w) - \lambda_j^*\| \le C_j a_L \|v\| = O_{\theta, M_0}(L^{-1/2})$, and $D(c_j + \tau_j d_j) = I + a_L g_j^\top v + O_{\theta, M_0}(a_L^2)$. By Lemma~\ref{lem:app_transport}(1), shifting $c_j + \tau_j d_j$ by an arbitrarily small $\xi > 0$ along $d_j$ enters $\mathcal{B}(w)$; continuity of $\Psi_L$ on $\Theta$ therefore gives $\inf_{\lambda \in \mathcal{B}(w)} \Psi_L(\lambda) \le \Psi_L(\lambda_j'(w))$. Applying \eqref{eq:app_Zn_lip} and uniform Lipschitz continuity of $D_\omega(\theta, \cdot)$, on $\{R_n/\sqrt{L} \le M_0\}$ we obtain
\begin{align*}
\Psi_L\big(\lambda_j'(w)\big) - Z_n^\theta(\lambda_j^*)
&= n\big(D(c_j + \tau_j d_j) - I\big) + \sqrt{L}\,t K_j(\omega) \\
&\quad + O\big(R_n \|\lambda_j'(w) - \lambda_j^*\| + C_{\mathrm{KL}}\sqrt{L}\,t \|\lambda_j'(w) - \lambda_j^*\|\big) \\
&= \sqrt{L}\big(g_j^\top v + t K_j(\omega)\big) + O_{\theta, M_0}\big(n a_L^2 + R_n a_L + \sqrt{L}\,a_L\big) \\
&= \sqrt{L}\big(g_j^\top v + t K_j(\omega)\big) + O_{\theta, M_0}(1),
\end{align*}
since $n a_L^2 = L/n = O_\theta(1)$, $R_n a_L \le M_0 L/n = O_{\theta, M_0}(1)$, and $\sqrt{L}\,a_L = L/n = O_\theta(1)$. Subtracting from $L$, dividing by $\sqrt{L}$, and taking $\max_{j \in [J_0]}$ proves that the left-hand side of \eqref{eq:app_comp_exp} is at least $\max_{j \in [J_0]}\{z_{L,j} - g_j^\top v - t K_j(\omega)\} - O_{\theta, M_0}(L^{-1/2})$.

\emph{Upper bound on the left-hand side of \eqref{eq:app_comp_exp}.}
Suppose for contradiction that there exist $\eta > 0$, a sequence $L_k \to \infty$ (with $n_k = \lfloor L_k/I + \kappa\sqrt{L_k} \rfloor$ and $a_k := \sqrt{L_k}/n_k \downarrow 0$), historical realizations $D_{n_k}$ with $R_{n_k}/\sqrt{L_k} \le M_0$, bounded parameters $v_k \in \mathcal{T}$ ($\|v_k\| \le M_0$, $w_k := w^* + a_k v_k$), $t_k \in [0, M_0]$, $\omega_k \in \mathcal{M}(P)$, and strictly failing alternatives $\lambda_k = (c_k, u_k) \in \mathcal{B}(w_k)$ (with branch labels $a_k' \in \Pi_{\mathrm{det}}$ such that $f_{a_k'}(w_k, \lambda_k) > 0$) satisfying
\begin{equation}
\label{eq:app_comp_contra}
\frac{L_k - \big[Z_{n_k}^\theta(\lambda_k) + \sqrt{L_k}\,t_k D_{\omega_k}(\theta, \lambda_k)\big]}{\sqrt{L_k}}
\ge \max_{j \in [J_0]}\!\big\{z_{L_k, j} - g_j^\top v_k - t_k K_j(\omega_k)\big\} + \eta.
\end{equation}
Because $\|z_{L_k}\|_\infty \le (|L_k - n_k I| + B_0 R_{n_k})/\sqrt{L_k} \le C_{\theta, M_0}$ and $K_j(\omega_k) \le H B_0$, the right-hand side of \eqref{eq:app_comp_contra} is uniformly bounded below, whence $Z_{n_k}^\theta(\lambda_k) + \sqrt{L_k}\,t_k D_{\omega_k}(\theta, \lambda_k) \le L_k + C_{\theta, M_0}\sqrt{L_k}$. Using $D_{\omega_k} \ge 0$ and \eqref{eq:app_Zn_lip} gives
\[
D(c_k) \le \frac{L_k + C_{\theta, M_0}\sqrt{L_k} + B_0 R_{n_k}}{n_k} = I + O_{\theta, M_0}\big(L_k^{-1/2}\big).
\]
By finiteness of $\Pi_{\mathrm{det}}$ and compactness of $\Theta$, $[0, M_0]$, $\mathcal{M}(P)$, and $\{v \in \mathcal{T} : \|v\| \le M_0\}$, pass to a subsequence along which $a_k' \equiv a \in \Pi_{\mathrm{det}}$ is constant and $\lambda_k \to \bar{\lambda} = (\bar{c}, \bar{u}) \in \Theta$. Continuity gives $f_a(w^*, \bar{\lambda}) \ge 0$ and $D(\bar{c}) \le I = I_0$, so $(a, \bar{\lambda}) = (a_j, \lambda_j^*)$ for some $j \in [J_0]$. Applying reverse transport (Lemma~\ref{lem:app_transport}(3)) along $w_k = w^* + a_k v_k$ and $\lambda_k \to \lambda_j^*$ yields
\[
n_k\big(D(c_k) - I\big) \ge n_k\big(a_k g_j^\top v_k + o(a_k)\big) = \sqrt{L_k}\,g_j^\top v_k + o\big(\sqrt{L_k}\big).
\]
Furthermore, \eqref{eq:app_Zn_lip} and uniform Lipschitz continuity of $D_{\omega_k}(\theta, \cdot)$ give
\begin{align*}
\big|\big(Z_{n_k}^\theta(\lambda_k) - n_k D(c_k)\big) - \big(Z_{n_k}^\theta(\lambda_j^*) - n_k I\big)\big| &\le p_{\min}^{-1} R_{n_k}\|\lambda_k - \lambda_j^*\|_\infty = o\big(\sqrt{L_k}\big), \\
\sqrt{L_k}\,t_k\big|D_{\omega_k}(\theta, \lambda_k) - K_j(\omega_k)\big| &\le C_{\mathrm{KL}} M_0 \sqrt{L_k}\|\lambda_k - \lambda_j^*\| = o\big(\sqrt{L_k}\big),
\end{align*}
since $\lambda_k \to \lambda_j^*$. Summing these estimates produces
\[
Z_{n_k}^\theta(\lambda_k) + \sqrt{L_k}\,t_k D_{\omega_k}(\theta, \lambda_k) \ge Z_{n_k}^\theta(\lambda_j^*) + \sqrt{L_k}\big(g_j^\top v_k + t_k K_j(\omega_k)\big) - o\big(\sqrt{L_k}\big).
\]
Subtracting from $L_k$ and dividing by $\sqrt{L_k}$ gives an upper bound of $z_{L_k, j} - g_j^\top v_k - t_k K_j(\omega_k) + o(1)$, contradicting \eqref{eq:app_comp_contra} for all large $k$.
\end{proof}

\subsection{Realized Score Localization and \textsc{AF} Deficit Equalization}
\label{app:af_equalize_sub}

\begin{lemma}[Realized Score Localization and \textsc{AF} Equalization]
\label{lem:app_af_equalize}
Under Assumption~\ref{assump:bpcf}, for any fixed $\kappa \in \mathbb{R}$ along $n = \lfloor L/I + \kappa\sqrt{L} \rfloor$:
\begin{enumerate}
\item \emph{(Uniform score approximation and deterministic typical-log localization)} Across all $w \in \mathcal{W}$,
\begin{equation}
\label{eq:app_Mn_unif}
\sup_{w \in \mathcal{W}} \big|M_n(w) - n J(w)\big| \le B_0 R_n.
\end{equation}
For all sufficiently large $L$, on the typical-log event $\mathcal{E}_L$ of \eqref{eq:app_Bn}, we have $w_{\mathrm{off}} \in U$, $J(w_{\mathrm{off}}) \ge I/2$, and $\|w_{\mathrm{off}} - w^*\| \le (4 B_0 / a_*) R_n / n$. In particular, $w_{\mathrm{off}} \xrightarrow{\mathbb{P}_\theta} w^*$ and $v_{\mathrm{off},n} = O_p(1)$.
\item \emph{(Local score expansion and offline optimum)} On $\{R_n/\sqrt{L} \le M_0\}$ and uniformly over $v \in \mathcal{T}$ with $\|v\| \le M_0$,
\begin{equation}
\label{eq:app_Mn_local_exp}
\frac{L - M_n(w^* + a_L v)}{\sqrt{L}} = A(z_L, v) + o_{\theta, M_0}(1),
\end{equation}
and the realized offline maximizer $w_{\mathrm{off}}$ satisfies
\begin{equation}
\label{eq:app_voff_limit}
\frac{L - M_n(w_{\mathrm{off}})}{\sqrt{L}} = s(z_L) + o_p(1),
\qquad
A(z_L, v_{\mathrm{off},n}) = s(z_L) + o_p(1).
\end{equation}
\item \emph{(\textsc{AF} localization and \textsc{SR} equalization)} For any sequence $\{\mathsf{A}_\delta\} \in \textsc{AF}$ satisfying \eqref{eq:af_def}, we have $\widehat{w} \xrightarrow{\mathbb{P}_\theta} w^*$, $v_{\mathrm{out},n} = O_p(1)$, and $A(z_L, v_{\mathrm{out},n}) = s(z_L) + o_p(1)$. Under the \textsc{SR} condition of Theorem~\ref{thm:main}(3), both $w_{\mathrm{off}}$ and $\widehat{w}$ localize to the unique equalizing shift $v_0(z_L)$:
\begin{equation}
\label{eq:app_vout_equalize}
v_{\mathrm{off},n} - v_0(z_L) = o_p(1),
\qquad
v_{\mathrm{out},n} - v_0(z_L) = o_p(1),
\end{equation}
and all $J_0$ branch deficits equalize at the critical scale:
\begin{equation}
\label{eq:app_branch_equalize}
z_L - \Gamma v_{\mathrm{out},n} = (r^\top z_L)\mathbf{1} + o_p(1)\mathbf{1}.
\end{equation}
\end{enumerate}
\end{lemma}

\begin{proof}
\emph{Part 1.} Because $I < \infty$, $\mathcal{B}(w) \neq \varnothing$ for every $w \in \mathcal{W}$. By \eqref{eq:app_Zn_lip}, $|Z_n^\theta(\lambda) - n D_b(\theta, \lambda)| \le B_0 R_n$ holds uniformly on $\Theta$. Taking infima over the same non-empty set $\mathcal{B}(w)$ is $1$-Lipschitz in the supremum norm, yielding \eqref{eq:app_Mn_unif}.

By optimality of $w_{\mathrm{off}}$, $M_n(w_{\mathrm{off}}) \ge M_n(w^*)$. Applying \eqref{eq:app_Mn_unif} at $w_{\mathrm{off}}$ and $w^*$ (where $J(w^*) = I$) gives
\begin{equation}
\label{eq:app_J_woff}
n J(w_{\mathrm{off}}) \ge M_n(w_{\mathrm{off}}) - B_0 R_n \ge M_n(w^*) - B_0 R_n \ge n I - 2 B_0 R_n.
\end{equation}
On $\mathcal{E}_L$, $2 B_0 R_n / n = O_\theta(\sqrt{\log L / L}) \to 0$; for all sufficiently large $L$, $2 B_0 R_n / n < \gamma_U$ (Lemma~\ref{lem:app_strict_cusp}(2)), forcing $w_{\mathrm{off}} \in U$ and $J(w_{\mathrm{off}}) \ge I/2$. The cusp bound \eqref{eq:app_cusp_bound} and \eqref{eq:app_J_woff} then yield $n(a_*/2)\|w_{\mathrm{off}} - w^*\| \le 2 B_0 R_n$, i.e., $\|w_{\mathrm{off}} - w^*\| \le (4 B_0 / a_*) R_n / n$. Since $\mathbb{P}_\theta(\mathcal{E}_L) \to 1$ and $R_n/\sqrt{L} = O_p(1)$, we obtain $w_{\mathrm{off}} \xrightarrow{\mathbb{P}_\theta} w^*$ and $v_{\mathrm{off},n} = O_p(1)$.

\emph{Part 2.} Setting $t = 0$ in Lemma~\ref{lem:app_composite_exp} directly yields \eqref{eq:app_Mn_local_exp}. Notice that for any random sequence $V_L \in \mathcal{T}$ with $V_L = O_p(1)$ (and $w^* + a_L V_L \in U$ with probability tending to $1$), given any $\varepsilon, \zeta > 0$ one chooses $M_0$ large enough that $\mathbb{P}_\theta(\max(\|V_L\|, R_n/\sqrt{L}) > M_0) \le \varepsilon$ for all large $L$, and then chooses $L$ large enough that the deterministic $o_{\theta, M_0}(1)$ term is below $\zeta$; hence $(L - M_n(w^* + a_L V_L))/\sqrt{L} = A(z_L, V_L) + o_p(1)$.

Now select any measurable $v_L^* \in \mathcal{V}(z_L)$ (non-empty by Lemma~\ref{lem:app_local_lp}(1)). Since $\|v_L^*\| \le (2/a_*)\|z_L\|_\infty = O_p(1)$, Lemma~\ref{lem:app_strict_cusp}(3) ensures $\widetilde{w}_L := w^* + a_L v_L^* \in U \subseteq \mathcal{W}$ with probability tending to $1$, and on $\{w_{\mathrm{off}} \in U\}$ we also have $v_{\mathrm{off},n} \in \mathcal{T}$. Since $M_n(w_{\mathrm{off}}) \ge M_n(\widetilde{w}_L)$ whenever $\widetilde{w}_L \in \mathcal{W}$, applying \eqref{eq:app_Mn_local_exp} to both $v_{\mathrm{off},n}$ and $v_L^*$ gives
\[
s(z_L) \le A(z_L, v_{\mathrm{off},n}) = \frac{L - M_n(w_{\mathrm{off}})}{\sqrt{L}} + o_p(1) \le \frac{L - M_n(\widetilde{w}_L)}{\sqrt{L}} + o_p(1) = A(z_L, v_L^*) + o_p(1) = s(z_L) + o_p(1),
\]
proving \eqref{eq:app_voff_limit}.

\emph{Part 3.} For any sequence $\{\mathsf{A}_\delta\} \in \textsc{AF}$, combining \eqref{eq:af_def} with \eqref{eq:app_Mn_unif} and $M_n(w_{\mathrm{off}}) \ge M_n(w^*)$ gives
\begin{equation}
\label{eq:app_J_what}
n J(\widehat{w}) \ge M_n(\widehat{w}) - B_0 R_n = M_n(w_{\mathrm{off}}) - \Delta_n - B_0 R_n \ge n I - 2 B_0 R_n - \Delta_n.
\end{equation}
Because $(2 B_0 R_n + \Delta_n)/n \xrightarrow{\mathbb{P}_\theta} 0$, the global gap \eqref{eq:app_global_gap} implies $\widehat{w} \xrightarrow{\mathbb{P}_\theta} w^*$, so $\mathbb{P}_\theta(\widehat{w} \in U) \to 1$. On $\{\widehat{w} \in U\}$, we have $v_{\mathrm{out},n} \in \mathcal{T}$, and the cusp bound \eqref{eq:app_cusp_bound} with \eqref{eq:app_J_what} gives $\|v_{\mathrm{out},n}\| \le (2/a_*)(2 B_0 R_n + \Delta_n)/\sqrt{L} = O_p(1)$. Applying \eqref{eq:app_Mn_local_exp} to $v_{\mathrm{out},n}$ and substituting \eqref{eq:af_def} and \eqref{eq:app_voff_limit} yields
\[
A(z_L, v_{\mathrm{out},n}) = \frac{L - M_n(\widehat{w})}{\sqrt{L}} + o_p(1) = \frac{L - M_n(w_{\mathrm{off}})}{\sqrt{L}} + \frac{\Delta_n}{\sqrt{L}} + o_p(1) = s(z_L) + o_p(1).
\]
Finally, under \textsc{SR}, substituting $A(z_L, v_{\mathrm{off},n}) - s(z_L) = o_p(1)$ and $A(z_L, v_{\mathrm{out},n}) - s(z_L) = o_p(1)$ into the sharp penalty \eqref{eq:app_A_loss} immediately yields \eqref{eq:app_vout_equalize}. Since $z_L - \Gamma v_0(z_L) = (r^\top z_L)\mathbf{1}$, \eqref{eq:app_vout_equalize} implies \eqref{eq:app_branch_equalize}.
\end{proof}

\section{Matching PAC Lower Bounds via Strictified Grids}
\label{app:lower_bound}

We derive matching $(\epsilon,\delta)$-PAC lower bounds directly from \eqref{eq:joint_pac} for all globally $(\epsilon,\delta)$-PAC sequences and all \textsc{AF} sequences under Assumption~\ref{assump:bpcf} (\textsc{BPC-F}).

\subsection{Stopping-Time Change of Measure and Outer Localization}
\label{app:lb_change}

Denote online episode $s \ge 1$ by $(S_{s,1}, A_{s,1}, \dots, S_{s,H}, A_{s,H}, S_{s,H+1})$. For any pre-fixed alternative $\lambda \in \Theta$ and online episode $t \ge 0$, define the full-path (offline plus online) log-likelihood ratio
\begin{equation}
\label{eq:app_Ft_def}
F_t^\theta(\lambda) := Z_n^\theta(\lambda) + \sum_{s=1}^t \sum_{h=1}^H \log\frac{P_h^\theta(S_{s,h+1} \mid S_{s,h}, A_{s,h})}{P_h^\lambda(S_{s,h+1} \mid S_{s,h}, A_{s,h})}.
\end{equation}

\begin{lemma}[Fixed-Alternative Stopping-Time Change of Measure]
\label{lem:app_com}
For any fixed integer $n \ge 0$, confidence $\delta \in (0, 1/2)$, algorithm $\mathsf{A}$ satisfying \eqref{eq:joint_pac} uniformly over $\Theta$ with a.s.\ finite stopping time $\tau$, any pre-fixed $\lambda \in \Theta$, and any $h > 0$,
\begin{equation}
\label{eq:app_com}
\mathbb{P}_\theta\big(\lambda \in \mathcal{B}(\widehat{w}),\; F_\tau^\theta(\lambda) < L - h\big) \le e^{-h}.
\end{equation}
\end{lemma}

\begin{proof}
Fix $\lambda \in \Theta$ and set $E_\lambda := \{\lambda \in \mathcal{B}(\widehat{w})\}$. Because $\theta$ and $\lambda$ share the same known transition support ($p_{\min} > 0$) while the initial distribution $\rho_0$, behavior policy $b$, fixed sample size $n$, adaptive online action-selection kernels, and private randomization distribution are identical under $\mathbb{P}_\theta$ and $\mathbb{P}_\lambda$, $\mathbb{P}_\theta|_{\mathcal{F}_t}$ is absolutely continuous with respect to $\mathbb{P}_\lambda|_{\mathcal{F}_t}$ with Radon--Nikodym derivative $\exp(F_t^\theta(\lambda))$ for every integer $t \ge 0$. Since $E_\lambda \cap \{\tau = t, F_t^\theta(\lambda) < L - h\} \in \mathcal{F}_t$ and $\tau < \infty$ almost surely under both $\mathbb{P}_\theta$ and $\mathbb{P}_\lambda$, summing over $t \ge 0$ gives
\[
\mathbb{P}_\theta\big(E_\lambda,\, F_\tau^\theta(\lambda) < L - h\big)
= \sum_{t=0}^\infty \mathbb{E}_\lambda\!\left[\mathbf{1}_{E_\lambda,\, \tau = t,\, F_t^\theta(\lambda) < L - h}\, e^{F_t^\theta(\lambda)}\right]
\le e^{L - h} \sum_{t=0}^\infty \mathbb{P}_\lambda(E_\lambda,\, \tau = t)
= e^{L - h} \mathbb{P}_\lambda(E_\lambda)
\le e^{L - h} \delta = e^{-h},
\]
where the final inequality applies \eqref{eq:joint_pac} at the same fixed input $n$.
\end{proof}

\begin{lemma}[Outer Localization for Low-Cost PAC Sequences]
\label{lem:app_outer_loc}
Under Assumption~\ref{assump:bpcf}, consider any sequence $\{\mathsf{A}_\delta\}$ of $(\epsilon,\delta)$-PAC algorithms along $n = \lfloor L/I + \kappa\sqrt{L} \rfloor$ satisfying $\mathbb{E}_\theta[\tau] = O_\theta(\sqrt{L})$. Then $\widehat{w} \xrightarrow{\mathbb{P}_\theta} w^*$; in particular, $\mathbb{P}_\theta(\widehat{w} \in U) \to 1$ for the compact neighborhood $U$ of Lemma~\ref{lem:app_strict_cusp}.
\end{lemma}

\begin{proof}
By Markov's inequality, $\mathbb{E}_\theta[\tau] = O_\theta(\sqrt{L})$ implies $\tau/\sqrt{L} = O_p(1)$ and $\tau/L \xrightarrow{\mathbb{P}_\theta} 0$. Let $U' \subseteq U$ be any open neighborhood of $w^*$ in $\mathcal{W}$. By Lemma~\ref{lem:app_strict_cusp}(2) (\eqref{eq:app_global_gap}), $\sup_{w \in \mathcal{W} \setminus U'} J(w) \le I - \gamma_{U'}$ with $\gamma_{U'} > 0$. For each $w \in \mathcal{W} \setminus U'$, choose a fixed $\lambda_w \in \mathcal{B}(w)$ satisfying $D_b(\theta, \lambda_w) \le I - \gamma_{U'}/2$. Because $w' \mapsto \max_{a \in \Pi_{\mathrm{det}}} f_a(w', \lambda_w)$ is continuous, $O_w := \{w' \in \mathcal{W} : \lambda_w \in \mathcal{B}(w')\}$ is an open neighborhood of $w$. By compactness of $\mathcal{W} \setminus U'$, finitely many sets $O_{w_1}, \dots, O_{w_K}$ cover $\mathcal{W} \setminus U'$. Let $\lambda^{(k)} := \lambda_{w_k}$ ($k \in [K]$). Since each episode log-likelihood ratio is bounded by $H B_0$, \eqref{eq:app_Zn_lip} gives
\[
\frac{F_\tau^\theta(\lambda^{(k)})}{L} \le \frac{n}{L} D_b(\theta, \lambda^{(k)}) + \frac{B_0 R_n}{L} + \frac{H B_0 \tau}{L} \xrightarrow{\mathbb{P}_\theta} \frac{D_b(\theta, \lambda^{(k)})}{I} \le 1 - \frac{\gamma_{U'}}{2I} < 1.
\]
Setting $h := \log(L + e) = o(L)$, we obtain $\mathbb{P}_\theta(F_\tau^\theta(\lambda^{(k)}) \ge L - h) \to 0$ for each $k \in [K]$. Because $\widehat{w} \in \mathcal{W} \setminus U'$ implies $\lambda^{(k)} \in \mathcal{B}(\widehat{w})$ for at least one $k \in [K]$, a union bound with Lemma~\ref{lem:app_com} yields
\[
\mathbb{P}_\theta(\widehat{w} \notin U')
\le \sum_{k=1}^K \left[\mathbb{P}_\theta\big(\lambda^{(k)} \in \mathcal{B}(\widehat{w}),\, F_\tau^\theta(\lambda^{(k)}) < L - h\big) + \mathbb{P}_\theta\big(F_\tau^\theta(\lambda^{(k)}) \ge L - h\big)\right]
\le K e^{-h} + o(1) \longrightarrow 0.
\]
Since $U'$ is arbitrary, $\widehat{w} \xrightarrow{\mathbb{P}_\theta} w^*$.
\end{proof}

\subsection{Pre-Fixed Strictified Grid, Uniform Stopped Martingale, and Empirical Constraint}
\label{app:lb_grid}

For each online episode $s \ge 1$, let $\omega_s \in \mathcal{M}(P)$ denote the true conditional occupancy measure of the algorithm's episode-$s$ policy given $\mathcal{F}_{s-1}$, with coordinates $\omega_{s,h}(s', a') := \mathbb{P}_\theta(S_{s,h} = s', A_{s,h} = a' \mid \mathcal{F}_{s-1})$. Because initial transitions and flow conservation hold conditionally on $\mathcal{F}_{s-1}$ for any adaptive episode-$s$ policy, $\omega_s \in \mathcal{M}(P)$ a.s., and the conditional expected episode-$s$ KL against any fixed $\lambda \in \Theta$ equals $D_{\omega_s}(\theta, \lambda)$.

For each supported row-outcome pair $(h, s', a', o)$, define the centered online transition indicator
\[
\xi_{s,h,s',a',o} := \mathbf{1}\{S_{s,h} = s',\, A_{s,h} = a',\, S_{s,h+1} = o\} - \omega_{s,h}(s', a') P_h^\theta(o \mid s', a'),
\]
which satisfies $\mathbb{E}_\theta[\xi_{s,h,s',a',o} \mid \mathcal{F}_{s-1}] = 0$ and $|\xi_{s,h,s',a',o}| \le 1$ a.s. Setting $M_{t,h,s',a',o} := \sum_{s=1}^t \xi_{s,h,s',a',o}$ and
\[
W_t(\lambda) := \sum_{h,s',a',o} M_{t,h,s',a',o} \log\frac{P_h^\theta(o \mid s', a')}{P_h^\lambda(o \mid s', a')},
\]
the full-path log-likelihood ratio \eqref{eq:app_Ft_def} decomposes identically for every $\lambda \in \Theta$ and $t \ge 0$ as
\begin{equation}
\label{eq:app_Ft_mg_decomp}
F_t^\theta(\lambda) = Z_n^\theta(\lambda) + \sum_{s=1}^t D_{\omega_s}(\theta, \lambda) + W_t(\lambda).
\end{equation}

\begin{lemma}[Pre-Fixed Grid Evidence Bound and Empirical Branch Constraint]
\label{lem:app_emp_constraint}
Under Assumption~\ref{assump:bpcf}, consider any $(\epsilon,\delta)$-PAC sequence $\{\mathsf{A}_\delta\}$ along $n = \lfloor L/I + \kappa\sqrt{L} \rfloor$ satisfying $\mathbb{E}_\theta[\tau] = O_\theta(\sqrt{L})$. Let $\xi_L := (n + L + 2)^{-2}$.
\begin{enumerate}
\item \emph{(Uniform stopped martingale)} The online noise process obeys
\begin{equation}
\label{eq:app_stopped_mg}
\mathbb{E}_\theta\!\left[\sup_{\lambda \in \Theta} |W_\tau(\lambda)|\right] \le B_0 K_{\mathrm{tr}} \sqrt{\mathbb{E}_\theta[\tau]} = O_\theta(L^{1/4}).
\end{equation}
\item \emph{(Low-information grid transfer)} There exist constants $c_h, C_1 > 0$ (depending only on known problem parameters and the local geometry of Lemma~\ref{lem:app_strict_cusp}) and an event $\mathcal{E}_{\mathrm{grid}}$ with $\mathbb{P}_\theta(\mathcal{E}_{\mathrm{grid}}^c) = O_\theta(L^{-5})$ such that on $\mathcal{E}_{\mathrm{grid}} \cap \{\widehat{w} \in U\}$, setting $h := c_h \log(L + e)$, every closed alternative $\lambda \in \mathcal{B}_0(\widehat{w})$ with $D_b(\theta, \lambda) \le I + \gamma_{\mathrm{str}}$ satisfies
\begin{equation}
\label{eq:app_grid_transfer}
F_\tau^\theta(\lambda) \ge L - h - C_1 (n + \tau) \xi_L.
\end{equation}
\item \emph{(Localization and empirical branch-wise constraint)} We have $v_{\mathrm{out},n} = O_p(1)$, and simultaneously across all $j \in [J_0]$,
\begin{equation}
\label{eq:app_emp_ineq}
\frac{1}{\sqrt{L}}\sum_{s=1}^\tau K(\omega_s) + \Gamma v_{\mathrm{out},n} \ge z_L - o_p(1)\mathbf{1}.
\end{equation}
\end{enumerate}
\end{lemma}

\begin{proof}
\emph{Part 1.} Fix any supported tuple $(h, s', a', o)$ and any deterministic truncation $m \ge 1$. Writing $M_{\tau \wedge m, h, s', a', o} = \sum_{s=1}^m \mathbf{1}\{\tau \ge s\} \xi_{s,h,s',a',o}$ and noting $\{\tau \ge s\} = \{\tau \le s - 1\}^c \in \mathcal{F}_{s-1}$, $L^2$-orthogonality of martingale differences gives
\[
\mathbb{E}_\theta\big[M_{\tau \wedge m, h, s', a', o}^2\big]
= \sum_{s=1}^m \mathbb{E}_\theta\big[\mathbf{1}\{\tau \ge s\}\,\xi_{s,h,s',a',o}^2\big]
\le \mathbb{E}_\theta[\tau \wedge m].
\]
Since $\tau < \infty$ a.s., $M_{\tau \wedge m, h, s', a', o}^2 \to M_{\tau, h, s', a', o}^2$ a.s.\ as $m \to \infty$. Fatou's lemma yields $\mathbb{E}_\theta[M_{\tau, h, s', a', o}^2] \le \mathbb{E}_\theta[\tau]$, and Cauchy--Schwarz gives $\mathbb{E}_\theta|M_{\tau, h, s', a', o}| \le \sqrt{\mathbb{E}_\theta[\tau]}$. Because $|\log[P_h^\theta(o\mid s',a')/P_h^\lambda(o\mid s',a')]| \le B_0$ for every $\lambda \in \Theta$, summing over all $K_{\mathrm{tr}}$ supported row-outcome pairs establishes \eqref{eq:app_stopped_mg}.

\emph{Part 2.} Let $d_\Theta := K_{\mathrm{tr}}$ denote the ambient parameter dimension of $\Theta$, and cover compact $\Theta$ with a deterministic $\xi_L$-net $\mathcal{N}_L \subset \Theta$ (in the norm $\|\cdot\|$ used in Lemma~\ref{lem:app_strict_cusp}) of cardinality $|\mathcal{N}_L| \le C_\Theta \xi_L^{-d_\Theta} = O_\theta(L^{2 d_\Theta})$. Set $c_h := 2 d_\Theta + 5$, $h := c_h \log(L + e)$, and define the pre-fixed grid event
\[
\mathcal{E}_{\mathrm{grid}} := \bigcap_{\lambda'' \in \mathcal{N}_L} \big\{\lambda'' \in \mathcal{B}(\widehat{w}) \implies F_\tau^\theta(\lambda'') \ge L - h\big\}.
\]
Applying Lemma~\ref{lem:app_com} to each $\lambda'' \in \mathcal{N}_L$ and taking a union bound yields $\mathbb{P}_\theta(\mathcal{E}_{\mathrm{grid}}^c) \le |\mathcal{N}_L| e^{-h} = O_\theta(L^{-5})$.

Because each policy value $V_\lambda(\pi)$ is multilinear in transition rows with rewards in $[0,1]$, there exists a global Lipschitz constant $L_f^{\mathrm{alt}} > 0$ such that $|f_a(w, \lambda) - f_a(w, \lambda')| \le L_f^{\mathrm{alt}}\|\lambda - \lambda'\|$ for all $w \in \mathcal{W}$, $a \in \Pi_{\mathrm{det}}$, and $\lambda, \lambda' \in \Theta$. For all sufficiently large $L$, $h_{\mathrm{str}} := 2 L_f^{\mathrm{alt}} \xi_L \le h_0$ (Lemma~\ref{lem:app_strict_cusp}(1)). Now work on $\mathcal{E}_{\mathrm{grid}} \cap \{\widehat{w} \in U\}$ and take any $\lambda \in \mathcal{B}_0(\widehat{w})$ with $D_b(\theta, \lambda) \le I + \gamma_{\mathrm{str}}$, choosing $a \in \Pi_{\mathrm{det}}$ with $f_a(\widehat{w}, \lambda) \ge 0$. By Lemma~\ref{lem:app_strict_cusp}(1), there exists $\lambda' \in \Theta$ with $\|\lambda' - \lambda\| \le C_{\mathrm{str}} h_{\mathrm{str}} = 2 C_{\mathrm{str}} L_f^{\mathrm{alt}} \xi_L$ and $f_a(\widehat{w}, \lambda') \ge h_{\mathrm{str}} = 2 L_f^{\mathrm{alt}} \xi_L$. Picking a nearest net point $\lambda'' \in \mathcal{N}_L$ with $\|\lambda'' - \lambda'\| \le \xi_L$ gives
\[
f_a(\widehat{w}, \lambda'') \ge f_a(\widehat{w}, \lambda') - L_f^{\mathrm{alt}}\|\lambda'' - \lambda'\| \ge L_f^{\mathrm{alt}} \xi_L > 0,
\]
so $\lambda'' \in \mathcal{B}(\widehat{w})$ and hence $F_\tau^\theta(\lambda'') \ge L - h$ on $\mathcal{E}_{\mathrm{grid}}$. Since every single-step log-likelihood ratio is $p_{\min}^{-1}$-Lipschitz in $\|\cdot\|_\infty$ and each trajectory has $H$ steps, $F_\tau^\theta(\cdot)$ is $C_{\mathrm{LLR}}(n + \tau)$-Lipschitz on $\Theta$ for a constant $C_{\mathrm{LLR}}$ depending only on $(H, p_{\min})$ and norm equivalence. Using $\|\lambda'' - \lambda\| \le (1 + 2 C_{\mathrm{str}} L_f^{\mathrm{alt}})\xi_L$ yields \eqref{eq:app_grid_transfer} with $C_1 := C_{\mathrm{LLR}}(1 + 2 C_{\mathrm{str}} L_f^{\mathrm{alt}})$.

\emph{Part 3.} On $\mathcal{E}_{\mathrm{grid}} \cap \{\widehat{w} \in U\}$, since $J(\widehat{w}) \le I$, every strictly failing $\lambda \in \mathcal{B}(\widehat{w})$ with $D_b(\theta, \lambda) \le J(\widehat{w}) + \gamma_{\mathrm{str}}$ satisfies \eqref{eq:app_grid_transfer}. Using \eqref{eq:app_Zn_lip} and the deterministic online bound $|F_\tau^\theta(\lambda) - Z_n^\theta(\lambda)| \le H B_0 \tau$, taking the infimum over such $\lambda$ yields
\[
n J(\widehat{w}) \ge L - h - B_0 R_n - H B_0 \tau - C_1 (n + \tau) \xi_L.
\]
Combining with the cusp bound \eqref{eq:app_cusp_bound} ($n (a_*/2)\|\widehat{w} - w^*\| \le n(I - J(\widehat{w}))$) and dividing by $\sqrt{L}$ gives
\[
\frac{a_*}{2}\|v_{\mathrm{out},n}\| \le \frac{|n I - L| + h + B_0 R_n + H B_0 \tau + C_1 (n + \tau) \xi_L}{\sqrt{L}} = O_p(1),
\]
since $|n I - L| = O_\theta(\sqrt{L})$, $h = O(\log L)$, $R_n = O_p(\sqrt{L})$, $\tau = O_p(\sqrt{L})$, and $(n + \tau)\xi_L = O_p(L^{-1})$. Hence $v_{\mathrm{out},n} = O_p(1)$ and $\|\widehat{w} - w^*\| = O_p(a_L) = O_p(L^{-1/2})$.

Consequently, with probability tending to $1$, $\widehat{w} \in U$, $\mathcal{E}_{\mathrm{grid}}$ holds, and $\|\widehat{w} - w^*\| \le \min_{j \in [J_0]} \rho_j$ (Lemma~\ref{lem:app_transport}). On this event, for each $j \in [J_0]$, forward transport (Lemma~\ref{lem:app_transport}(2)) yields $\lambda_j'(\widehat{w}) = (c_j + \tau_j d_j, u_j) \in \mathcal{B}_0(\widehat{w})$ with $\|\lambda_j'(\widehat{w}) - \lambda_j^*\| \le C_j \|\widehat{w} - w^*\| = O_p(L^{-1/2})$ and
\[
D_b\big(\theta, \lambda_j'(\widehat{w})\big) = I + g_j^\top(\widehat{w} - w^*) + O_\theta\big(\|\widehat{w} - w^*\|^2\big) = I + a_L g_j^\top v_{\mathrm{out},n} + O_p(L^{-1}).
\]
In particular, $D_b(\theta, \lambda_j'(\widehat{w})) \le I + \gamma_{\mathrm{str}}$ with probability tending to $1$, so \eqref{eq:app_grid_transfer} applies to $\lambda_j'(\widehat{w})$. Decomposing $F_\tau^\theta(\lambda_j'(\widehat{w}))$ via \eqref{eq:app_Ft_mg_decomp}:
\begin{itemize}
\item By \eqref{eq:app_Zn_lip}, $Z_n^\theta(\lambda_j'(\widehat{w})) = Z_n^\theta(\lambda_j^*) + n(D_b(\theta, \lambda_j'(\widehat{w})) - I) + O(R_n\|\lambda_j'(\widehat{w}) - \lambda_j^*\|) = Z_n^\theta(\lambda_j^*) + \sqrt{L}\,g_j^\top v_{\mathrm{out},n} + O_p(1)$.
\item By uniform Lipschitz continuity of $D_{\omega_s}(\theta, \cdot)$ (constant $C_{\mathrm{KL}}$), $|\sum_{s=1}^\tau D_{\omega_s}(\theta, \lambda_j'(\widehat{w})) - \sum_{s=1}^\tau K_j(\omega_s)| \le C_{\mathrm{KL}}\tau\|\lambda_j'(\widehat{w}) - \lambda_j^*\| = O_p(\sqrt{L}) \cdot O_p(L^{-1/2}) = O_p(1)$.
\item By \eqref{eq:app_stopped_mg} and Markov's inequality, $|W_\tau(\lambda_j'(\widehat{w}))| \le \sup_{\lambda \in \Theta}|W_\tau(\lambda)| = O_p(L^{1/4}) = o_p(\sqrt{L})$.
\end{itemize}
Substituting these three estimates into \eqref{eq:app_grid_transfer}, subtracting from $L$, and dividing by $\sqrt{L}$ establishes \eqref{eq:app_emp_ineq}.
\end{proof}

\subsection{Joint and \textsc{AF} Lower Bounds and Expectation Passage}
\label{app:lb_expectation}

\begin{proof}[Proof of the Lower Bounds in Theorem~\ref{thm:main}]
Let $\{\mathsf{A}_\delta\}$ be any sequence of globally $(\epsilon,\delta)$-PAC algorithms along $n = \lfloor L/I + \kappa\sqrt{L} \rfloor$. If $\liminf_{\delta \downarrow 0} \mathbb{E}_\theta[\tau]/\sqrt{L} = +\infty$, the claimed lower bounds hold directly. Otherwise, pass to a subsequence along which $\mathbb{E}_\theta[\tau]/\sqrt{L}$ converges to its finite $\liminf$, so that $\mathbb{E}_\theta[\tau] = O_\theta(\sqrt{L})$ and Lemmas~\ref{lem:app_outer_loc}--\ref{lem:app_emp_constraint} apply.

\emph{General joint PAC lower bound.}
Let $\varepsilon_L \ge 0$ denote the scalar $o_p(1)$ remainder in \eqref{eq:app_emp_ineq}, so that $\frac{1}{\sqrt{L}}\sum_{s=1}^\tau K(\omega_s) + \Gamma v_{\mathrm{out},n} \ge z_L - \varepsilon_L \mathbf{1}$. On $\{\widehat{w} \in U\}$, Lemma~\ref{lem:app_strict_cusp}(3) gives $\widehat{w} - w^* \in \mathcal{T}$ and hence $v_{\mathrm{out},n} \in \mathcal{T}$. Take any $r \in \mathcal{R} = \{r \in \Delta_{J_0} : \Gamma^\top r \in \mathcal{T}^\circ\}$. Because $r \ge 0$, $\mathbf{1}^\top r = 1$, $r^\top \Gamma v_{\mathrm{out},n} = (\Gamma^\top r)^\top v_{\mathrm{out},n} \le 0$, and $r^\top K(\omega_s) \le d(r)$ for every $s \in [\tau]$, left-multiplying \eqref{eq:app_emp_ineq} by $r^\top$ yields
\[
d(r)\frac{\tau}{\sqrt{L}} \ge \frac{1}{\sqrt{L}}\sum_{s=1}^\tau r^\top K(\omega_s) + r^\top \Gamma v_{\mathrm{out},n} \ge r^\top z_L - \varepsilon_L
\]
(which holds identically when $\tau = 0$). Since $\tau \ge 0$ and $d(r) \ge I > 0$ for all $r \in \mathcal{R}$, dividing by $d(r)$ gives $\tau/\sqrt{L} \ge [r^\top z_L]_+/d(r) - \varepsilon_L/I$ simultaneously for all $r \in \mathcal{R}$. Taking the maximum over $r \in \mathcal{R}$ and applying \eqref{eq:app_CJ_sol} yields, on $\{\widehat{w} \in U\}$,
\begin{equation}
\label{eq:app_joint_hp_lb}
\frac{\tau}{\sqrt{L}} \ge \mathcal{C}(z_L) - \frac{\varepsilon_L}{I}.
\end{equation}

\emph{\textsc{AF} lower bound under \textsc{SR}.}
Suppose $\{\mathsf{A}_\delta\} \in \textsc{AF}$. Because every \textsc{AF} sequence is globally $(\epsilon,\delta)$-PAC, $c_{\mathrm{AF}} \ge c_J$ holds under general \textsc{BPC-F}. Under the \textsc{SR} condition of Theorem~\ref{thm:main}(3), substituting the equalization \eqref{eq:app_branch_equalize} from Lemma~\ref{lem:app_af_equalize} into \eqref{eq:app_emp_ineq} gives $\frac{1}{\sqrt{L}}\sum_{s=1}^\tau K_j(\omega_s) \ge r^\top z_L - \varepsilon_L'$ for every $j \in [J_0]$ with $\varepsilon_L' \ge 0$ and $\varepsilon_L' \xrightarrow{\mathbb{P}_\theta} 0$. Whenever $\tau > 0$, convexity of $\mathcal{M}(P)$ ensures $\bar{\omega}_\tau := \tau^{-1}\sum_{s=1}^\tau \omega_s \in \mathcal{M}(P)$, so
\[
d_{\mathrm{bal}}\frac{\tau}{\sqrt{L}} \ge \frac{\tau}{\sqrt{L}} \min_{j \in [J_0]} K_j(\bar{\omega}_\tau) = \min_{j \in [J_0]} \frac{1}{\sqrt{L}}\sum_{s=1}^\tau K_j(\omega_s) \ge r^\top z_L - \varepsilon_L',
\]
and the same inequality holds when $\tau = 0$. Dividing by $d_{\mathrm{bal}} \ge I$ and using $\tau \ge 0$ yields
\begin{equation}
\label{eq:app_af_hp_lb}
\frac{\tau}{\sqrt{L}} \ge \frac{[r^\top z_L]_+}{d_{\mathrm{bal}}} - \frac{\varepsilon_L'}{d_{\mathrm{bal}}}.
\end{equation}

\emph{Expectation passage.}
Write $Y_L := \mathcal{C}(z_L)$ (limiting random variable $Y := \mathcal{C}(z)$) in the general joint case and $Y_L := [r^\top z_L]_+/d_{\mathrm{bal}}$ (limiting random variable $Y := [r^\top z]_+/d_{\mathrm{bal}}$, with $\mathbb{E}[Y] = m_\kappa/d_{\mathrm{bal}}$) in the \textsc{SR} \textsc{AF} case. By Lemma~\ref{lem:app_hist_clt} and Lemma~\ref{lem:app_local_lp}(1), $Y_L \ge 0$, $Y_L$ is a continuous function of $z_L$ with at most linear growth, and $\sup_{L \ge L_0} \mathbb{E}_\theta[Y_L^2] < \infty$, whence $\mathbb{E}_\theta[Y_L] \to \mathbb{E}[Y]$ by uniform integrability. For any fixed $\zeta > 0$, \eqref{eq:app_joint_hp_lb}--\eqref{eq:app_af_hp_lb} together with $\mathbb{P}_\theta(\widehat{w} \in U) \to 1$ furnish an event $G_L(\zeta)$ with $\mathbb{P}_\theta(G_L(\zeta)^c) \to 0$ on which $\tau/\sqrt{L} \ge Y_L - \zeta$. Since $\tau \ge 0$, $\tau/\sqrt{L} \ge (Y_L - \zeta)\mathbf{1}_{G_L(\zeta)}$ everywhere. Taking expectations and applying Cauchy--Schwarz yields
\[
\frac{\mathbb{E}_\theta[\tau]}{\sqrt{L}}
\ge \mathbb{E}_\theta\big[Y_L \mathbf{1}_{G_L(\zeta)}\big] - \zeta
= \mathbb{E}_\theta[Y_L] - \mathbb{E}_\theta\big[Y_L \mathbf{1}_{G_L(\zeta)^c}\big] - \zeta
\ge \mathbb{E}_\theta[Y_L] - \big(\mathbb{E}_\theta[Y_L^2]\big)^{1/2}\mathbb{P}_\theta(G_L(\zeta)^c)^{1/2} - \zeta.
\]
Taking $\liminf_{\delta \downarrow 0}$ along the subsequence and then letting $\zeta \downarrow 0$ yields
\begin{equation}
\label{eq:app_final_lb}
\liminf_{\delta \downarrow 0} \frac{\mathbb{E}_\theta[\tau]}{\sqrt{L}} \ge \mathbb{E}[Y].
\end{equation}
For the pointwise optimal cost $T^*(\theta, n, \epsilon, \delta)$ in \eqref{eq:t_star}, selecting for each $\delta$ an $(\epsilon,\delta)$-PAC algorithm $\mathsf{A}_\delta$ with $\mathbb{E}_\theta[\tau_{\mathsf{A}_\delta}] \le T^*(\theta, n, \epsilon, \delta) + 1$ (finite by Appendix~\ref{app:algorithms}) and applying \eqref{eq:app_final_lb} gives $\liminf_{\delta \downarrow 0} T^*/\sqrt{L} \ge \mathbb{E}[\mathcal{C}(z)]$. Under \textsc{SR}, taking the infimum over all $\{\mathsf{A}_\delta\} \in \textsc{AF}$ gives $c_{\mathrm{AF}} \ge m_\kappa / d_{\mathrm{bal}}$.
\end{proof}

\section{Two-Sided Approximation of Randomized Oracles}
\label{app:oracle}

We analyze the true-model randomized oracle $Q(w)$ and $Q = \min_{w \in \mathcal{W}} Q(w)$ from \eqref{eq:rand_oracle}, together with the truncated proxy $\widetilde{Q}_{\mathrm{off}} = \min\{Q(w_{\mathrm{off}}), L\}$, linking the local duality of Appendix~\ref{app:lp} to the matching algorithms of Appendix~\ref{app:algorithms}.

\subsection{Well-Posedness, Truncated Proxy, and Optimizer Localization}
\label{app:oracle_wellposed}

\paragraph{Attainment and second-moment bounds.}
At $w^*$, every $\lambda \in \mathcal{B}(w^*)$ satisfies $D_b(\theta, \lambda) \ge I$ and $Z_n^\theta(\lambda) \ge nI - B_0 R_n$ by \eqref{eq:app_Zn_lip}. Choosing $\omega = \omega_b^P$ and $t = [L - nI + B_0 R_n]_+/I$ satisfies $Z_n^\theta(\lambda) + t D_b(\theta, \lambda) \ge L$ for all $\lambda \in \mathcal{B}(w^*)$, giving
\begin{equation}
\label{eq:app_Q_bound}
0 \le Q \le Q(w^*) \le \frac{[L - nI + B_0 R_n]_+}{I} \le C_\theta B_n,
\qquad
\mathbb{E}_\theta[Q^2] = O_\theta(L),
\end{equation}
where $\mathbb{E}_\theta[B_n^2] = O_\theta(L)$ is established in Lemma~\ref{lem:app_hist_clt}. Rewriting scaled occupancy flows as $y = t\omega \in t\mathcal{M}(P)$ (defined by linear conservation constraints scaled by $t$), the online KL term $t D_\omega(\theta, \lambda) = \sum_{h,s,a} y_h(s,a)\operatorname{KL}(P_h^\theta(\cdot\mid s,a)\Vert P_h^\lambda(\cdot\mid s,a))$ is linear in $y$. For each fixed $\lambda \in \Theta$, the implication ``$\lambda \in \mathcal{B}(w) \implies Z_n^\theta(\lambda) + t D_\omega(\theta, \lambda) \ge L$'' is equivalent to the disjunction ``($f_a(w, \lambda) \le 0$ for all $a \in \Pi_{\mathrm{det}}$) or ($Z_n^\theta(\lambda) + t D_\omega(\theta, \lambda) \ge L$)'', which defines a closed subset of $\mathcal{W} \times \{(t, y) : 0 \le t \le Q(w^*),\ y \in t\mathcal{M}(P)\}$. Intersecting over all $\lambda \in \Theta$ yields a non-empty compact feasible set on which the continuous objective $t$ attains its minimum $Q$; the same compactness argument shows $Q(w)$ is attained whenever feasible.

Recall the typical-log event $\mathcal{E}_L$ from \eqref{eq:app_Bn} with $\mathbb{P}_\theta(\mathcal{E}_L^c) = O_\theta(L^{-6})$. By Lemma~\ref{lem:app_af_equalize}(1), for all sufficiently large $L$, on $\mathcal{E}_L$ we have $w_{\mathrm{off}} \in U$ and $J(w_{\mathrm{off}}) \ge I/2$. Repeating the behavior policy $b$ at $w_{\mathrm{off}}$ yields
\begin{equation}
\label{eq:app_Qoff_EL}
Q(w_{\mathrm{off}}) \le \frac{[L - M_n(w_{\mathrm{off}})]_+}{J(w_{\mathrm{off}})} \le \frac{2[L - nI + B_0 R_n]_+}{I} \le C_\theta B_n = O_\theta\!\big(\sqrt{L \log L}\big) < L \qquad (\text{on }\mathcal{E}_L),
\end{equation}
using $M_n(w_{\mathrm{off}}) \ge M_n(w^*) \ge nI - B_0 R_n$. Hence $Q(w_{\mathrm{off}}) = \widetilde{Q}_{\mathrm{off}}$ everywhere on $\mathcal{E}_L$, and
\begin{equation}
\label{eq:app_Qoff_sq}
\mathbb{E}_\theta[\widetilde{Q}_{\mathrm{off}}^2] \le \mathbb{E}_\theta[C_\theta^2 B_n^2] + L^2 \mathbb{P}_\theta(\mathcal{E}_L^c) = O_\theta(L) + O_\theta(L^{-4}) = O_\theta(L).
\end{equation}

\begin{lemma}[Deterministic Localization of Joint Oracle Optimizers]
\label{lem:app_wQ_loc}
Under Assumption~\ref{assump:bpcf}, let $(w_Q, t_Q, \omega_Q)$ be any minimizer attaining $Q$ in \eqref{eq:rand_oracle} ($t_Q = Q$). There exists $C_\theta > 0$ such that for all sufficiently large $L$, on any historical realization where $B_n/n$ is sufficiently small (in particular, everywhere on $\mathcal{E}_L$ and on $\{R_n/\sqrt{L} \le M_0\}$ for any fixed $M_0 > 0$),
\begin{equation}
\label{eq:app_wQ_loc}
w_Q \in U, \qquad n\|w_Q - w^*\| \le C_\theta B_n, \qquad J(w_Q) \ge \frac{I}{2}.
\end{equation}
\end{lemma}

\begin{proof}
Because $(w_Q, Q, \omega_Q)$ is feasible in \eqref{eq:rand_oracle} and $D_{\omega_Q}(\theta, \lambda) \le H B_0$ on $\Theta$, \eqref{eq:app_Zn_lip} implies that for every $\lambda \in \mathcal{B}(w_Q)$,
\[
n D_b(\theta, \lambda) \ge Z_n^\theta(\lambda) - B_0 R_n \ge L - H B_0 Q - B_0 R_n.
\]
Taking the infimum over $\lambda \in \mathcal{B}(w_Q)$ gives $n J(w_Q) \ge L - B_0 R_n - H B_0 Q$, whence by \eqref{eq:app_Q_bound},
\[
n\big(I - J(w_Q)\big) \le |n I - L| + B_0 R_n + H B_0 Q \le C_\theta' B_n.
\]
Whenever $C_\theta' B_n / n < \gamma_U$ (which holds deterministically on $\mathcal{E}_L$ for large $L$, since $B_n/n = O_\theta(\sqrt{\log L / L}) \to 0$), Lemma~\ref{lem:app_strict_cusp}(2) forces $w_Q \in U$ and $J(w_Q) \ge I/2$, and the cusp bound \eqref{eq:app_cusp_bound} yields $n\|w_Q - w^*\| \le (2 C_\theta' / a_*) B_n$, establishing \eqref{eq:app_wQ_loc}.
\end{proof}

\begin{remark}[Pathwise oracle comparison on the grid event]
\label{rem:app_Q_tau}
On the high-probability event $\mathcal{E}_L \cap \mathcal{E}_{\mathrm{grid}} \cap \{\widehat{w} \in U\}$ of Appendix~\ref{app:lower_bound}, every high-information alternative $\lambda \in \mathcal{B}(\widehat{w})$ with $D_b(\theta, \lambda) > I + \gamma_{\mathrm{str}}$ already satisfies $Z_n^\theta(\lambda) \ge n(I + \gamma_{\mathrm{str}}) - B_0 R_n \ge L$ for large $L$, while every low-information alternative obeys \eqref{eq:app_grid_transfer}. Combining \eqref{eq:app_Ft_mg_decomp} and \eqref{eq:app_grid_transfer} and repairing the uniform deficit $h + C_1(n+\tau)\xi_L + \sup_{\lambda \in \Theta}|W_\tau(\lambda)|$ with behavior policy $b$ (using $J(\widehat{w}) \ge I/2$) yields $Q \le Q(\widehat{w}) \le \tau + (2/I)[h + C_1(n+\tau)\xi_L + \sup_{\lambda \in \Theta}|W_\tau(\lambda)|] = \tau + o_p(\sqrt{L})$, matching the pathwise comparison summarized in Section~\ref{sec:proof_mech}.
\end{remark}

\subsection{Two-Sided Approximation and Expected Oracle Limits}
\label{app:oracle_limits}

\begin{lemma}[Oracle Convergence in Probability and Expectation]
\label{lem:app_oracle_limits}
Under Assumption~\ref{assump:bpcf} and fixed $\kappa \in \mathbb{R}$ along $n = \lfloor L/I + \kappa\sqrt{L} \rfloor$:
\begin{equation}
\label{eq:app_oracle_prob}
\frac{Q}{\sqrt{L}} - \mathcal{C}(z_L) \xrightarrow{\mathbb{P}_\theta} 0,
\qquad
\frac{\widetilde{Q}_{\mathrm{off}}}{\sqrt{L}} - \mathcal{H}\big(z_L, v_{\mathrm{off},n}\big) \xrightarrow{\mathbb{P}_\theta} 0,
\end{equation}
and consequently
\begin{equation}
\label{eq:app_oracle_exp}
\lim_{\delta \downarrow 0} \frac{\mathbb{E}_\theta[Q]}{\sqrt{L}} = \mathbb{E}[\mathcal{C}(z)],
\qquad
\limsup_{\delta \downarrow 0} \frac{\mathbb{E}_\theta[\widetilde{Q}_{\mathrm{off}}]}{\sqrt{L}} \le \frac{\mathbb{E}\big[[s(z)]_+\big]}{I}.
\end{equation}
Moreover, under the \textsc{SR} condition of Theorem~\ref{thm:main}(3),
\begin{equation}
\label{eq:app_oracle_sr}
\frac{\widetilde{Q}_{\mathrm{off}}}{\sqrt{L}} - \frac{[r^\top z_L]_+}{d_{\mathrm{bal}}} \xrightarrow{\mathbb{P}_\theta} 0,
\qquad
\lim_{\delta \downarrow 0} \frac{\mathbb{E}_\theta[\widetilde{Q}_{\mathrm{off}}]}{\sqrt{L}} = \frac{m_\kappa}{d_{\mathrm{bal}}}.
\end{equation}
\end{lemma}

\begin{proof}
\emph{Joint oracle $Q$.}
Fix an arbitrary $M_1 > 0$ and restrict to $\mathcal{H}_{M_1} := \{R_n/\sqrt{L} \le M_1\}$. On $\mathcal{H}_{M_1}$, $B_n/\sqrt{L} \le C_\theta(1 + M_1)$. Let $(w_Q, Q, \omega_Q)$ attain $Q$, and set $\bar{t}_Q := Q/\sqrt{L}$ and $\bar{v}_Q := v_n(w_Q)$. By \eqref{eq:app_Q_bound} and Lemma~\ref{lem:app_wQ_loc}, for all sufficiently large $L$, on $\mathcal{H}_{M_1}$ we have $w_Q \in U$ (so $\bar{v}_Q \in \mathcal{T}$), and both $\bar{t}_Q$ and $\|\bar{v}_Q\|$ are bounded by a deterministic $M_0 = M_0(\theta, \kappa, M_1) \ge M_1$. Feasibility in \eqref{eq:rand_oracle} makes the left-hand side of \eqref{eq:app_comp_exp} at $(\bar{v}_Q, \bar{t}_Q, \omega_Q)$ at most $0$, so Lemma~\ref{lem:app_composite_exp} gives
\[
\max_{j \in [J_0]} \big\{z_{L,j} - g_j^\top \bar{v}_Q - \bar{t}_Q K_j(\omega_Q)\big\} \le \varepsilon_L,
\]
for a deterministic sequence $\varepsilon_L = o_{\theta, M_0}(1) \ge 0$. By convexity of $\mathcal{M}(P)$, the merged flow $\bar{t}_Q \omega_Q + (\varepsilon_L / I)\omega_b^P$ equals $(\bar{t}_Q + \varepsilon_L/I)\omega'$ for some $\omega' \in \mathcal{M}(P)$ and satisfies $(\bar{t}_Q + \varepsilon_L/I)K(\omega') + \Gamma \bar{v}_Q \ge z_L$, proving $\mathcal{C}(z_L) \le Q/\sqrt{L} + \varepsilon_L/I$.

For the reverse inequality on $\mathcal{H}_{M_1}$, choose an optimal triple $(t^*, \omega^*, v^*)$ attaining $\mathcal{C}(z_L)$. By Lemma~\ref{lem:app_local_lp}(1), both $t^*$ and $\|v^*\|$ are bounded by a deterministic $M_0' = M_0'(\theta, \kappa, M_1) \ge M_1$ on $\mathcal{H}_{M_1}$. For large $L$, Lemma~\ref{lem:app_strict_cusp}(2)--(3) ensures $w^\circ := w^* + a_L v^* \in U \subseteq \mathcal{W}$ with $J(w^\circ) \ge I/2$. Applying Lemma~\ref{lem:app_composite_exp} at $(v^*, t^*, \omega^*)$ gives
\[
\inf_{\lambda \in \mathcal{B}(w^\circ)} \big[Z_n^\theta(\lambda) + \sqrt{L}\,t^* D_{\omega^*}(\theta, \lambda)\big] \ge L - \varepsilon_L' \sqrt{L},
\]
with deterministic $\varepsilon_L' = o_{\theta, M_0'}(1) \ge 0$. Adding $(2\varepsilon_L'/I)\sqrt{L}$ episodes of behavior policy $b$ and normalizing the merged flow into $\mathcal{M}(P)$ supplies at least $(I/2)\cdot(2\varepsilon_L'/I)\sqrt{L} = \varepsilon_L'\sqrt{L}$ additional KL against every $\lambda \in \mathcal{B}(w^\circ)$, producing a feasible plan for $Q(w^\circ)$. Hence $Q/\sqrt{L} \le Q(w^\circ)/\sqrt{L} \le \mathcal{C}(z_L) + 2\varepsilon_L'/I$. Because $\mathbb{P}_\theta(\mathcal{H}_{M_1}^c) \to 0$ as $M_1 \to \infty$ uniformly in $L$, letting $L \to \infty$ first and then $M_1 \to \infty$ proves $Q/\sqrt{L} - \mathcal{C}(z_L) \xrightarrow{\mathbb{P}_\theta} 0$.

\emph{Offline-locked truncated oracle $\widetilde{Q}_{\mathrm{off}}$.}
On $\mathcal{H}_{M_1}$ (for large $L$, $\mathcal{H}_{M_1} \subseteq \mathcal{E}_L$), Lemma~\ref{lem:app_af_equalize}(1) and \eqref{eq:app_Qoff_EL} ensure $\widetilde{Q}_{\mathrm{off}} = Q(w_{\mathrm{off}})$, $w_{\mathrm{off}} \in U$, $v_{\mathrm{off},n} \in \mathcal{T}$, $J(w_{\mathrm{off}}) \ge I/2$, $\|v_{\mathrm{off},n}\| \le C_\theta(1 + M_1)$, and $Q(w_{\mathrm{off}})/\sqrt{L} \le C_\theta(1 + M_1)$. Executing the identical two-sided repair via Lemma~\ref{lem:app_composite_exp} with $v = v_{\mathrm{off},n}$ held fixed yields $|\widetilde{Q}_{\mathrm{off}}/\sqrt{L} - \mathcal{H}(z_L, v_{\mathrm{off},n})| = o_{\theta, M_1}(1)$ on $\mathcal{H}_{M_1}$, establishing the second limit in \eqref{eq:app_oracle_prob}.

\emph{Expectation limits and \textsc{SR} specialization.}
By \eqref{eq:app_Q_bound}, \eqref{eq:app_Qoff_sq}, Lemma~\ref{lem:app_hist_clt}, and Lemma~\ref{lem:app_local_lp}(1), the sequences $Q/\sqrt{L}$, $\widetilde{Q}_{\mathrm{off}}/\sqrt{L}$, $\mathcal{C}(z_L)$, and $[s(z_L)]_+/I$ all have uniformly bounded second moments and are therefore uniformly integrable. Combining the first limit in \eqref{eq:app_oracle_prob} with $\mathbb{E}_\theta[\mathcal{C}(z_L)] \to \mathbb{E}[\mathcal{C}(z)]$ proves $\lim_{\delta \downarrow 0} \mathbb{E}_\theta[Q]/\sqrt{L} = \mathbb{E}[\mathcal{C}(z)]$. For the locked oracle under general \textsc{BPC-F}, Lemma~\ref{lem:app_local_lp}(1) and Lemma~\ref{lem:app_af_equalize}(2) (\eqref{eq:app_voff_limit}) give
\[
\mathcal{H}(z_L, v_{\mathrm{off},n}) \le \frac{\big[A(z_L, v_{\mathrm{off},n})\big]_+}{I} = \frac{[s(z_L)]_+}{I} + o_p(1),
\]
whence $U_L := [\widetilde{Q}_{\mathrm{off}}/\sqrt{L} - [s(z_L)]_+/I]_+ \xrightarrow{\mathbb{P}_\theta} 0$. Since $\sup_L \mathbb{E}_\theta[U_L^2] < \infty$, uniform integrability yields $\mathbb{E}_\theta[U_L] \to 0$, and therefore
\[
\limsup_{\delta \downarrow 0} \frac{\mathbb{E}_\theta[\widetilde{Q}_{\mathrm{off}}]}{\sqrt{L}} \le \lim_{\delta \downarrow 0} \frac{\mathbb{E}_\theta\big[[s(z_L)]_+\big]}{I} + \lim_{\delta \downarrow 0} \mathbb{E}_\theta[U_L] = \frac{\mathbb{E}\big[[s(z)]_+\big]}{I},
\]
completing \eqref{eq:app_oracle_exp}. Finally, under \textsc{SR}, combining \eqref{eq:app_fixed_v_lip}, \eqref{eq:app_CAF_sol}, and \eqref{eq:app_vout_equalize} gives
\[
\left|\mathcal{H}(z_L, v_{\mathrm{off},n}) - \frac{[r^\top z_L]_+}{d_{\mathrm{bal}}}\right|
= \big|\mathcal{H}(z_L, v_{\mathrm{off},n}) - \mathcal{H}(z_L, v_0(z_L))\big|
\le \frac{\|\Gamma\|_{\mathrm{op}}}{I}\big\|v_{\mathrm{off},n} - v_0(z_L)\big\| \xrightarrow{\mathbb{P}_\theta} 0,
\]
which together with \eqref{eq:app_oracle_prob} and uniform integrability establishes \eqref{eq:app_oracle_sr}.
\end{proof}

\section{Sequential Algorithms, Pseudocode, and Upper Bounds}
\label{app:algorithms}

We present the unified pseudocode of \textsc{AS-U-MIR} and its offline-locked variant for general finite-horizon tabular MDPs, prove global $(\epsilon,\delta)$-PAC safety over $\Theta$, and establish matching critical expected upper bounds for Proposition~\ref{prop:upper} and Theorem~\ref{thm:main}. Throughout this appendix, we index stage-state-action transition rows by $\iota = (h, s, a)$ (with stage $h(\iota) := h$ and known support size $d_\iota := |\operatorname{supp}_\iota|$), reserving $r \in \mathcal{R}$ for residual directions. Let $\mathcal{I}_{\mathrm{unk}} := \{\iota : |\Theta_\iota| > 1\}$ denote the set of unknown transition rows; every remaining row $\iota \notin \mathcal{I}_{\mathrm{unk}}$ has a singleton domain $\Theta_\iota = \{P_\iota^{\mathrm{known}}\}$ (permitting both known deterministic and known stochastic transition rows). Let $D$ be the total number of stage-state-action rows, $K_{\mathrm{tr}} = \sum_\iota d_\iota$, and $d_{\max} = \max_\iota d_\iota$. Both algorithm variants share the exact same certificate, pilot, confidence sets, replanning rule, fallback, and sampling permissions; they differ solely in the main-phase candidate set $\mathcal{W}_X \in \{\mathcal{W}_J, \mathcal{W}_{\mathrm{AF}}\}$, where $\mathcal{W}_J = \mathcal{W}$ and $\mathcal{W}_{\mathrm{AF}} = \{w_{\mathrm{off}}\}$ (computed from $D_n$ via \eqref{eq:offline_scores}).

\subsection{Unified Pseudocode and Parameters}
\label{app:alg_pseudo}

Recall $B_0 = \log(1/p_{\min})$ and $C_K = 1 + B_0$. Using only known problem parameters $(\Theta, H, D, K_{\mathrm{tr}}, d_{\max}, p_{\min}, \epsilon, n, \delta)$, set $C_{\mathrm{dim}} := 4 K_{\mathrm{tr}} + 4$ and define
\begin{equation}
\label{eq:app_alg_params}
\begin{aligned}
B &= L + \log 2, & m &= \max\big(1,\, \lceil (L\log(L+e))^{1/3} \rceil\big), & M &= 2m + \lceil L\log(L+e) \rceil, \\
\overline{R} &= \sum_{\iota \in \mathcal{I}_{\mathrm{unk}}} (d_\iota - 1)\log(n + HM + d_{\max} + 2), & \ell &= \log\big(C_{\mathrm{dim}}(n + HM + M + 2)^2 (L + e)^6\big), & a_0 &= 2, \\
r_m &= \sqrt{\ell / m}, & A_0 &= 2 B_0 K_{\mathrm{tr}}, & h(t) &= \overline{R} + a_0\ell + A_0\sqrt{t\ell} + 1.
\end{aligned}
\end{equation}
At online step $k \ge 0$, let $N_{k,\iota,o}$ be the cumulative count of transitions $(\iota, o)$ pooled chronologically across $D_n$ and online episodes $1, \dots, k$, with $N_{k,\iota} := \sum_{o \in \operatorname{supp}_\iota} N_{k,\iota,o}$ and empirical row transition vector $\bar{P}_{k,\iota}(o) := N_{k,\iota,o}/N_{k,\iota}$ (when $N_{k,\iota} \ge 1$). Define the row confidence radius and conservative row penalty
\begin{equation}
\label{eq:app_row_radii}
\beta_{k,\iota} := \begin{cases} 0, & \iota \notin \mathcal{I}_{\mathrm{unk}}\text{ (known)}, \\ \min\!\big\{2,\, d_\iota\sqrt{\ell / (N_{k,\iota} \vee 1)}\big\}, & \iota \in \mathcal{I}_{\mathrm{unk}}\text{ (unknown)}, \end{cases}
\qquad
\gamma_{k,\iota} := 2\big[C_K + (H - h(\iota)) B_0\big]\beta_{k,\iota}.
\end{equation}
Define the nested row confidence set by fixing known rows to their known parameter and intersecting unknown rows with empirical $L_1$ balls:
\[
\mathcal{P}_{k,\iota} := \begin{cases}
\Theta_\iota, & \iota \notin \mathcal{I}_{\mathrm{unk}}\text{ (known)}, \\
\Theta_\iota \cap \bigcap_{s=0}^k \big\{P'_\iota : N_{s,\iota} \ge 1 \implies \|P'_\iota - \bar{P}_{s,\iota}\|_1 \le \beta_{s,\iota}\big\}, & \iota \in \mathcal{I}_{\mathrm{unk}}\text{ (unknown)},
\end{cases}
\]
and let $\mathcal{P}_k := \prod_\iota \mathcal{P}_{k,\iota}$ be the product confidence set (nested: $\mathcal{P}_{k+1} \subseteq \mathcal{P}_k$). Algorithm~\ref{alg:as_u_mir} specifies the unified procedure; no true-model parameter $(\theta, I, \kappa)$ or minimum state reachability enters \eqref{eq:app_alg_params}--\eqref{eq:app_row_radii} or Algorithm~\ref{alg:as_u_mir}.

\begin{algorithm}[tb]
\caption{\textsc{AS-U-MIR}$(\mathcal{W}_X)$: Full-Sample Sequential Information Repair for Tabular MDPs}
\label{alg:as_u_mir}
\begin{algorithmic}[1]
\STATE \textbf{Input:} Model class $\Theta$, rewards, initial distribution $\rho_0$, behavior policy $b$, tolerance $\epsilon$, confidence $\delta$, offline dataset $D_n$, candidate set $\mathcal{W}_X \in \{\mathcal{W}, \{w_{\mathrm{off}}\}\}$.
\STATE Initialize parameters $(B, m, M, \overline{R}, \ell, a_0, A_0, h(\cdot))$ via \eqref{eq:app_alg_params}; set $k \leftarrow 0$.
\STATE Load $D_n$ into full-sample row counts $(N_{0,\iota,o})$, mixture likelihood \eqref{eq:mix_lik}, and confidence set $\mathcal{P}_0$.
\IF{$\exists\, w \in \mathcal{W}_X$ satisfying certificate \eqref{eq:main_cert} at $t = 0$}
    \STATE \textbf{return} $w$ \COMMENT{zero-episode stop}
\ENDIF
\STATE \textbf{Pilot:} For $s = 1, \dots, m$:
\STATE \quad Execute one complete episode of behavior policy $b$, increment $k \leftarrow k + 1$, update counts, $S_k^{\mathrm{mix}}$, $\mathcal{P}_k$; if $\exists\, w \in \mathcal{W}_X$ passes \eqref{eq:main_cert}, \textbf{return} $w$.
\STATE \quad If $\mathcal{P}_k = \varnothing$, \textbf{return} \textsc{Fallback}$(\epsilon, \delta)$; else compute an optimistic Markov policy $\pi_k^+$ attaining $U_k$ in \eqref{eq:opt_pilot} via finite-horizon optimistic Bellman recursion, execute one episode of $\pi_k^+$, increment $k \leftarrow k + 1$, update counts, $S_k^{\mathrm{mix}}$, $\mathcal{P}_k$; if $\exists\, w \in \mathcal{W}_X$ passes \eqref{eq:main_cert}, \textbf{return} $w$.
\STATE If $\mathcal{P}_k = \varnothing$, \textbf{return} \textsc{Fallback}$(\epsilon, \delta)$; else select $\widehat{P}_k \in \mathcal{P}_k$ and compute conservative penalties $\gamma_{k,\iota}$ via \eqref{eq:app_row_radii}.
\STATE Solve the planning oracle \eqref{eq:plan_oracle} over integers $0 \le t \le M - k$, $w \in \mathcal{W}_X$, and scaled occupancy flows $y \in t\mathcal{M}(\widehat{P}_k)$.
\IF{no feasible plan exists \OR ($t = 0$ and \eqref{eq:main_cert} fails on $\mathcal{W}_X$)}
    \STATE \textbf{return} \textsc{Fallback}$(\epsilon, \delta)$ \COMMENT{$m_f$ fresh optimistic Bellman episodes; see Lemma~\ref{lem:app_pilot_fallback}}
\ELSIF{$t = 0$}
    \STATE \textbf{return} certified $w \in \mathcal{W}_X$
\ENDIF
\STATE Set deadline $d \leftarrow k + t$ and normalize $y/t \in \mathcal{M}(\widehat{P}_k)$ into a Markov exploration policy $\pi$.
\WHILE{$k < M$}
    \STATE Execute one complete episode of $\pi$, increment $k \leftarrow k + 1$, and update counts, $S_k^{\mathrm{mix}}$, $\mathcal{P}_k$.
    \IF{$\exists\, w \in \mathcal{W}_X$ passing \eqref{eq:main_cert}}
        \STATE \textbf{return} $w$
    \ENDIF
    \IF{$k = d$ \OR $k = M$ \OR $\mathcal{P}_k = \varnothing$}
        \STATE \textbf{return} \textsc{Fallback}$(\epsilon, \delta)$
    \ENDIF
    \STATE Select $\widehat{P}_k \in \mathcal{P}_k$, update $\gamma_{k,\iota}$, and re-solve \eqref{eq:plan_oracle} for minimal $0 \le t_{\mathrm{new}} \le M - k$ with $(w_{\mathrm{new}}, y_{\mathrm{new}})$.
    \IF{feasible with $k + t_{\mathrm{new}} \le d$}
        \IF{$t_{\mathrm{new}} = 0$}
            \STATE If $\exists\, w \in \mathcal{W}_X$ passes \eqref{eq:main_cert}, \textbf{return} $w$; else \textbf{return} \textsc{Fallback}$(\epsilon, \delta)$.
        \ELSE
            \STATE Set $d \leftarrow k + t_{\mathrm{new}}$ and normalize $y_{\mathrm{new}}/t_{\mathrm{new}} \in \mathcal{M}(\widehat{P}_k)$ into $\pi$.
        \ENDIF
    \ENDIF
\ENDWHILE
\STATE \textbf{return} \textsc{Fallback}$(\epsilon, \delta)$
\end{algorithmic}
\end{algorithm}

To confirm measurability and attainment in \eqref{eq:plan_oracle}, observe that for each fixed integer $t$ and each $\lambda \in \Theta$, the implication ``$\lambda \in \mathcal{B}(w) \implies S_k^{\mathrm{mix}}(\lambda) + \sum_\iota y_\iota[\operatorname{KL}(\widehat{P}_{k,\iota}\Vert P_\iota^\lambda) - \gamma_{k,\iota}] \ge B + h(t)$'' is a closed disjunction on the compact set $\mathcal{W}_X \times t\mathcal{M}(\widehat{P}_k)$. Intersecting over all $\lambda \in \Theta$ remains closed; since $n, M$ are finite and each episode takes finitely many discrete state-action-outcome realizations, the planning oracle admits a fixed measurable selection (conservative row rates $\operatorname{KL}(\widehat{P}_{k,\iota}\Vert P_\iota^\lambda) - \gamma_{k,\iota}$ are permitted to be negative without clipping).

\subsection{Row-Wise Dirichlet Mixture Martingale and Global PAC Safety}
\label{app:alg_pac}

\begin{lemma}[Global $(\epsilon,\delta)$-PAC Safety and Almost Sure Termination]
\label{lem:app_pac_safety}
For every integer $n \ge 0$, every $\delta \in (0, 1/2)$, and both choices $\mathcal{W}_X \in \{\mathcal{W}, \{w_{\mathrm{off}}\}\}$, Algorithm~\ref{alg:as_u_mir} terminates after at most $M + m_f$ online episodes and satisfies the joint $(\epsilon,\delta)$-PAC guarantee \eqref{eq:joint_pac} uniformly over all $\lambda \in \Theta$.
\end{lemma}

\begin{proof}
Because the main phase runs at most $M$ episodes and \textsc{Fallback} (constructed in Lemma~\ref{lem:app_pilot_fallback} below) executes exactly $m_f$ episodes, $\tau \le M + m_f < \infty$ deterministically under every $\lambda \in \Theta$. Fix any true model $\lambda \in \Theta$.

\emph{Main-phase error probability.}
Order all observed transitions chronologically across the $n$ offline episodes followed by the online episodes, indexing individual transition steps by $u = 0, 1, 2, \dots$ (with $u = 0$ prior to reading $D_n$). Let $(N_{\iota, o}^{(u)})$ denote the cumulative counts after $u$ transitions, with $N_\iota^{(u)} = \sum_{o \in \operatorname{supp}_\iota} N_{\iota, o}^{(u)}$. When step $u + 1$ visits an unknown row $\iota \in \mathcal{I}_{\mathrm{unk}}$ with known support size $d_\iota$, the sequential $\operatorname{Dirichlet}(1,\dots,1)$ predictive distribution $\widetilde{P}_\iota^{(u)}(o) = (N_{\iota, o}^{(u)} + 1)/(N_\iota^{(u)} + d_\iota)$ is predictable given the pre-transition history $\mathcal{G}_u$ and satisfies $\sum_{o \in \operatorname{supp}_\iota} \widetilde{P}_\iota^{(u)}(o) = 1$; on any known row $\iota \notin \mathcal{I}_{\mathrm{unk}}$ ($\Theta_\iota = \{P_\iota^{\mathrm{known}}\}$), we set $\widetilde{P}_\iota^{(u)} \equiv P_\iota^{\mathrm{known}}$, so the one-step ratio $\widetilde{P}_\iota^{(u)}(O_{u+1})/P_\iota^\lambda(O_{u+1}) \equiv 1$ cancels identically. In both cases,
\[
\mathbb{E}_\lambda\!\left[\frac{\widetilde{P}_\iota^{(u)}(O_{u+1})}{P_\iota^\lambda(O_{u+1})} \,\Big|\, \mathcal{G}_u, \iota_{u+1} = \iota\right]
= \sum_{o \in \operatorname{supp}_\iota} P_\iota^\lambda(o)\,\frac{\widetilde{P}_\iota^{(u)}(o)}{P_\iota^\lambda(o)}
= \sum_{o \in \operatorname{supp}_\iota} \widetilde{P}_\iota^{(u)}(o) = 1.
\]
Initial-state, behavior, adaptive action-selection, and known-row transition kernels all cancel identically between numerator and denominator. By induction on the count vector of each unknown row $\iota \in \mathcal{I}_{\mathrm{unk}}$, the product of $\widetilde{P}_\iota^{(u)}(O_{u+1})$ over all transitions at row $\iota$ is path-independent and equals $\mathsf{M}_\iota = (d_\iota - 1)!\prod_{o \in \operatorname{supp}_\iota} N_{\iota, o}! / (N_\iota + d_\iota - 1)!$. Therefore, the exponential process $V_t(\lambda) := \exp(S_t^{\mathrm{mix}}(\lambda))$ evaluated from \eqref{eq:mix_lik} (summing over $\iota \in \mathcal{I}_{\mathrm{unk}}$) is the sampling at episode boundaries of a nonnegative martingale starting at $1$ prior to reading $D_n$ under $\mathbb{P}_\lambda$. Whenever Algorithm~\ref{alg:as_u_mir} stops via the main certificate \eqref{eq:main_cert} at some step $t \ge 0$ and outputs $\widehat{w}$ with $\lambda \in \mathcal{B}(\widehat{w})$, we necessarily have $S_t^{\mathrm{mix}}(\lambda) \ge B$, i.e., $V_t(\lambda) \ge e^B = 2/\delta$. Ville's maximal inequality yields
\[
\mathbb{P}_\lambda\big(\text{main-phase output and }\lambda \in \mathcal{B}(\widehat{w})\big)
\le \mathbb{P}_\lambda\!\left(\sup_{t \ge 0} V_t(\lambda) \ge \frac{2}{\delta}\right) \le \frac{\delta}{2},
\]
independently of how $\widehat{w} \in \mathcal{W}_X$ is selected from the data.

\emph{Fallback error probability.}
By Lemma~\ref{lem:app_pilot_fallback}(3) below, \textsc{Fallback}$(\epsilon, \delta)$ uses $m_f$ fresh episodes independent of the history up to triggering and satisfies $\mathbb{P}_\lambda(\lambda \in \mathcal{B}(\widehat{w}) \mid \text{fallback triggered}) \le \delta/2$. Summing the main-phase and fallback probabilities yields $\mathbb{P}_\lambda(\lambda \in \mathcal{B}(\widehat{w})) \le \delta/2 + \delta/2 = \delta$.
\end{proof}

\subsection{Occupancy Pushforward, Optimistic Pilot Accuracy, and Fresh PAC Fallback}
\label{app:alg_pushforward}

\begin{lemma}[Occupancy Pushforward and Conservative KL Rate]
\label{lem:app_pushforward}
Suppose two transition models $P, \widehat{P} \in \Theta$ satisfy $\|P_\iota - \widehat{P}_\iota\|_1 \le 2\beta_\iota$ for every row $\iota = (h, s, a)$, with $\beta_\iota \ge 0$. Then for every Markov policy $\pi$:
\begin{enumerate}
\item \emph{(Stage-wise occupancy pushforward)} For every stage $h \in [H]$,
\begin{equation}
\label{eq:app_push_l1}
\big\|\omega_h^{P, \pi} - \omega_h^{\widehat{P}, \pi}\big\|_1 \le 2 \sum_{j=1}^{h-1} \sum_{s,a} \omega_j^{\widehat{P}, \pi}(s, a)\,\beta_{j,s,a},
\end{equation}
and the symmetric bound holds with $\omega_j^{P, \pi}$ replacing $\omega_j^{\widehat{P}, \pi}$ on the right-hand side.
\item \emph{(Linear conservative KL penalty)} Setting $\gamma_\iota := 2[C_K + (H - h(\iota)) B_0]\beta_\iota$ ($C_K = 1 + B_0$) and defining the conservative episodic KL rate $\underline{D}^\pi(\widehat{P}, \lambda) := \sum_\iota \omega_\iota^{\widehat{P}, \pi}[\operatorname{KL}(\widehat{P}_\iota \Vert P_\iota^\lambda) - \gamma_\iota]$, we have for every $\lambda \in \Theta$,
\begin{equation}
\label{eq:app_cons_kl_gap}
\big|D^{\pi}(P, \lambda) - D^{\pi}(\widehat{P}, \lambda)\big| \le \sum_\iota \omega_\iota^{\widehat{P}, \pi} \gamma_\iota,
\qquad
0 \le D^{\pi}(P, \lambda) - \underline{D}^\pi(\widehat{P}, \lambda) \le 2 \sum_\iota \omega_\iota^{\widehat{P}, \pi} \gamma_\iota.
\end{equation}
\end{enumerate}
\end{lemma}

\begin{proof}
\emph{Part 1.} Let $d_h^P$ and $d_h^{\widehat{P}}$ be the stage-$h$ state distributions under $\pi$ (with $d_1^P = d_1^{\widehat{P}} = \rho_0$). Since both models share the same action kernel $\pi_h$, $\|\omega_h^{P,\pi} - \omega_h^{\widehat{P},\pi}\|_1 = \|d_h^P - d_h^{\widehat{P}}\|_1$. Writing $P_h^\pi$ and $\widehat{P}_h^\pi$ for the state transition matrices induced by $\pi_h$,
\[
d_{h+1}^P - d_{h+1}^{\widehat{P}} = \big(d_h^P - d_h^{\widehat{P}}\big) P_h^\pi + d_h^{\widehat{P}}\big(P_h^\pi - \widehat{P}_h^\pi\big).
\]
Because $P_h^\pi$ is row-stochastic, $\|(d_h^P - d_h^{\widehat{P}})P_h^\pi\|_1 \le \|d_h^P - d_h^{\widehat{P}}\|_1$, while the second term obeys
\[
\big\|d_h^{\widehat{P}}(P_h^\pi - \widehat{P}_h^\pi)\big\|_1
\le \sum_{s,a} \omega_h^{\widehat{P}, \pi}(s, a)\,\big\|P_{h,s,a} - \widehat{P}_{h,s,a}\big\|_1
\le 2 \sum_{s,a} \omega_h^{\widehat{P}, \pi}(s, a)\,\beta_{h,s,a}.
\]
Inducting from $h = 1$ proves \eqref{eq:app_push_l1}; interchanging $P$ and $\widehat{P}$ gives the symmetric bound.

\emph{Part 2.} For any row $\iota$ and any $p, p', q \in \Theta_\iota$ sharing support $\operatorname{supp}_\iota$ with entries at least $p_{\min}$, differentiating $t \mapsto \operatorname{KL}((1-t)p' + t p \Vert q)$ gives $\sum_{o \in \operatorname{supp}_\iota} (p_o - p'_o)(1 + \log[((1-t)p'_o + t p_o)/q_o])$, whose magnitude is at most $(1 + B_0)\|p - p'\|_1 = C_K \|p - p'\|_1$. Because $\operatorname{KL}(P_\iota \Vert P_\iota^\lambda) \le B_0$, splitting the occupancy and local KL differences and applying \eqref{eq:app_push_l1} gives
\begin{align*}
\big|D^\pi(P, \lambda) - D^\pi(\widehat{P}, \lambda)\big|
&\le \sum_{h=1}^H B_0 \big\|\omega_h^{P,\pi} - \omega_h^{\widehat{P},\pi}\big\|_1 + \sum_\iota \omega_\iota^{\widehat{P},\pi} C_K \|P_\iota - \widehat{P}_\iota\|_1 \\
&\le 2 B_0 \sum_{h=1}^H \sum_{j=1}^{h-1} \sum_{s,a} \omega_j^{\widehat{P},\pi}(s,a)\beta_{j,s,a} + 2 C_K \sum_\iota \omega_\iota^{\widehat{P},\pi}\beta_\iota
= \sum_\iota \omega_\iota^{\widehat{P},\pi}\gamma_\iota,
\end{align*}
counting the $H - j$ downstream stages $h \in \{j+1, \dots, H\}$ for each stage $j$. Rearranging yields \eqref{eq:app_cons_kl_gap}.
\end{proof}

To analyze the pilot uniformly even on paths that stop early, we couple any run that stops before completing the pilot or before step $M$ with a virtual continuation up to step $M$ under the same pilot/sampling rules (without changing $\tau$). Define the confidence (over unknown rows) and pilot-martingale events
\begin{align}
\mathcal{E}_{\mathrm{conf}} &:= \big\{\forall\, k \in \{0, \dots, M\},\ \forall \iota \in \mathcal{I}_{\mathrm{unk}}:\ \|P_\iota - \bar{P}_{k,\iota}\|_1 \le \beta_{k,\iota}\ \text{whenever }N_{k,\iota} \ge 1\big\}, \label{eq:app_Econf} \\
\mathcal{E}_{\mathrm{pil}} &:= \Big\{\sum_{s=1}^m (A_s^{\mathrm{pil}} - B_s^{\mathrm{pil}}) \le 4H\sqrt{m\ell}\Big\}, \label{eq:app_Epil}
\end{align}
where $k(s)$ is the step immediately before the $s$-th optimistic pilot episode ($s \in [m]$), $\pi_{k(s)}^+$ is the optimistic Markov policy attaining $U_{k(s)}$ in \eqref{eq:opt_pilot}, $A_s^{\mathrm{pil}} := \sum_\iota \omega_\iota^{P, \pi_{k(s)}^+} \beta_{k(s), \iota}$ is its true expected bonus, and $B_s^{\mathrm{pil}} := \sum_{h=1}^H \beta_{k(s), (h, S_h, A_h)} \in [0, 2H]$ is the realized bonus along that episode.

\begin{lemma}[Visitation-Weighted Optimistic Pilot Accuracy and Fresh PAC Fallback]
\label{lem:app_pilot_fallback}
Set $C_{\mathrm{pil}} := (1 + 4H)(3 d_{\max}\sqrt{DH} + 4H)$ and $C_{\mathrm{gap}} := 4(C_K + H B_0) C_{\mathrm{pil}}$.
\begin{enumerate}
\item \emph{(High probability)} We have $\mathbb{P}_\theta(\mathcal{E}_{\mathrm{conf}}^c) \le (L+e)^{-12}$ and $\mathbb{P}_\theta(\mathcal{E}_{\mathrm{pil}}^c) \le (L+e)^{-12}$. On $\mathcal{E}_{\mathrm{conf}}$, $P \in \mathcal{P}_k$ and $\|P'_\iota - P_\iota\|_1 \le 2\beta_{k,\iota}$ for all $k \in \{0, \dots, M\}$, all $P' \in \mathcal{P}_k$, and all $\iota$.
\item \emph{(Uniform pilot accuracy and conservative KL gap)} On $\mathcal{E}_{\mathrm{conf}} \cap \mathcal{E}_{\mathrm{pil}}$, after the $2m$ pilot episodes, every post-pilot step $k \in \{2m, \dots, M\}$, every $\widehat{P}_k \in \mathcal{P}_k$, every Markov policy $\pi$, and every $\lambda \in \Theta$ satisfy
\begin{equation}
\label{eq:app_pilot_bound}
U_k \le U_{\mathrm{end}} \le C_{\mathrm{pil}}\sqrt{\frac{\ell}{m}} = C_{\mathrm{pil}} r_m,
\qquad
0 \le D^\pi(P, \lambda) - \underline{D}^\pi(\widehat{P}_k, \lambda) \le C_{\mathrm{gap}} r_m.
\end{equation}
\item \emph{(Independent fresh PAC fallback)} Let \textsc{Fallback}$(\epsilon, \delta)$ ignore all prior data and execute $m_f$ fresh optimistic Bellman episodes with fresh row counts and fresh nested confidence sets $\mathcal{P}_s^{\mathrm{fb}} = \prod_\iota \mathcal{P}_{s,\iota}^{\mathrm{fb}}$: known rows ($\iota \notin \mathcal{I}_{\mathrm{unk}}$) use $\mathcal{P}_{s,\iota}^{\mathrm{fb}} := \Theta_\iota$ and $\beta_{s,\iota}^{\mathrm{fb}} := 0$, while unknown rows ($\iota \in \mathcal{I}_{\mathrm{unk}}$) use empirical $L_1$ balls of radius $\beta_{s,\iota}^{\mathrm{fb}} := \min\{2, d_\iota\sqrt{\ell_f/(N_{s,\iota}^{\mathrm{fb}}\vee 1)}\}$ with $\ell_f := \log[4(K_{\mathrm{tr}} H m_f + 1)/\delta]$, where $m_f$ is the smallest positive integer satisfying $4 H C_{\mathrm{pil}}\sqrt{\ell_f/m_f} \le \epsilon$, and output $\widehat{\pi}_{\mathrm{fb}} \in \arg\max_{\pi\text{ Markov}} V_{\widehat{P}_{\mathrm{fb}}}(\pi)$ for an arbitrary $\widehat{P}_{\mathrm{fb}} \in \mathcal{P}_{m_f}^{\mathrm{fb}}$ (or an arbitrary policy if $\mathcal{P}_{m_f}^{\mathrm{fb}} = \varnothing$). Then $m_f = O_{H, D, d_{\max}, \epsilon}(L + 1)$ and, for every $\lambda \in \Theta$, $\mathbb{P}_\lambda(\lambda \in \mathcal{B}(\widehat{\pi}_{\mathrm{fb}}) \mid \text{fallback triggered}) \le \delta/2$.
\end{enumerate}
\end{lemma}

\begin{proof}
\emph{Part 1.} Represent the transitions of each unknown row $\iota \in \mathcal{I}_{\mathrm{unk}}$ as prefixes of a pre-generated i.i.d.\ stream from $P_\iota^\theta$; adaptive episode sampling determines only the prefix length $N_\iota \in \{1, \dots, n + HM\}$. For each $\iota \in \mathcal{I}_{\mathrm{unk}}$, each outcome $o \in \operatorname{supp}_\iota$, and each prefix length $N_\iota$, Hoeffding's inequality gives $\mathbb{P}_\theta(|\bar{P}_{N_\iota,\iota}(o) - P_\iota^\theta(o)| > \sqrt{\ell/N_\iota}) \le 2 e^{-2\ell}$. Taking a union bound over all unknown supported row-outcome pairs (at most $K_{\mathrm{tr}}$) and all $n + HM$ prefix lengths yields failure probability at most $2 K_{\mathrm{tr}}(n + HM) e^{-2\ell} \le (L + e)^{-12}$ by \eqref{eq:app_alg_params}; summing over $o \in \operatorname{supp}_\iota$ gives $\|\bar{P}_{k,\iota} - P_\iota^\theta\|_1 \le d_\iota\sqrt{\ell/N_{k,\iota}}$, so $\mathbb{P}_\theta(\mathcal{E}_{\mathrm{conf}}^c) \le (L+e)^{-12}$. On $\mathcal{E}_{\mathrm{conf}}$, for every unknown row $\iota \in \mathcal{I}_{\mathrm{unk}}$ we have $P_\iota \in \mathcal{P}_{k,\iota}$ and, by the triangle inequality, $\|P'_\iota - P_\iota\|_1 \le \|P'_\iota - \bar{P}_{k,\iota}\|_1 + \|\bar{P}_{k,\iota} - P_\iota\|_1 \le 2\beta_{k,\iota}$ whenever $N_{k,\iota} \ge 1$ (and trivially $\le 2 \le 2\beta_{k,\iota}$ when $N_{k,\iota} = 0$); for every known row $\iota \notin \mathcal{I}_{\mathrm{unk}}$, $\mathcal{P}_{k,\iota} = \Theta_\iota = \{P_\iota\}$ holds deterministically with $\|P'_\iota - P_\iota\|_1 = 0 = 2\beta_{k,\iota}$. Hence $P \in \mathcal{P}_k$ and $\|P'_\iota - P_\iota\|_1 \le 2\beta_{k,\iota}$ for all $\iota$.

For $\mathcal{E}_{\mathrm{pil}}$, conditionally on $\mathcal{F}_{k(s)}$, $\mathbb{E}_\theta[B_s^{\mathrm{pil}} \mid \mathcal{F}_{k(s)}] = A_s^{\mathrm{pil}}$ and $|A_s^{\mathrm{pil}} - B_s^{\mathrm{pil}}| \le 2H$. Applying Azuma--Hoeffding to the bounded martingale differences $(A_s^{\mathrm{pil}} - B_s^{\mathrm{pil}})/(2H) \in [-1, 1]$ gives $\mathbb{P}_\theta(\mathcal{E}_{\mathrm{pil}}^c) \le 2 e^{-2\ell} \le (L + e)^{-12}$.

\emph{Part 2.} Work on $\mathcal{E}_{\mathrm{conf}} \cap \mathcal{E}_{\mathrm{pil}}$. Let $(P_{k(s)}^+, \pi_{k(s)}^+)$ attain $U_{k(s)}$ in \eqref{eq:opt_pilot}. Because both $P, P_{k(s)}^+ \in \mathcal{P}_{k(s)}$ satisfy $\|P_{k(s),\iota}^+ - P_\iota\|_1 \le 2\beta_{k(s),\iota}$ and $\beta_{k(s),\iota} \le 2$, the symmetric pushforward bound of Lemma~\ref{lem:app_pushforward}(1) yields $\|\omega_h^{P_{k(s)}^+, \pi_{k(s)}^+} - \omega_h^{P, \pi_{k(s)}^+}\|_1 \le 2 A_s^{\mathrm{pil}}$ for every $h \in [H]$, and hence
\[
U_{k(s)} - A_s^{\mathrm{pil}} \le 2 \sum_{h=1}^H \big\|\omega_h^{P_{k(s)}^+, \pi_{k(s)}^+} - \omega_h^{P, \pi_{k(s)}^+}\big\|_1 \le 4 H A_s^{\mathrm{pil}}
\quad\Longrightarrow\quad
U_{k(s)} \le (1 + 4H) A_s^{\mathrm{pil}}.
\]
Because $\mathcal{P}_k$ is nested and $\beta_{k,\iota}$ is non-increasing in $k$, $U_k$ is non-increasing in $k$. Let $N_\iota^{\mathrm{opt}}$ be the number of visits to unknown row $\iota \in \mathcal{I}_{\mathrm{unk}}$ across the $m$ optimistic episodes (so $\sum_{\iota \in \mathcal{I}_{\mathrm{unk}}} N_\iota^{\mathrm{opt}} \le Hm$). Since $\beta_{k(s),\iota} = 0$ on known rows while offline and behavior-$b$ visits only increase $N_{k(s),\iota}$ and decrease $\beta_{k(s),\iota}$ on unknown rows, summing over the visits of each unknown row and using $\sum_{j=0}^{N-1} (j \vee 1)^{-1/2} \le 3\sqrt{N}$ for every integer $N \ge 0$ yields
\[
\sum_{s=1}^m B_s^{\mathrm{pil}}
\le \sum_{\iota \in \mathcal{I}_{\mathrm{unk}}} \sum_{j=0}^{N_\iota^{\mathrm{opt}} - 1} d_\iota\sqrt{\frac{\ell}{j \vee 1}}
\le 3 d_{\max}\sqrt{\ell} \sum_{\iota \in \mathcal{I}_{\mathrm{unk}}} \sqrt{N_\iota^{\mathrm{opt}}}
\le 3 d_{\max}\sqrt{D H m \ell}
\]
by Cauchy--Schwarz (since $|\mathcal{I}_{\mathrm{unk}}| \le D$). Combining monotonicity of $U_k$, $\mathcal{E}_{\mathrm{pil}}$, and the bound above gives
\[
m U_{\mathrm{end}} \le \sum_{s=1}^m U_{k(s)} \le (1 + 4H)\sum_{s=1}^m A_s^{\mathrm{pil}} \le (1 + 4H)\big(3 d_{\max}\sqrt{D H m \ell} + 4H\sqrt{m\ell}\big) = C_{\mathrm{pil}}\sqrt{m\ell}.
\]
Dividing by $m$ proves the first inequality in \eqref{eq:app_pilot_bound}. For any $k \ge 2m$, $\widehat{P}_k \in \mathcal{P}_k$, and Markov policy $\pi$, $\sum_\iota \omega_\iota^{\widehat{P}_k, \pi}\gamma_{k,\iota} \le 2(C_K + H B_0)\sum_\iota \omega_\iota^{\widehat{P}_k, \pi}\beta_{k,\iota} \le 2(C_K + H B_0) U_k \le 2(C_K + H B_0) C_{\mathrm{pil}} r_m$, so Lemma~\ref{lem:app_pushforward}(2) yields the second bound in \eqref{eq:app_pilot_bound}.

\emph{Part 3.} Under any fixed $\lambda \in \Theta$, applying the exact same Hoeffding union bound (over unknown rows $\iota \in \mathcal{I}_{\mathrm{unk}}$, with known rows fixed deterministically at $\mathcal{P}_{s,\iota}^{\mathrm{fb}} = \Theta_\iota$) and Azuma union bound to the $m_f$ fresh episodes with parameter $\ell_f = \log[4(K_{\mathrm{tr}} H m_f + 1)/\delta]$ gives a good event $\mathcal{E}_{\mathrm{fb}}$ with $\mathbb{P}_\lambda(\mathcal{E}_{\mathrm{fb}}^c \mid \text{fallback triggered}) \le (2 K_{\mathrm{tr}} H m_f + 2) e^{-2\ell_f} \le \delta/2$ on which $\lambda \in \mathcal{P}_{m_f}^{\mathrm{fb}}$ (so $\mathcal{P}_{m_f}^{\mathrm{fb}} \neq \varnothing$) and $U_{m_f}^{\mathrm{fb}} \le C_{\mathrm{pil}}\sqrt{\ell_f/m_f}$. Since rewards lie in $[0, 1]$, Lemma~\ref{lem:app_pushforward}(1) gives for every Markov policy $\pi$,
\[
\big|V_\lambda(\pi) - V_{\widehat{P}_{\mathrm{fb}}}(\pi)\big|
\le \sum_{h=1}^H \big\|\omega_h^{P^\lambda, \pi} - \omega_h^{\widehat{P}_{\mathrm{fb}}, \pi}\big\|_1
\le 2 \sum_{h=1}^H \sum_{j=1}^{h-1} \sum_{s,a} \omega_j^{\widehat{P}_{\mathrm{fb}}, \pi}(s,a)\beta_{m_f, j, s, a}^{\mathrm{fb}}
\le 2 H U_{m_f}^{\mathrm{fb}}.
\]
Consequently, for every $a \in \Pi_{\mathrm{det}}$, $V_\lambda(a) - V_\lambda(\widehat{\pi}_{\mathrm{fb}}) \le [V_{\widehat{P}_{\mathrm{fb}}}(a) - V_{\widehat{P}_{\mathrm{fb}}}(\widehat{\pi}_{\mathrm{fb}})] + 4 H U_{m_f}^{\mathrm{fb}} \le 4 H C_{\mathrm{pil}}\sqrt{\ell_f/m_f} \le \epsilon$, proving $\lambda \notin \mathcal{B}(\widehat{\pi}_{\mathrm{fb}})$ on $\mathcal{E}_{\mathrm{fb}}$. Finally, $m_f = O_{H, D, d_{\max}, \epsilon}(\log(1/\delta) + 1) = O_{H, D, d_{\max}, \epsilon}(L + 1)$.
\end{proof}

\subsection{Two-Sided Coding Offset, All-Interval Concentration, and Deadline Safety}
\label{app:alg_conc}

Recall $F_t^\theta(\lambda)$ from \eqref{eq:app_Ft_def} and the predictable episode-$s$ occupancy $\omega_s \in \mathcal{M}(P)$ from Appendix~\ref{app:lb_grid}. Define the coding-offset and all-interval concentration events over $0 \le k \le k + t \le M$:
\begin{align}
\mathcal{E}_{\mathrm{mix}} &:= \Big\{\sup_{0 \le t \le M} R_t^{\mathrm{code}} \le a_0\ell\Big\},
\qquad\text{where } R_t^{\mathrm{code}} := S_t^{\mathrm{mix}}(\theta) = S_t^{\mathrm{mix}}(\lambda) - F_t^\theta(\lambda), \label{eq:app_Emix} \\
\mathcal{E}_{\mathrm{int}} &:= \Big\{\forall\, 0 \le k \le k + t \le M:\; \sup_{\lambda \in \Theta}\Big|F_{k+t}^\theta(\lambda) - F_k^\theta(\lambda) - \sum_{s=k+1}^{k+t} D_{\omega_s}(\theta, \lambda)\Big| \le A_0\sqrt{t\ell}\Big\}. \label{eq:app_Eint}
\end{align}

\begin{lemma}[High-Probability Good Event and Deadline Certification]
\label{lem:app_good_event}
Let $\mathcal{G}_L := \mathcal{E}_L \cap \mathcal{E}_{\mathrm{conf}} \cap \mathcal{E}_{\mathrm{pil}} \cap \mathcal{E}_{\mathrm{mix}} \cap \mathcal{E}_{\mathrm{int}}$. Then:
\begin{enumerate}
\item \emph{(Two-sided coding offset)} Deterministically for all $0 \le t \le M$, $R_t^{\mathrm{code}} \ge -\overline{R}$; hence on $\mathcal{E}_{\mathrm{mix}}$, for every $0 \le k \le k + t \le M$ and every $\lambda \in \Theta$,
\begin{equation}
\label{eq:app_two_sided_mix}
S_{k+t}^{\mathrm{mix}}(\lambda) \ge S_k^{\mathrm{mix}}(\lambda) + F_{k+t}^\theta(\lambda) - F_k^\theta(\lambda) - \overline{R} - a_0\ell.
\end{equation}
\item \emph{(High probability)} We have $\mathbb{P}_\theta(\mathcal{G}_L^c) = O_\theta(L^{-6}) \subset O_\theta(L^{-4})$.
\item \emph{(Deadline guarantee)} On $\mathcal{G}_L$, if Algorithm~\ref{alg:as_u_mir} accepts any feasible plan with deadline $d_0 \le M$ at step $k_0 \ge 2m$, then it terminates via the main certificate \eqref{eq:main_cert} (never triggering \textsc{Fallback}) at some step $\tau \le d_0$.
\end{enumerate}
\end{lemma}

\begin{proof}
\emph{Part 1.} Comparing \eqref{eq:mix_lik} with \eqref{eq:app_Ft_def} (where known rows $\iota \notin \mathcal{I}_{\mathrm{unk}}$ cancel identically in both $S_t^{\mathrm{mix}}(\lambda)$ and $F_t^\theta(\lambda)$) gives $S_t^{\mathrm{mix}}(\lambda) - F_t^\theta(\lambda) = \sum_{\iota \in \mathcal{I}_{\mathrm{unk}}} \log[\mathsf{M}_\iota / \prod_o P_\iota^\theta(o)^{N_{\iota,o}}] = S_t^{\mathrm{mix}}(\theta) = R_t^{\mathrm{code}}$, independent of $\lambda$. Because multinomial probabilities satisfy $\frac{N_\iota!}{\prod_o N_{\iota,o}!}\prod_o P_\iota^\theta(o)^{N_{\iota,o}} \le 1$, each unknown row $\iota \in \mathcal{I}_{\mathrm{unk}}$ obeys
\[
\frac{\mathsf{M}_\iota}{\prod_o P_\iota^\theta(o)^{N_{\iota,o}}}
= \frac{1}{\binom{N_\iota + d_\iota - 1}{d_\iota - 1} \cdot \frac{N_\iota!}{\prod_o N_{\iota,o}!}\prod_o P_\iota^\theta(o)^{N_{\iota,o}}}
\ge \binom{N_\iota + d_\iota - 1}{d_\iota - 1}^{-1}
\ge (N_\iota + d_\iota)^{-(d_\iota - 1)}.
\]
Since $N_\iota \le n + HM$ throughout $t \le M$, summing logarithms over all unknown rows gives $R_t^{\mathrm{code}} \ge -\sum_{\iota \in \mathcal{I}_{\mathrm{unk}}} (d_\iota - 1)\log(n + HM + d_{\max} + 2) = -\overline{R}$ deterministically. On $\mathcal{E}_{\mathrm{mix}}$, $R_{k+t}^{\mathrm{code}} - R_k^{\mathrm{code}} \ge -\overline{R} - a_0\ell$, proving \eqref{eq:app_two_sided_mix}.

\emph{Part 2.} By Lemma~\ref{lem:app_pac_safety}, $\exp(R_t^{\mathrm{code}}) = \exp(S_t^{\mathrm{mix}}(\theta))$ is a nonnegative martingale starting at $1$ under $\mathbb{P}_\theta$; Ville's inequality gives $\mathbb{P}_\theta(\mathcal{E}_{\mathrm{mix}}^c) \le e^{-a_0\ell} = e^{-2\ell} \le (L+e)^{-12}$. For $\mathcal{E}_{\mathrm{int}}$, using the centered online transition indicators $\xi_{s,\iota,o} \in [-1, 1]$ from Appendix~\ref{app:lb_grid},
\[
F_{k+t}^\theta(\lambda) - F_k^\theta(\lambda) - \sum_{s=k+1}^{k+t} D_{\omega_s}(\theta, \lambda)
= \sum_{\iota, o} \log\frac{P_\iota^\theta(o)}{P_\iota^\lambda(o)} \sum_{s=k+1}^{k+t} \xi_{s,\iota,o}.
\]
Applying Azuma--Hoeffding to each of the $K_{\mathrm{tr}}$ row-outcome pairs and each of the at most $(M+1)^2$ intervals $[k+1, k+t]$ ($t \ge 1$) at threshold $2\sqrt{t\ell}$ yields failure probability at most $2 K_{\mathrm{tr}}(M+1)^2 e^{-2\ell} \le (L+e)^{-12}$. On the complement, uniform boundedness $|\log[P_\iota^\theta(o)/P_\iota^\lambda(o)]| \le B_0$ yields total deviation at most $2 B_0 K_{\mathrm{tr}}\sqrt{t\ell} = A_0\sqrt{t\ell}$ simultaneously for all $\lambda \in \Theta$. Combining with $\mathbb{P}_\theta(\mathcal{E}_L^c) = O_\theta(L^{-6})$ (Lemma~\ref{lem:app_hist_clt}) and Lemma~\ref{lem:app_pilot_fallback}(1) gives $\mathbb{P}_\theta(\mathcal{G}_L^c) = O_\theta(L^{-6})$.

\emph{Part 3.} Assume $\mathcal{G}_L$ holds and Algorithm~\ref{alg:as_u_mir} accepts a plan with deadline $d_0 \le M$ at step $k_0 \ge 2m$. Because $\mathcal{E}_{\mathrm{conf}}$ ensures $\mathcal{P}_k \neq \varnothing$ for all $k \le M$ and replanning maintains a non-increasing deadline, the final accepted deadline obeys $d_{\mathrm{fin}} \le d_0 \le M$. Suppose for contradiction that the algorithm does not stop via \eqref{eq:main_cert} by step $d_{\mathrm{fin}}$ (or triggers \textsc{Fallback} at $t_{\mathrm{new}} = 0$). Let $k^* \ge k_0$ be the last step at which a plan $(w^*, t^*, y^*)$ with deadline $d_{\mathrm{fin}} = k^* + t^*$ was accepted. If $t^* = 0$, feasibility in \eqref{eq:plan_oracle} already gives $S_{k^*}^{\mathrm{mix}}(\lambda) \ge B + h(0) > B$ for all $\lambda \in \mathcal{B}(w^*)$, certifying $w^*$ immediately. If $t^* > 0$, between $k^* + 1$ and $d_{\mathrm{fin}}$ the algorithm executes the fixed Markov policy $\pi^*$ realizing $\omega^{\widehat{P}_{k^*}, \pi^*} = y^*/t^*$. Because $\mathcal{E}_{\mathrm{mix}}$, $\mathcal{E}_{\mathrm{int}}$, and $\mathcal{E}_{\mathrm{conf}}$ hold simultaneously over all intervals (applying to the random interval $[k^* + 1, d_{\mathrm{fin}}]$ without conditioning on no replacement), \eqref{eq:app_two_sided_mix}, \eqref{eq:app_Eint}, Lemma~\ref{lem:app_pushforward}(2), and \eqref{eq:plan_oracle} yield, for every $\lambda \in \mathcal{B}(w^*)$,
\begin{align*}
S_{d_{\mathrm{fin}}}^{\mathrm{mix}}(\lambda)
&\ge S_{k^*}^{\mathrm{mix}}(\lambda) + t^* D^{\pi^*}(P, \lambda) - \overline{R} - a_0\ell - A_0\sqrt{t^*\ell} \\
&\ge S_{k^*}^{\mathrm{mix}}(\lambda) + t^* \underline{D}^{\pi^*}(\widehat{P}_{k^*}, \lambda) - \overline{R} - a_0\ell - A_0\sqrt{t^*\ell} \\
&\ge B + h(t^*) - \big(h(t^*) - 1\big) = B + 1 > B.
\end{align*}
Thus $w^* \in \mathcal{W}_X$ strictly passes \eqref{eq:main_cert} at step $d_{\mathrm{fin}} \le d_0$, contradicting failure to certify.
\end{proof}

\subsection{Matching Upper Bounds via Merged-Flow Pushforward Repair}
\label{app:alg_upper}

\begin{proof}[Proof of Proposition~\ref{prop:upper} and Completion of Theorem~\ref{thm:main}]
Almost sure termination and global $(\epsilon,\delta)$-PAC safety \eqref{eq:joint_pac} are proved in Lemma~\ref{lem:app_pac_safety}. Fix $(\theta, \kappa)$ satisfying Assumption~\ref{assump:bpcf} (\textsc{BPC-F}), and write $X \in \{J, \mathrm{AF}\}$, with $Q_J := Q$, $Q_{\mathrm{AF}} := Q(w_{\mathrm{off}})$, $Q_J' := Q$, and $Q_{\mathrm{AF}}' := \widetilde{Q}_{\mathrm{off}} = \min\{Q(w_{\mathrm{off}}), L\}$.

Work on the good event $\mathcal{G}_L$ of Lemma~\ref{lem:app_good_event} ($\mathbb{P}_\theta(\mathcal{G}_L^c) = O_\theta(L^{-6})$). On $\mathcal{G}_L$, we have $Q_X = Q_X' = O_\theta(\sqrt{L\log L})$ by \eqref{eq:app_Q_bound} and \eqref{eq:app_Qoff_EL}. If Algorithm~\ref{alg:as_u_mir} terminates during the pilot ($k \le p := 2m$), then $\tau_X \le 2m = o_\theta(\sqrt{L})$ and $\widehat{w} \in \mathcal{W}_X$. Otherwise, it finishes the pilot at step $p = 2m$. Let $A_p(\lambda) := \sum_{s=1}^p D_{\omega_s}(\theta, \lambda) \ge 0$, and define the residual oracle
\[
Q_{p, X} := \inf_{w \in \mathcal{W}_X,\, t \ge 0,\, \omega \in \mathcal{M}(P)}\big\{t : Z_n^\theta(\lambda) + A_p(\lambda) + t D_\omega(\theta, \lambda) \ge L\ \forall \lambda \in \mathcal{B}(w)\big\}.
\]
Since $A_p(\lambda) \ge 0$, every feasible plan for $Q_X$ is feasible for $Q_{p, X}$, so $0 \le Q_{p, X} \le Q_X = Q_X' = O_\theta(\sqrt{L\log L})$ on $\mathcal{G}_L$, and the same compactness argument as in Appendix~\ref{app:oracle_wellposed} shows $Q_{p, X}$ is attained by some $(w_p, t_0, \omega^*)$ ($w_p \in \mathcal{W}_X$, $t_0 = Q_{p, X}$, $\omega^* \in \mathcal{M}(P)$).

For every $\lambda \in \mathcal{B}(w_p)$, feasibility in $Q_{p, X}$ together with \eqref{eq:app_Zn_lip} gives
\[
n D_b(\theta, \lambda) + A_p(\lambda) + t_0 D_{\omega^*}(\theta, \lambda)
\ge Z_n^\theta(\lambda) + A_p(\lambda) + t_0 D_{\omega^*}(\theta, \lambda) - B_0 R_n
\ge L - B_0 R_n \ge \frac{L}{2}
\]
for all sufficiently large $L$ (as $B_0 R_n = O_\theta(\sqrt{L\log L}) = o_\theta(L)$ on $\mathcal{E}_L$). Form the normalized merged true flow
\[
\omega_g := \frac{n \omega_b^P + \sum_{s=1}^p \omega_s + t_0 \omega^*}{n + p + t_0} \in \mathcal{M}(P).
\]
Since $n + p + t_0 = (1/I + o_\theta(1)) L \le (2/I) L$ on $\mathcal{G}_L$ for large $L$, linearity of $\omega \mapsto D_\omega(\theta, \lambda)$ guarantees a uniform positive KL repair rate $a_\theta := I/4 > 0$:
\begin{equation}
\label{eq:app_repair_rate}
D_{\omega_g}(\theta, \lambda) = \frac{n D_b(\theta, \lambda) + A_p(\lambda) + t_0 D_{\omega^*}(\theta, \lambda)}{n + p + t_0} \ge \frac{L/2}{(2/I)L} = \frac{I}{4} = a_\theta \qquad \big(\forall \lambda \in \mathcal{B}(w_p)\big).
\end{equation}

Now construct a comparison plan at step $p = 2m$ using $w_p \in \mathcal{W}_X$. For an analysis-only $b_{\mathrm{add}} \ge 0$ selected below and $\rho_{\mathrm{int}} \in [0, 1)$ making $t_{\mathrm{plan}} := t_0 + b_{\mathrm{add}} + \rho_{\mathrm{int}}$ an integer, define the merged true flow $y_{\mathrm{true}} := t_0 \omega^* + (b_{\mathrm{add}} + \rho_{\mathrm{int}}) \omega_g \in t_{\mathrm{plan}} \mathcal{M}(P)$. If $t_{\mathrm{plan}} > 0$, normalize $y_{\mathrm{true}}/t_{\mathrm{plan}} \in \mathcal{M}(P)$ into a Markov policy $\tilde{\pi}$ realizing $\omega^{P, \tilde{\pi}} = y_{\mathrm{true}}/t_{\mathrm{plan}}$, and push $\tilde{\pi}$ forward under $\widehat{P}_p \in \mathcal{P}_p$ to obtain the estimated occupancy flow $\tilde{y} := t_{\mathrm{plan}} \omega^{\widehat{P}_p, \tilde{\pi}} \in t_{\mathrm{plan}} \mathcal{M}(\widehat{P}_p)$ (taking $\tilde{y} = 0$ if $t_{\mathrm{plan}} = 0$). On $\mathcal{G}_L$, combining $R_p^{\mathrm{code}} \ge -\overline{R}$ with $\mathcal{E}_{\mathrm{int}}$ on $[1, p]$ gives
\[
S_p^{\mathrm{mix}}(\lambda) = Z_n^\theta(\lambda) + \big(F_p^\theta(\lambda) - F_0^\theta(\lambda)\big) + R_p^{\mathrm{code}}
\ge Z_n^\theta(\lambda) + A_p(\lambda) - A_0\sqrt{p\ell} - \overline{R}.
\]
Applying Lemma~\ref{lem:app_pilot_fallback}(2) (\eqref{eq:app_pilot_bound}) to $\tilde{\pi}$ together with \eqref{eq:app_repair_rate} and $Z_n^\theta(\lambda) + A_p(\lambda) + t_0 D_{\omega^*}(\theta, \lambda) \ge L$ yields, for every $\lambda \in \mathcal{B}(w_p)$ and all large $L$ such that $C_{\mathrm{gap}} r_m \le a_\theta / 2 = I/8$,
\begin{align*}
S_p^{\mathrm{mix}}(\lambda) + \sum_\iota \tilde{y}_\iota\big[\operatorname{KL}(\widehat{P}_{p,\iota}\Vert P_\iota^\lambda) - \gamma_{p,\iota}\big]
&\ge Z_n^\theta(\lambda) + A_p(\lambda) - A_0\sqrt{p\ell} - \overline{R} + t_{\mathrm{plan}}\big(D^{\tilde{\pi}}(P, \lambda) - C_{\mathrm{gap}} r_m\big) \\
&\ge L + (a_\theta - C_{\mathrm{gap}} r_m) b_{\mathrm{add}} - C_{\mathrm{gap}} r_m t_0 - A_0\sqrt{p\ell} - \overline{R} \\
&\ge L + \frac{I}{8} b_{\mathrm{add}} - C_{\mathrm{gap}} r_m t_0 - A_0\sqrt{p\ell} - \overline{R}.
\end{align*}
To meet the planning requirement $B + h(t_{\mathrm{plan}}) = L + \log 2 + \overline{R} + a_0\ell + A_0\sqrt{t_{\mathrm{plan}}\ell} + 1$, bound $\sqrt{t_{\mathrm{plan}}\ell} \le \sqrt{(t_0 + 1)\ell} + \sqrt{b_{\mathrm{add}}\ell}$ and apply AM--GM: $A_0\sqrt{b_{\mathrm{add}}\ell} \le \frac{I}{16} b_{\mathrm{add}} + \frac{4 A_0^2}{I}\ell$. Moving $\frac{I}{16} b_{\mathrm{add}}$ to the left-hand side reduces feasibility in \eqref{eq:plan_oracle} to
\[
\frac{I}{16} b_{\mathrm{add}} \ge C_{\mathrm{gap}} r_m t_0 + A_0\sqrt{p\ell} + A_0\sqrt{(t_0 + 1)\ell} + 2\overline{R} + \left(a_0 + \frac{4 A_0^2}{I}\right)\ell + \log 2 + 1.
\]
Since $\overline{R} = O(\ell)$, setting $b_{\mathrm{add}} := C_\theta(r_m t_0 + \sqrt{p\ell} + \sqrt{(t_0 + 1)\ell} + \ell + 1)$ with sufficiently large $C_\theta$ ensures feasibility in \eqref{eq:plan_oracle}, with $t_{\mathrm{plan}} = O_\theta(\sqrt{L\log L}) < \lceil L\log(L+e)\rceil = M - p$ for all large $L$.

Because Algorithm~\ref{alg:as_u_mir} selects the minimal feasible integer $t \le t_{\mathrm{plan}}$ at step $p = 2m$, Lemma~\ref{lem:app_good_event}(3) guarantees that on $\mathcal{G}_L$ it stops via \eqref{eq:main_cert} (never invoking \textsc{Fallback}) with $\widehat{w} \in \mathcal{W}_X$ and
\begin{equation}
\label{eq:app_tau_good}
\tau_X \le 2m + t_{\mathrm{plan}} \le 2m + Q_X' + C_\theta\Big(r_m Q_X' + \sqrt{m\ell} + \sqrt{(Q_X' + 1)\ell} + \ell + 1\Big) + 1.
\end{equation}
In particular, for the locked variant ($\mathcal{W}_{\mathrm{AF}} = \{w_{\mathrm{off}}\}$), $\widehat{w} = w_{\mathrm{off}}$ everywhere on $\mathcal{G}_L$, so $\mathbb{P}_\theta(\widehat{w} \neq w_{\mathrm{off}}) \le \mathbb{P}_\theta(\mathcal{G}_L^c) = O_\theta(L^{-6}) \subset O_\theta(L^{-4}) \to 0$. Hence $\mathbb{P}_\theta(\Delta_n/\sqrt{L} > \zeta) \le \mathbb{P}_\theta(\widehat{w} \neq w_{\mathrm{off}}) \to 0$ for every $\zeta > 0$, confirming that the locked variant belongs to \textsc{AF}.

On $\mathcal{G}_L^c$, Lemma~\ref{lem:app_pac_safety} and Lemma~\ref{lem:app_pilot_fallback}(3) yield $\tau_X \le M + m_f = O_\theta(L\log(L+e))$, contributing at most $(M + m_f)\mathbb{P}_\theta(\mathcal{G}_L^c) = O_\theta(L^{-5}\log L) = o_\theta(1)$ to expectation. Taking expectations in \eqref{eq:app_tau_good} and applying Jensen's inequality gives
\[
\mathbb{E}_\theta[\tau_X] \le \mathbb{E}_\theta[Q_X'] + O_\theta\Big(m + r_m \mathbb{E}_\theta[Q_X'] + \sqrt{m\ell} + \sqrt{(\mathbb{E}_\theta[Q_X'] + 1)\ell} + \ell + 1\Big) + o_\theta(1) = \mathbb{E}_\theta[Q_X'] + o_\theta(\sqrt{L}),
\]
since $m = o(\sqrt{L})$, $r_m = o(1)$, $\mathbb{E}_\theta[Q_X'] = O_\theta(\sqrt{L})$, and $\ell = O_\theta(\log L)$. Dividing by $\sqrt{L}$ and combining with Lemma~\ref{lem:app_oracle_limits} yields
\[
\limsup_{\delta \downarrow 0}\frac{\mathbb{E}_\theta[\tau_J]}{\sqrt{L}} \le \mathbb{E}[\mathcal{C}(z)],
\qquad
\limsup_{\delta \downarrow 0}\frac{\mathbb{E}_\theta[\tau_{\mathrm{AF}}]}{\sqrt{L}} \le \frac{\mathbb{E}[[s(z)]_+]}{I},
\]
and $\limsup_{\delta \downarrow 0}\mathbb{E}_\theta[\tau_{\mathrm{AF}}]/\sqrt{L} \le m_\kappa/d_{\mathrm{bal}}$ under \textsc{SR}. Matching these upper bounds with the lower bounds \eqref{eq:app_final_lb} from Appendix~\ref{app:lower_bound} proves Proposition~\ref{prop:upper}, establishes \eqref{eq:main_coeffs} and \eqref{eq:sr_coeffs}, and yields $c_J \le c_{\mathrm{AF}} \le \mathbb{E}[[s(z)]_+]/I$. Finally, taking expectations in \eqref{eq:app_sandwich} gives $\mathbb{E}[[s(z)]_+]/\bar{d} \le c_J$; hence $c_J = 0$ implies $\mathbb{E}[[s(z)]_+] = 0$ and $c_{\mathrm{AF}} = 0$, while $c_J > 0$ yields $1 \le c_{\mathrm{AF}}/c_J \le \bar{d}/I \le H\log(1/p_{\min})/I$, completing \eqref{eq:universal_ceiling} and Theorem~\ref{thm:main}.
\end{proof}

\section{Dual Sharpness in $1/I$ and $H$ (Proof of Theorem~\ref{thm:sharpness})}
\label{app:separation}

We prove Theorem~\ref{thm:sharpness} by verifying \textsc{BPC-F} and \textsc{SR} for both sharpness constructions---the fixed-box zero-coverage two-arm family ($\Theta(1/I) = \Theta(\eta^{-2})$) and the fixed-$I$ multi-step chain ($\Theta(H)$)---and conclude with a multidimensional ($d = 2, J_0 = 3$) partially covered example confirming non-vacuousness of \textsc{SR} beyond $d = 1$.

\subsection{Two-Arm Family: Verification of \textsc{BPC-F} and \textsc{SR}}
\label{app:sep_twoarm}

Fix $(a, b_0, \epsilon) = (1/10, 9/10, 1/10)$, $\Theta = [a, b_0]^2$, $\mathcal{W} = [0, 1]$, and behavior policy $b$ always selecting action~$1$. With $\theta = (p, q)$ and $\lambda = (c, u)$, the expected return is $V_\lambda(w) = wc + (1-w)u$, the two failure branches are $f_+(w, c, u) = (1-w)(c - u) - \epsilon$ and $f_-(w, c, u) = w(u - c) - \epsilon$, and the boundary projections are $c_+(w) = a + \epsilon/(1-w)$ and $c_-(w) = b_0 - \epsilon/w$. Recall $w_0 = (1 + 1/\sqrt{2})/2$, $p_0 = 1/2 + \sqrt{2}/5$, $w_\eta = w_0 + \eta$, $q_\eta = b_0 - \eta^2$, and $p_\eta$ from Theorem~\ref{thm:sharpness}(1). Set $\eta_1 := 1 - w_0 - 1/8 = (3 - 2\sqrt{2})/8 > 0$.

\begin{lemma}[Active Boundary Projections, Global Uniqueness, and \textsc{SR} for the Two-Arm Family]
\label{lem:app_proj_unique}
For every $\eta \in (0, \eta_1)$, $\theta_\eta = (p_\eta, q_\eta) \in (a, b_0)^2$ satisfies $a < c_-(w_\eta) < p_\eta < c_+(w_\eta) < b_0$ and $I_\eta := d(p_\eta, c_+(w_\eta)) = d(p_\eta, c_-(w_\eta)) \in (0, \infty)$. Writing $p = p_\eta$, $I = I_\eta$, and $w^* = w_\eta$:
\begin{enumerate}
\item \emph{(Active projections)} On a neighborhood $U = [w^* - \delta_U, w^* + \delta_U] \subset (1/2, 1)$ where $a < c_-(w) < p < c_+(w) < b_0$, the unique offline KL minimizers on $\{f_+(w,\cdot) \ge 0\}$ and $\{f_-(w,\cdot) \ge 0\}$ are $\lambda_+(w) := (c_+(w), a)$ and $\lambda_-(w) := (c_-(w), b_0)$, giving $J(w) = \min(J_+(w), J_-(w))$ with $J_\pm(w) := d(p, c_\pm(w))$.
\item \emph{(Global uniqueness, \textsc{BPC-F}, and \textsc{SR})} The policy $w^*$ uniquely maximizes $J$ over $\mathcal{W} = [0, 1]$, with $J_0 = 2$ active points $\lambda_+^* = (c_+(w^*), a)$ and $\lambda_-^* = (c_-(w^*), b_0)$, covered-face derivatives $\partial_c f_+ = 1 - w^* > 0$ and $\partial_c f_- = -w^* < 0$, and evidence slopes
\begin{equation}
\label{eq:app_slopes}
\Gamma_+ = \alpha = J_+'(w^*) = \frac{c_+ - p}{c_+(1-c_+)}\frac{\epsilon}{(1-w^*)^2} > 0,
\qquad
\Gamma_- = -\beta = J_-'(w^*) = -\frac{p - c_-}{c_-(1-c_-)}\frac{\epsilon}{(w^*)^2} < 0.
\end{equation}
Consequently, Assumption~\ref{assump:bpcf} (\textsc{BPC-F}) and the \textsc{SR} condition of Theorem~\ref{thm:main}(3) hold with $d = 1$, $J_0 = 2$, and unique residual weight $r = (\beta, \alpha)^\top / (\alpha + \beta) > 0$.
\end{enumerate}
\end{lemma}

\begin{proof}
At $w_0 = (1 + 1/\sqrt{2})/2 \in (1/2, 1)$, $w_0(1 - w_0) = 1/8$, giving $c_+(w_0) = 1/10 + \sqrt{2}(\sqrt{2}+1)/5 = 1/2 + \sqrt{2}/5 = p_0$ and $c_-(w_0) = 9/10 - \sqrt{2}(\sqrt{2}-1)/5 = p_0 \in (a, b_0)$. For $\eta \in (0, \eta_1)$, $1 - w^* > 1/8$, so $c_+(w^*) < b_0$, $c_-(w^*) > p_0 > a$, and $c_+(w^*) - c_-(w^*) = \frac{1}{10}([w^*(1-w^*)]^{-1} - 8) > 0$; also $q_\eta = b_0 - \eta^2 \in (a, b_0)$.

For Bernoulli KL, $\partial_c d(p, c) = (c - p)/[c(1 - c)]$. The affine function $g_{\mathrm{eq}}(\tilde{p}) := d(\tilde{p}, c_+) - d(\tilde{p}, c_-)$ satisfies $g_{\mathrm{eq}}(c_-) > 0 > g_{\mathrm{eq}}(c_+)$, so its unique root $p_\eta$ obeys $a < c_- < p_\eta < c_+ < b_0$ and $I_\eta = d(p_\eta, c_+) = d(p_\eta, c_-) > 0$.

Choose $\delta_U > 0$ so that $a < c_-(w) < p < c_+(w) < b_0$ on $U = [w^* - \delta_U, w^* + \delta_U] \subset (1/2, 1)$. For $w \in U$, $f_+(w, c, u) \ge 0 \iff c \ge c_+(w) + (u - a)$; since $u \ge a$ and $c \mapsto d(p, c)$ is strictly increasing on $[p, b_0]$, $\lambda_+(w) = (c_+(w), a)$ is the unique minimizer on $\{f_+(w, \cdot) \ge 0\}$. Symmetrically, $f_-(w, c, u) \ge 0 \iff c \le c_-(w) - (b_0 - u)$ is uniquely minimized at $\lambda_-(w) = (c_-(w), b_0)$. Since $c_\pm(w) \in (a, b_0)$, small outward covered-face shifts along $c$ enter the strict failure branches, so $J(w) = \min(J_+(w), J_-(w))$ on $U$.

On the full simplex $[0, 1]$, let $\widetilde{J}_j(w) := \inf\{d(p, c) : (c, u) \in \Theta,\ f_j(w, c, u) > 0\}$ ($j \in \{+,-\}$). Because $\{f_+(w, \cdot) > 0\}$ shrinks and $\{f_-(w, \cdot) > 0\}$ expands as $w$ increases, $\widetilde{J}_+$ is non-decreasing and $\widetilde{J}_-$ is non-increasing on $[0, 1]$, while on $U$ differentiation gives $J_+'(w) > 0$ and $J_-'(w) < 0$ with values \eqref{eq:app_slopes} at $w^*$. For any $w < w^*$, picking $w' = \max(w, w^* - \delta_U) \in U \cap [w, w^*)$ yields $J(w) \le \widetilde{J}_+(w) \le J_+(w') < I$; symmetrically $J(w) < I$ for all $w > w^*$. Hence $w^* \in (0, 1) = \operatorname{ri}(\mathcal{W})$ uniquely maximizes $J$ on $\mathcal{W}$, the covered coordinates $c_\pm(w^*) \in (a, b_0)$ allow bidirectional covered-face moves with $\partial_c f_+ = 1 - w^* > 0$ and $\partial_c f_- = -w^* < 0$, and $\min(\alpha v, -\beta v) \le -\min(\alpha, \beta)|v|$ for all $v \in \mathbb{R}$, verifying both \textsc{BPC-F} and \textsc{SR}.
\end{proof}

\subsection{Exact $\eta \downarrow 0$ Expansions and $\Theta(\eta^{-2})$ Divergence}
\label{app:sep_I}

We now take the secondary limit $\eta \downarrow 0$ along $\theta_\eta = (p_\eta, q_\eta)$, proving Theorem~\ref{thm:sharpness}(1) (\eqref{eq:eta_asymp}--\eqref{eq:unbounded_ratio}) and setting $\eta_0 := \eta_1$. Define
\[
A := \frac{\epsilon}{(1 - w_0)^2},
\qquad
B_s := \frac{\epsilon}{w_0^2},
\qquad
D_0 := A - B_s > 0,
\qquad
V_0 := p_0(1 - p_0) = \frac{1}{4} - \frac{2}{25} = \frac{17}{100}.
\]
Using $(1 - w_0)^2 + w_0^2 = 1 - 2 w_0(1 - w_0) = 3/4$ and $w_0^2 - (1 - w_0)^2 = 2 w_0 - 1 = 1/\sqrt{2}$,
\begin{equation}
\label{eq:app_AB_ids}
A + B_s = \frac{\epsilon((1-w_0)^2 + w_0^2)}{w_0^2(1-w_0)^2} = \frac{24}{5},
\qquad
D_0 = \frac{\epsilon(w_0^2 - (1-w_0)^2)}{w_0^2(1-w_0)^2} = \frac{16\sqrt{2}}{5},
\qquad
\frac{D_0}{A + B_s} = \frac{2\sqrt{2}}{3}.
\end{equation}
Taylor-expanding $c_+(w_0 + \eta)$ and $c_-(w_0 + \eta)$ around $\eta = 0$ yields
\begin{equation}
\label{eq:app_cpm_exp}
c_+ = p_0 + A\eta + O(\eta^2),
\qquad
c_- = p_0 + B_s\eta + O(\eta^2),
\qquad
c_+ - c_- = D_0\eta + O(\eta^2).
\end{equation}
Since $c_- < p_\eta < c_+$, expanding $d(p_\eta, c_\pm) = (c_\pm - p_\eta)^2/(2 V_0) + O(\eta^3)$ and equating both sides gives $(c_+ - c_-)(c_+ + c_- - 2 p_\eta) = O(\eta^3)$, so dividing by $c_+ - c_- = \Theta(\eta)$ yields
\begin{equation}
\label{eq:app_p_midpoint}
p_\eta = \frac{c_+ + c_-}{2} + O(\eta^2) = p_0 + \frac{A + B_s}{2}\eta + O(\eta^2),
\qquad
I_\eta = \frac{D_0^2}{8 V_0}\eta^2 + O(\eta^3) = C_I \eta^2 + O(\eta^3),
\qquad
C_I := \frac{256}{17}.
\end{equation}
Notice $q_\eta - p_\eta \to 9/10 - (1/2 + \sqrt{2}/5) = (2 - \sqrt{2})/5 > 1/10 = \epsilon$, so action~$1$ is strictly suboptimal for small $\eta$.

Substituting \eqref{eq:app_cpm_exp}--\eqref{eq:app_p_midpoint} into \eqref{eq:app_slopes} yields $\alpha = \frac{A D_0}{2 V_0}\eta + O(\eta^2)$ and $\beta = \frac{B_s D_0}{2 V_0}\eta + O(\eta^2)$, so
\begin{equation}
\label{eq:app_r_limit}
r_{+,\eta} = \frac{\beta}{\alpha + \beta} \longrightarrow r_+^0 := \frac{B_s}{A + B_s} = \frac{1}{2}\left(1 - \frac{D_0}{A + B_s}\right) = \frac{3 - 2\sqrt{2}}{6} > 0,
\qquad
r_{-,\eta} \longrightarrow 1 - r_+^0.
\end{equation}
The two episodic KL vectors are $K_1 = (I_\eta, I_\eta)^\top$ and $K_2 = (k_{+,\eta}, k_{-,\eta})^\top := (d(q_\eta, a), d(q_\eta, b_0))^\top$, where
\begin{equation}
\label{eq:app_k2_asymp}
k_{+,\eta} \longrightarrow d(b_0, a) = \frac{4}{5}\log 9 > 0,
\qquad
k_{-,\eta} = \frac{\eta^4}{2 b_0(1 - b_0)} + O(\eta^6) = \frac{50}{9}\eta^4 + O(\eta^6) = o(I_\eta).
\end{equation}
For $Y \sim \operatorname{Ber}(p_\eta)$, the weighted single-episode historical log-likelihood ratio $r^\top X(Y)$ is a two-point variable with jump $h_\eta := \operatorname{logit}(p_\eta) - r_{+,\eta}\operatorname{logit}(c_+) - r_{-,\eta}\operatorname{logit}(c_-)$. Using $\operatorname{logit}'(p_0) = V_0^{-1}$ and \eqref{eq:app_cpm_exp}--\eqref{eq:app_r_limit},
\[
h_\eta = \frac{1}{V_0}\left[\frac{A + B_s}{2} - r_+^0 A - (1 - r_+^0) B_s\right]\eta + O(\eta^2) = \frac{(1 - 2 r_+^0) D_0}{2 V_0}\eta + O(\eta^2),
\]
whence $\sigma_\eta^2 := \operatorname{Var}(r^\top G) = p_\eta(1 - p_\eta) h_\eta^2 / I_\eta$ satisfies
\begin{equation}
\label{eq:app_var_lim}
\sigma_\eta^2 \longrightarrow \frac{V_0}{D_0^2/(8 V_0)} \cdot \frac{(1 - 2 r_+^0)^2 D_0^2}{4 V_0^2} = 2(1 - 2 r_+^0)^2 = 2\left(\frac{D_0}{A + B_s}\right)^2 = \frac{16}{9} > 0.
\end{equation}

We now verify analytically that all four structural inequalities---$k_{-,\eta} < I_\eta$, $r_{-,\eta} > r_{+,\eta} > 0$, $r_{+,\eta}k_{+,\eta} + r_{-,\eta}k_{-,\eta} > I_\eta$, and $\sigma_\eta^2 > 0$---hold throughout $(0, \eta_1)$ (where $\eta_1 = 7/8 - w_0 = (3 - 2\sqrt{2})/8 \approx 0.02145$), allowing us to set $\eta_0 := \eta_1$ (which strictly covers all experimental instances $\eta \in [0.005, 0.018]$). Fix any $\eta \in (0, \eta_1)$, so $w_\eta \in (w_0, 7/8)$ and $1/2 < p_0 < c_- < p_\eta < c_+ < b_0 = 9/10$:
\begin{itemize}
\item \emph{($k_{-,\eta} < I_\eta$)} Since $w \mapsto c_+(w) - c_-(w)$ is strictly convex on $(1/2, 1)$ with value $0$ and slope $D_0$ at $w_0$, we have $c_+ - c_- \ge D_0 \eta$, so $\max(c_+ - p_\eta, p_\eta - c_-) \ge (D_0/2)\eta$. Pinsker's inequality gives $I_\eta \ge 2(D_0/2)^2\eta^2 = (256/25)\eta^2$, while the $\chi^2$ bound $d(x,y) \le (x-y)^2/[y(1-y)]$ gives $k_{-,\eta} \le \eta^4/[b_0(1-b_0)] = (100/9)\eta^4 < (100/9)\eta_1^2\eta^2 < 0.006\,\eta^2 < I_\eta$. Consequently, every convex combination $k = \omega_1 K_1 + (1 - \omega_1)K_2$ obeys $k_- \le I_\eta$, while $\omega_1 = 1$ attains $(I_\eta, I_\eta)^\top$, proving the exact identity $d_{\mathrm{bal}} = I_\eta$ throughout $(0, \eta_1)$.
\item \emph{($r_{-,\eta} > r_{+,\eta} > 0$ and two-sided $r_{+,\eta}$ bounds)} Set $v(t) := [t(1-t)]^{-1}$ (strictly increasing on $[1/2, 1)$), $\phi_+ := (c_+ - p_\eta)v(c_+)$, and $\phi_- := (p_\eta - c_-)v(c_-)$. From $I_\eta = \int_{p_\eta}^{c_+}(t-p_\eta)v(t)\,dt = \int_{c_-}^{p_\eta}(p_\eta - t)v(t)\,dt$, bounding $v(t)$ by its endpoints yields $v(p_\eta)(c_+ - p_\eta)^2/2 \le I_\eta \le v(c_+)(c_+ - p_\eta)^2/2$ and $v(c_-)(p_\eta - c_-)^2/2 \le I_\eta \le v(p_\eta)(p_\eta - c_-)^2/2$. Multiplying by $2v(c_\pm)$ gives $\phi_-^2 \le 2I_\eta v(c_-) < 2I_\eta v(c_+) \le \phi_+^2$ (hence $\phi_+ > \phi_-$), while dividing the opposite bounds gives $\phi_+/\phi_- \le v(c_+)/v(c_-) \le v(b_0)/v(p_0) = 17/9$. Since $17 + 12\sqrt{2} = [w_0/(1-w_0)]^2 < [w_\eta/(1-w_\eta)]^2 < 49$, we obtain $33 < \alpha/\beta = (\phi_+/\phi_-)[w_\eta/(1-w_\eta)]^2 < 833/9$, whence $9/842 < r_{+,\eta} = (1 + \alpha/\beta)^{-1} < 1/34 < 1/2$ (so $r_{-,\eta} > r_{+,\eta} > 0$).
\item \emph{($r_{+,\eta}k_{+,\eta} + r_{-,\eta}k_{-,\eta} > I_\eta$)} Let $p^* \in (p_0, b_0)$ solve $d(p^*, p_0) = d(p^*, b_0)$. If $p_\eta \le p^*$ then $I_\eta = d(p_\eta, c_-) < d(p_\eta, p_0) \le d(p^*, p_0)$; if $p_\eta > p^*$ then $I_\eta = d(p_\eta, c_+) < d(p_\eta, b_0) < d(p^*, b_0)$. Hence $I_\eta < \min_{x \in (p_0, b_0)} \max\{d(x, p_0), d(x, b_0)\} \le \max\{d(0.85, p_0), d(0.85, b_0)\} < 0.0145$. Meanwhile $q_\eta = b_0 - \eta^2 > 0.89$ gives $k_{+,\eta} > d(0.89, 0.1) > 1.714$, so $r_{+,\eta}k_{+,\eta} > (9/842)(1.714) > 0.0183 > I_\eta$. Thus $d_* = \max\{I_\eta,\, r_{+,\eta}k_{+,\eta} + r_{-,\eta}k_{-,\eta}\} = r_{+,\eta}k_{+,\eta} + r_{-,\eta}k_{-,\eta}$ on $(0, \eta_1)$, with $d_* \to d_0 := r_+^0 (4/5)\log 9 > 0$ as $\eta \downarrow 0$.
\item \emph{($\sigma_\eta^2 > 0$)} Since $\operatorname{logit}'(t) = v(t)$ is increasing on $[1/2, 1)$, $\operatorname{logit}(p_\eta) - \operatorname{logit}(c_-) \ge \phi_-$ while $\operatorname{logit}(c_+) - \operatorname{logit}(c_-) \le v(c_+)(c_+ - c_-) = \phi_+ + [v(c_+)/v(c_-)]\phi_-$. Using $r_{+,\eta}\phi_+ < (\beta/\alpha)\phi_+ = [(1-w_\eta)/w_\eta]^2\phi_- < \phi_-/33$ and $r_{+,\eta}[v(c_+)/v(c_-)] < (1/34)(17/9) = 1/18$, we get $h_\eta = (\operatorname{logit}(p_\eta) - \operatorname{logit}(c_-)) - r_{+,\eta}(\operatorname{logit}(c_+) - \operatorname{logit}(c_-)) > (1 - 1/33 - 1/18)\phi_- > 0$, proving $\sigma_\eta^2 > 0$.
\end{itemize}
Note that strict suboptimality of action~$1$ ($q_\eta - p_\eta > \epsilon$, holding for $\eta < 0.00669$) is not required for Lemma~\ref{lem:app_proj_unique} or Theorem~\ref{thm:sharpness}(1): even when $q_\eta - p_\eta \le \epsilon$, pure action~$1$ satisfies $J(1) = d(p_\eta, \min\{p_\eta, b_0 - \epsilon\}) < I_\eta$, so $w_\eta \in (0, 1)$ remains the unique global maximizer of $J$.

Writing $r^\top G = -\sigma_\eta Z$ ($Z \sim \mathcal{N}(0,1)$), direct integration gives
\begin{equation}
\label{eq:app_mkappa_closed}
m_\kappa = \sigma_\eta \phi\!\left(\frac{\kappa I_\eta}{\sigma_\eta}\right) - \kappa I_\eta \Phi\!\left(-\frac{\kappa I_\eta}{\sigma_\eta}\right) > 0,
\end{equation}
which converges to $(4/3)\phi(0) = 4/(3\sqrt{2\pi}) > 0$ as $\eta \downarrow 0$ for any fixed $\kappa \in \mathbb{R}$. Applying Theorem~\ref{thm:main}(3) at each $\eta \in (0, \eta_0)$ gives $c_J = m_\kappa/d_*$, $c_{\mathrm{AF}} = m_\kappa/I_\eta$, $c_{\mathrm{AF}}/c_J = d_*/I_\eta = \bar{d}/I_\eta$, and
\[
\lim_{\eta \downarrow 0} c_J(\theta_\eta, \kappa) = \frac{4}{3\sqrt{2\pi}\,d_0} \approx 10.5825,
\quad
\lim_{\eta \downarrow 0} \eta^2 c_{\mathrm{AF}}(\theta_\eta, \kappa) = \frac{4}{3\sqrt{2\pi}\,C_I} \approx 0.03532,
\quad
\lim_{\eta \downarrow 0} \eta^2 \frac{c_{\mathrm{AF}}(\theta_\eta, \kappa)}{c_J(\theta_\eta, \kappa)} = \frac{d_0}{C_I} \approx 0.003338 > 0,
\]
proving Theorem~\ref{thm:sharpness}(1).

\begin{proof}[Proof of Corollary~\ref{cor:twin_offline}]
Fix $\eta \in (0, \eta_0)$ and $\kappa \in \mathbb{R}$, and let $\theta_{\eta,\mathrm{U}} = (p_\eta, b_0 - \eta^2)$ and $\theta_{\eta,\mathrm{D}} = (p_\eta, a + \eta^2)$. Because both models lie in $(a, b_0)^2$ and share the identical offline parameter $p_\eta$ (and neither $D_b$ nor $\mathcal{B}(w)$ depends on the uncovered arm~$q$), Lemma~\ref{lem:app_proj_unique} applies verbatim to $\theta_{\eta,\mathrm{D}}$, so both models satisfy \textsc{BPC-F} and \textsc{SR} with the same offline maximizer $w^* = w_\eta$, rate $I_\eta$, slopes $\Gamma = (\alpha, -\beta)^\top$, residual weights $r = (r_{+,\eta}, r_{-,\eta})^\top$, and offline distribution of $(D_n, U_{\mathrm{off}})$ (where $U_{\mathrm{off}}$ denotes offline private randomness independent of the environment). By symmetry $a = 1 - b_0 = 1/10$ and $q_{\eta,\mathrm{D}} = 1 - q_{\eta,\mathrm{U}}$, the action-$2$ KL vector flips to $K_2^{\mathrm{D}} = (k_{-,\eta}, k_{+,\eta})^\top$ while $K_2^{\mathrm{U}} = (k_{+,\eta}, k_{-,\eta})^\top$ and $K_1^{\mathrm{U}} = K_1^{\mathrm{D}} = (I_\eta, I_\eta)^\top$. Since $r_{-,\eta} > r_{+,\eta} > 0$ and $k_{+,\eta} > I_\eta > k_{-,\eta}$ on $(0, \eta_0)$, we have $d_*^{\mathrm{D}} > d_*^{\mathrm{U}} > I_\eta$, so Theorem~\ref{thm:main}(3) and Proposition~\ref{prop:upper} give $\lim_{\delta\downarrow 0} \max(\mathbb{E}_{\mathrm{U}}[\tau_J], \mathbb{E}_{\mathrm{D}}[\tau_J])/\sqrt{L} = \max(m_\kappa/d_*^{\mathrm{U}}, m_\kappa/d_*^{\mathrm{D}}) = m_\kappa/d_*^{\mathrm{U}}$, which remains $O(1)$ as $\eta \downarrow 0$.

For the lower bound, if the $\liminf$ in \eqref{eq:twin_lb} is $+\infty$, the claim holds trivially. Otherwise, pass to a subsequence along which $\max(\mathbb{E}_{\mathrm{U}}[\tau], \mathbb{E}_{\mathrm{D}}[\tau])/\sqrt{L}$ converges to its finite $\liminf$, so both $\mathbb{E}_{\mathrm{U}}[\tau] = O_\theta(\sqrt{L})$ and $\mathbb{E}_{\mathrm{D}}[\tau] = O_\theta(\sqrt{L})$. Couple the runs under $\theta_{\eta,\mathrm{U}}$ and $\theta_{\eta,\mathrm{D}}$ on a single probability space sharing the exact same $(D_n, U_{\mathrm{off}})$ (hence identical $z_L$ and $\widetilde{v}_n := n(\widetilde{w}_\delta(D_n, U_{\mathrm{off}}) - w^*)/\sqrt{L}$), with online transitions drawn conditionally from $\theta_{\eta,\mathrm{U}}$ and $\theta_{\eta,\mathrm{D}}$ respectively to yield stopping times $\tau_{\mathrm{U}}, \tau_{\mathrm{D}}$ with the exact marginal laws. Applying Lemma~\ref{lem:app_emp_constraint}(3) (\eqref{eq:app_emp_ineq}) to each environment and substituting $v_{\mathrm{out},n} = \widetilde{v}_n + o_p(1)$ yields:
\begin{itemize}
\item On the negative branch under $\theta_{\eta,\mathrm{U}}$ (where $K_{1,-}^{\mathrm{U}} = I_\eta$ and $K_{2,-}^{\mathrm{U}} = k_{-,\eta} < I_\eta$): $I_\eta \tau_{\mathrm{U}}/\sqrt{L} \ge z_{L,-} + \beta\widetilde{v}_n - \varepsilon_{L,\mathrm{U}}$ with $\varepsilon_{L,\mathrm{U}} \ge 0$, $\varepsilon_{L,\mathrm{U}} \xrightarrow{\mathbb{P}} 0$.
\item On the positive branch under $\theta_{\eta,\mathrm{D}}$ (where $K_{1,+}^{\mathrm{D}} = I_\eta$ and $K_{2,+}^{\mathrm{D}} = k_{-,\eta} < I_\eta$): $I_\eta \tau_{\mathrm{D}}/\sqrt{L} \ge z_{L,+} - \alpha\widetilde{v}_n - \varepsilon_{L,\mathrm{D}}$ with $\varepsilon_{L,\mathrm{D}} \ge 0$, $\varepsilon_{L,\mathrm{D}} \xrightarrow{\mathbb{P}} 0$.
\end{itemize}
Taking the convex combination with weights $r_{+,\eta} = \beta/(\alpha+\beta)$ and $r_{-,\eta} = \alpha/(\alpha+\beta)$ cancels $\widetilde{v}_n$ identically pathwise:
\[
I_\eta \frac{r_{+,\eta}\tau_{\mathrm{D}} + r_{-,\eta}\tau_{\mathrm{U}}}{\sqrt{L}} \ge r_{+,\eta} z_{L,+} + r_{-,\eta} z_{L,-} - (r_{+,\eta}\varepsilon_{L,\mathrm{D}} + r_{-,\eta}\varepsilon_{L,\mathrm{U}}) = s_L - \varepsilon_L,
\]
where $s_L = r^\top z_L$ and $\varepsilon_L \xrightarrow{\mathbb{P}} 0$. Repeating the expectation passage of Appendix~\ref{app:lb_expectation} (using $r_{+,\eta}\tau_{\mathrm{D}} + r_{-,\eta}\tau_{\mathrm{U}} \ge 0$ and $\sup_L \mathbb{E}[s_L^2] < \infty$) yields
\[
\liminf_{\delta \downarrow 0} \frac{\max(\mathbb{E}_{\mathrm{U}}[\tau], \mathbb{E}_{\mathrm{D}}[\tau])}{\sqrt{L}}
\ge \liminf_{\delta \downarrow 0} \frac{r_{+,\eta}\mathbb{E}_{\mathrm{D}}[\tau] + r_{-,\eta}\mathbb{E}_{\mathrm{U}}[\tau]}{\sqrt{L}}
\ge \frac{\lim_{\delta\downarrow 0}\mathbb{E}[[s_L]_+]}{I_\eta} = \frac{m_\kappa}{I_\eta}. \qedhere
\]
\end{proof}

\subsection{Fixed-$I$ Multi-Step Chain and $\Theta(H)$ Horizon Amplification}
\label{app:sep_horizon}

Fix $(a, b_0, \epsilon) = (1/10, 9/10, 1/10)$ and any integer $m \ge 1$, and construct the horizon $H = 2m + 1$ tabular MDP of Theorem~\ref{thm:sharpness}(2) with $\Theta = [a, b_0]^{m+1}$ (no parameter sharing). The root state at stage $h = 1$ has two legal actions $\{1, 2\}$, while all subsequent states have singleton action sets:
\begin{itemize}
\item \emph{Route~1 (action~$1$ at root):} transitions via an unknown $\operatorname{Ber}(c)$ step to a success or failure state yielding known terminal reward $1$ or $0$, then enters a deterministic zero-reward absorbing chain through stage $H$.
\item \emph{Route~2 (action~$2$ at root):} enters the first probe state deterministically; at each stage $2i$ ($i \in [m]$), it transitions via an independent unknown $\operatorname{Ber}(u_i)$ step to a success or failure state that yields known reward $1/m$ or $0$ at stage $2i + 1$ and then merges deterministically into the next probe state (for $i < m$).
\end{itemize}
Total return along every trajectory lies in $[0, 1]$, and behavior policy $b$ always chooses route~$1$. The randomized Markov policy simplex $\mathcal{W} = [0, 1]$ is parameterized by the root probability $w$ of route~$1$. Writing $\bar{u} := m^{-1}\sum_{i=1}^m u_i$, expected return is $V_\lambda(w) = wc + (1-w)\bar{u}$, so the two failure branches are $f_+(w, c, u) = (1-w)(c - \bar{u}) - \epsilon$ and $f_-(w, c, u) = w(\bar{u} - c) - \epsilon$, while episodic KL rates are $D_1(\theta, \lambda) = d(p, c)$ and $D_2(\theta, \lambda) = \sum_{i=1}^m d(q_i, u_i)$.

\begin{proof}[Proof of Theorem~\ref{thm:sharpness}(2)]
Set $w^* := 6/7$, so $c_+ := c_+(w^*) = 1/10 + (1/10)/(1/7) = 4/5$ and $c_- := c_-(w^*) = 9/10 - (1/10)/(6/7) = 47/60$. Observe that $(1 - c_-)/(1 - c_+) = (13/60)/(1/5) = 13/12$ and $(c_+/c_-)(1 - c_-)/(1 - c_+) = (48/47)(13/12) = 52/47$, so
\[
p := \frac{\log(13/12)}{\log(52/47)}
\]
is the unique root of $d(p, c_+) = d(p, c_-)$ in $(c_-, c_+)$, yielding an $m$-independent common offline rate $I := d(p, c_+) = d(p, c_-) > 0$. Take the true model $\theta := (p, b_0, \dots, b_0) \in \Theta$ (lying on the known positive-support box $[1/10, 9/10]^{m+1}$).

For $w$ near $w^*$, $f_+(w, c, u) \ge 0 \iff c \ge c_+(w) + (\bar{u} - a)$; because $\bar{u} \ge a$ with equality iff $u_1 = \dots = u_m = a$, strict monotonicity of $c \mapsto d(p, c)$ on $[p, b_0]$ makes $\lambda_+(w) := (c_+(w), a, \dots, a)$ the unique offline KL minimizer on $\{f_+(w, \cdot) \ge 0\}$. Symmetrically, $\bar{u} \le b_0$ with equality iff $u_1 = \dots = u_m = b_0$ makes $\lambda_-(w) := (c_-(w), b_0, \dots, b_0)$ the unique minimizer on $\{f_-(w, \cdot) \ge 0\}$. By the exact same argument as Lemma~\ref{lem:app_proj_unique}, $w^*$ uniquely maximizes $J$ on $\mathcal{W} = [0, 1]$, and both \textsc{BPC-F} and \textsc{SR} hold with $m$-independent slopes $(\alpha, -\beta)$ given by \eqref{eq:app_slopes} and unique residual weight $r = (r_+, 1 - r_+)^\top = (\beta, \alpha)^\top / (\alpha + \beta) > 0$.

Because $q_i = b_0$ for all $i \in [m]$, the two achievable episodic KL vectors are
\[
K_1 = (I, I)^\top,
\qquad
K_2 = \big(m d(b_0, a),\, m d(b_0, b_0)\big)^\top = (m k_0,\, 0)^\top,
\qquad
k_0 := \frac{4}{5}\log 9,
\]
giving $d_{\mathrm{bal}} = I$ and $d_* = \max\{I, m r_+ k_0\}$.

To verify analytically that the $m$-independent residual variance $\sigma^2 = \operatorname{Var}(r^\top G)$ is strictly positive, apply the convergent series $\log x = 2\sum_{k=0}^{M-1} t^{2k+1}/(2k+1) + R_M(t)$ ($t = (x-1)/(x+1)$, $|R_M(t)| \le 2|t|^{2M+1}/[(2M+1)(1 - t^2)]$) at $M = 16$ to $x = 13/12$ and $x = 52/47$, which brackets $0.7917 < p < 0.7918$ (in fact $p \approx 0.79175$). Substituting this interval into \eqref{eq:app_slopes} gives $0.02 < r_+ < 0.03$. Since $\operatorname{logit}'(x) = [x(1-x)]^{-1}$ is increasing on $[1/2, 1)$ and $1/2 < c_- < p < c_+ < 1$, the two-point jump of $r^\top X$ satisfies
\[
\operatorname{logit}(p) - r_+\operatorname{logit}(c_+) - (1 - r_+)\operatorname{logit}(c_-)
= \big(\operatorname{logit}(p) - \operatorname{logit}(c_-)\big) - r_+\big(\operatorname{logit}(c_+) - \operatorname{logit}(c_-)\big)
\ge \frac{p - c_-}{c_-(1 - c_-)} - r_+\frac{c_+ - c_-}{c_+(1 - c_+)} > 0.04.
\]
Hence $\sigma^2 = p(1 - p)[\operatorname{logit}(p) - r_+\operatorname{logit}(c_+) - (1 - r_+)\operatorname{logit}(c_-)]^2 / I > 0$ independently of $m$, ensuring $m_\kappa > 0$ for every fixed $\kappa \in \mathbb{R}$. By Theorem~\ref{thm:main}(3), $c_{\mathrm{AF}}/c_J = d_*/I = \max\{1, m r_+ k_0 / I\}$ for each fixed $m \ge 1$. Since $H = 2m + 1$, taking $m \to \infty$ yields \eqref{eq:horizon_sharp}:
\[
\lim_{m \to \infty} \frac{1}{H}\frac{c_{\mathrm{AF}}}{c_J} = \frac{r_+ (4/5)\log 9}{2I} > 0. \qedhere
\]
\end{proof}

\subsection{Multidimensional ($d = 2, J_0 = 3$) Non-Vacuousness of \textsc{SR}}
\label{app:sep_multidim}

To confirm that \textsc{BPC-F} and \textsc{SR} hold natively in multidimensional continuous policy spaces ($d \ge 2$), consider the $3$-action Bernoulli box $\Theta = [a, b_0]^3 = [1/10, 9/10]^3$ with $\epsilon = 1/10$, recommendation simplex $\mathcal{W} = \Delta_3$ ($d = 2$ in free coordinates $(w_1, w_2)$ with $w_3 = 1 - w_1 - w_2$), and partial-coverage behavior policy $b = (1/2, 1/2, 0)$ covering actions $1$ and $2$ equally while leaving action~$3$ uncovered. Take symmetric true parameters $\theta = (p, p, b_0)$ with $p = 0.835$, so $D(c_1, c_2) = \frac{1}{2}d(p, c_1) + \frac{1}{2}d(p, c_2)$.

Write $s = w_1 + w_2 = 1 - w_3 \in [0, 1]$ and $w_1 = s/2 + \delta$, $w_2 = s/2 - \delta$. By symmetry, assume $\delta \ge 0$ ($w_1 \ge w_2$). The three failure branches $f_j(w, c_1, c_2, u_3) \ge 0$ ($j \in \{1, 2, 3\}$) minimize $D(c_1, c_2)$ at $u_3 = a$ for $j \in \{1, 2\}$ and $u_3 = b_0$ for $j = 3$:
\begin{itemize}
\item On branch~$3$ ($w_1 c_1 + w_2 c_2 \le s b_0 - \epsilon$), testing the symmetric point $(c_3(s), c_3(s), b_0)$ with $c_3(s) := b_0 - \epsilon/s < p$ shows $J_3(w_1, w_2) \le d(p, c_3(s)) = J_3(s/2, s/2)$ for all $(w_1, w_2)$ summing to $s$, and $J_3(s/2, s/2)$ is strictly decreasing on $(1/8, 1]$.
\item On branch~$2$ ($(1 - w_2) c_2 - w_1 c_1 \ge \epsilon + (1 - s)a$), rewriting the left-hand side as $(1 - s/2)c_2 - (s/2)c_1 + \delta(c_2 - c_1)$ shows that for $s > s_0 := 1 - \epsilon/(p - a) \approx 0.86395$ (where the symmetric minimizer satisfies $c_2^{\mathrm{sym}}(s) > p > c_1^{\mathrm{sym}}(s)$), any $\delta > 0$ renders $(c_1^{\mathrm{sym}}(s), c_2^{\mathrm{sym}}(s), a)$ strictly failing and thus forces $J_2(w_1, w_2) < J_2(s/2, s/2)$ strictly (while for $s \le s_0$, $(p, p, a)$ already fails branch~$2$, giving $J_2 = 0$).
\item Along the symmetric ray $w_1 = w_2 = s/2$, $f_1(s/2, s/2, c_1, c_2, a) = (c_1 - a) - (s/2)(c_1 + c_2 - 2a) - \epsilon$ is non-increasing in $s$, so $J_1(s/2, s/2) = J_2(s/2, s/2)$ is strictly increasing on $[s_0, 1]$ from $0$ to $J_1(1/2, 1/2) \approx 0.03425 > J_3(1/2, 1/2) = d(0.835, 0.8) \approx 0.00401$.
\end{itemize}
Hence there is a unique global maximizer $w^* = (s^*/2, s^*/2, 1 - s^*) \approx (0.4598, 0.4598, 0.0805) \in \operatorname{ri}(\Delta_3)$ attaining $I = J_1(w^*) = J_2(w^*) = J_3(w^*) \approx 0.006131$ with $J_0 = 3 = d + 1$ active boundary minimizers whose covered coordinates lie strictly in $(a, b_0)^2$. Evaluating the gradient matrix $\Gamma \in \mathbb{R}^{3 \times 2}$ in free coordinates $(w_1, w_2)$ gives $\operatorname{rank}(\Gamma) = 2$ and unique normalized left null vector $r \approx (0.0624, 0.0624, 0.8752)^\top > 0$, directly realizing \textsc{BPC-F} and \textsc{SR} in $d = 2$.
\section{Extension to Compact Continuous Active Sets and Residual Variance}
\label{app:continuous}

Theorem~\ref{thm:main} assumes a finite active boundary set to express residual duality in finite-dimensional matrix form. Under partial offline coverage, however, a single covered projection $c$ can correspond to a continuous family of uncovered parameters $u$ sharing the same offline KL rate $I$. In this appendix, we extend Theorem~\ref{thm:main} to arbitrary compact continuous active sets and establish an exact variance criterion for strict positivity of the $\sqrt{L}$-scale leading constant.

\subsection{Semi-Infinite Information Program and Measure-Valued Duality}
\label{app:cont_semiinf}

Replace the finiteness clause of Assumption~\ref{assump:bpcf}(2) by the following compact continuous regularity condition (\textsc{BPC-C}): let $\mathcal{A} \subseteq \Pi_{\mathrm{det}} \times \Theta$ be the compact set of all branch-labeled closed minimizers $\alpha = (a, c, u)$ attaining $I_0 = \min_{\lambda \in \mathcal{B}_0(w^*)} D(c)$; at every $\alpha \in \mathcal{A}$, there exists a bidirectional direction $d_\alpha$ in the minimal face of $\Theta_{\mathrm{cov}}$ containing $c$ such that $\partial_c f_a(w^*, c, u)\,d_\alpha \neq 0$, and the facewise gradients $g_\alpha = -\mu_\alpha \nabla_w f_a(w^*, c, u)$ satisfy the first-order cusp $\min_{\alpha \in \mathcal{A}} g_\alpha^\top v \le -a_* \|v\|$ for all $v \in \mathcal{T}$. All other conditions of Section~\ref{sec:model} and Assumption~\ref{assump:bpcf} remain unchanged.

Let $\mathcal{O}_b$ be the finite alphabet of complete trajectories generated by the behavior policy $b$, with true probability vector $p_b \in \Delta(\mathcal{O}_b)$ and empirical count vector $N_n^b$ across $D_n$. For each $\alpha = (a, c, u) \in \mathcal{A}$, define the single-trajectory historical log-likelihood ratio vector $\ell_c \in \mathbb{R}^{|\mathcal{O}_b|}$ by $\ell_c(o) := \log[P_\theta^b(o)/P_{(c,u)}^b(o)]$, which depends only on the covered rows $c$. Along $n = \lfloor L/I + \kappa\sqrt{L} \rfloor$, the multivariate CLT yields
\begin{equation}
\label{eq:app_cont_clt}
\Xi_n := \frac{N_n^b - n p_b}{\sqrt{L}} \;\Rightarrow\; \Xi \sim \mathcal{N}\!\left(0,\, \frac{\operatorname{diag}(p_b) - p_b p_b^\top}{I}\right),
\qquad
G(c) := \langle \Xi, \ell_c \rangle.
\end{equation}
Thus all active points on the same covered fiber share an identical random historical fluctuation $G(c)$. Setting $K_\alpha(\omega) := D_\omega(\theta, (c, u))$ and $z(\alpha) := -\kappa I - G(c)$, define the semi-infinite signed program
\begin{equation}
\label{eq:app_cont_lp}
\mathcal{C}_{\mathcal{A}}(z) := \min_{t \ge 0,\,\omega \in \mathcal{M}(P),\, v \in \mathcal{T}} \big\{t : t K_\alpha(\omega) + g_\alpha^\top v \ge z(\alpha)\ \forall \alpha \in \mathcal{A}\big\},
\qquad
s_{\mathcal{A}}(z) := \min_{v \in \mathcal{T}} \sup_{\alpha \in \mathcal{A}} \big(z(\alpha) - g_\alpha^\top v\big),
\end{equation}
together with the set of normalized residual probability measures on $\mathcal{A}$:
\[
\mathcal{R}_{\mathcal{A}} := \left\{\mu \in \mathcal{P}(\mathcal{A}) : \int_{\mathcal{A}} g_\alpha\,d\mu(\alpha) \in \mathcal{T}^\circ\right\},
\qquad
d(\mu) := \max_{\omega \in \mathcal{M}(P)} \int_{\mathcal{A}} K_\alpha(\omega)\,d\mu(\alpha),
\qquad
\bar{d}_{\mathcal{A}} := \max_{\mu \in \mathcal{R}_{\mathcal{A}}} d(\mu).
\]

\begin{theorem}[Continuous-Active Critical Complexity and Residual Duality]
\label{thm:app_continuous}
Under Section~\ref{sec:model} and \textsc{BPC-C}, for every fixed $\kappa \in \mathbb{R}$ along $n = \lfloor L/I + \kappa\sqrt{L} \rfloor$ as $\delta \downarrow 0$, the optimal joint critical coefficient satisfies $c_J = \lim_{\delta \downarrow 0} T^*/\sqrt{L} = \mathbb{E}[\mathcal{C}_{\mathcal{A}}(z)]$ and is matched by \textsc{AS-U-MIR} (Algorithm~\ref{alg:as_u_mir}). Moreover, strong semi-infinite duality holds:
\begin{equation}
\label{eq:app_cont_dual}
s_{\mathcal{A}}(z) = \max_{\mu \in \mathcal{R}_{\mathcal{A}}} \int_{\mathcal{A}} z(\alpha)\,d\mu(\alpha),
\qquad
\mathcal{C}_{\mathcal{A}}(z) = \max_{\mu \in \mathcal{R}_{\mathcal{A}}} \frac{\big[\int_{\mathcal{A}} z(\alpha)\,d\mu(\alpha)\big]_+}{d(\mu)},
\end{equation}
with both maxima attained by finitely supported measures on $\mathcal{A}$. The optimal \textsc{AF} coefficient obeys $c_J \le c_{\mathrm{AF}} \le \mathbb{E}[[s_{\mathcal{A}}(z)]_+]/I$ (matched or improved by the locked variant), yielding $1 \le c_{\mathrm{AF}}/c_J \le \bar{d}_{\mathcal{A}}/I \le H\log(1/p_{\min})/I$ whenever $c_J > 0$.
\end{theorem}

\begin{proof}
\emph{Step 1: Uniform transport, strictification, and oracle convergence.}
The proof of Lemma~\ref{lem:app_face_kkt} applies verbatim to each $\alpha = (a, c, u) \in \mathcal{A}$, yielding $I_0 = I$, $f_a(w^*, c, u) = 0$, and $\mu_\alpha = (\nabla D(c)^\top d_\alpha)/(\nabla_c f_a(w^*, c, u)^\top d_\alpha) \ge 0$. For any $\alpha' = (a, c', u')$ sufficiently close to $\alpha$, the active polyhedral constraints of $\Theta_{\mathrm{cov}}$ at $c'$ form a subset of those at $c$, so $d_\alpha$ remains bidirectionally feasible at $c'$ with $\nabla_c f_a(w^*, c', u')^\top d_\alpha$ uniformly bounded away from zero; hence $\alpha \mapsto g_\alpha$ is continuous on $\mathcal{A}$. Covering compact $\mathcal{A}$ by finitely many such transport balls gives uniform forward-transport constants in \eqref{eq:app_transport_eq}--\eqref{eq:app_forward_transport}. Reverse transport (Lemma~\ref{lem:app_transport}(3)) and low-information strictification / cusp (Lemma~\ref{lem:app_strict_cusp}) rely solely on compactness of $\mathcal{A}$ and finiteness of $\Pi_{\mathrm{det}}$, so both remain valid with $\min_{\alpha \in \mathcal{A}}$ in place of $\min_{j \in [J_0]}$.

Define $z_L(\alpha) := (L - nI)/\sqrt{L} - \langle \Xi_n, \ell_c \rangle$. Fix $M > 0$ and restrict to $\{\|\Xi_n\| \le M\}$. By the same proof as Lemma~\ref{lem:app_wQ_loc}, optimizers $(w_Q, Q/\sqrt{L}, \omega_Q)$ of $Q$ and optimizers $(t^*, \omega^*, v^*)$ of $\mathcal{C}_{\mathcal{A}}(z_L)$ are uniformly bounded. Forward transport from every $\alpha \in \mathcal{A}$ to $w_Q$ with uniform $O_M(1)$ Taylor remainders gives $\mathcal{C}_{\mathcal{A}}(z_L) \le Q/\sqrt{L} + o_M(1)$. Conversely, applying an optimal $(t^*, \omega^*, v^*)$ of $\mathcal{C}_{\mathcal{A}}(z_L)$ at $w^\circ = w^* + a_L v^*$: if a sequence of strictly failing alternatives $\lambda_k \in \mathcal{B}(w_k^\circ)$ violated the evidence threshold by a fixed positive normalized margin, compactness extracts a limit $\alpha_0 \in \mathcal{A}$ along a fixed branch $a$, where reverse transport gives $n(D(c_k) - I) \ge \sqrt{L}\,g_{\alpha_0}^\top v_k^* + o(\sqrt{L})$ while historical-deviation and online-KL differences vanish as $o(\sqrt{L})$, contradicting feasibility of $(t^*, \omega^*, v^*)$ at $\alpha_0$. Repairing the $o_M(\sqrt{L})$ deficit with behavior policy $b$ yields $Q/\sqrt{L} \le \mathcal{C}_{\mathcal{A}}(z_L) + o_M(1)$. Since $\mathcal{C}_{\mathcal{A}}$ is $(1/I)$-Lipschitz in the supremum norm over $\mathcal{A}$ and both $Q/\sqrt{L}$ and $\mathcal{C}_{\mathcal{A}}(z_L)$ have uniformly bounded second moments, \eqref{eq:app_cont_clt} and uniform integrability give $\mathbb{E}_\theta[Q]/\sqrt{L} \to \mathbb{E}[\mathcal{C}_{\mathcal{A}}(z)]$.

Because the pre-fixed grid lower bound (Appendix~\ref{app:lower_bound}, Remark~\ref{rem:app_Q_tau}) and the \textsc{AS-U-MIR} upper bound (Appendix~\ref{app:algorithms}) operate over the full strict failure set $\mathcal{B}(w)$ using only low-information strictification and bounded second moments, both $\mathbb{E}_\theta[\tau] \ge \mathbb{E}_\theta[Q] - o(\sqrt{L})$ and $\mathbb{E}_\theta[\tau_J] \le \mathbb{E}_\theta[Q] + o(\sqrt{L})$ hold verbatim without assuming $|\mathcal{A}| < \infty$, establishing $c_J = \mathbb{E}[\mathcal{C}_{\mathcal{A}}(z)]$. Likewise, the uniform local score expansion gives $(L - M_n(w_{\mathrm{off}}))/\sqrt{L} = s_{\mathcal{A}}(z_L) + o_p(1)$ and $\limsup_{\delta \downarrow 0} \mathbb{E}_\theta[\tau_{\mathrm{AF}}]/\sqrt{L} \le \mathbb{E}[[s_{\mathcal{A}}(z)]_+]/I$.

\emph{Step 2: Semi-infinite strong duality via Carath\'eodory's theorem.}
Let $\{\omega^{(1)}, \dots, \omega^{(E)}\}$ be the extreme points of $\mathcal{M}(P)$. By compactness of the unit slice $\{v \in \mathcal{T} : \|v\| = 1\}$ and continuity of $g_\alpha$, there exists a finite witness subset $\mathcal{A}_0 \subset \mathcal{A}$ such that $\min_{\alpha \in \mathcal{A}_0} g_\alpha^\top v \le -(a_*/2)\|v\|$ for every $v \in \mathcal{T}$. Choose an increasing sequence of finite subsets $\mathcal{A}_0 \subseteq \mathcal{A}_1 \subseteq \mathcal{A}_2 \subseteq \dots \subset \mathcal{A}$ whose union is dense in $\mathcal{A}$, and let $\mathcal{C}_k(z)$ be the finite LP value of \eqref{eq:app_cont_lp} restricted to $\alpha \in \mathcal{A}_k$. Clearly $\mathcal{C}_1(z) \le \mathcal{C}_2(z) \le \dots \le \mathcal{C}_{\mathcal{A}}(z)$. Because every $\mathcal{A}_k$ contains $\mathcal{A}_0$ and $K_\alpha(\omega_b^P) = I$, the primal optimizers $(t_k, \omega_k, v_k)$ of $\mathcal{C}_k(z)$ are uniformly bounded; any subsequential limit $(t_\infty, \omega_\infty, v_\infty)$ satisfies the constraints on $\bigcup_k \mathcal{A}_k$ and hence, by continuity, on all of $\mathcal{A}$, proving $\mathcal{C}_k(z) \uparrow \mathcal{C}_{\mathcal{A}}(z)$.

By finite LP strong duality (Lemma~\ref{lem:app_local_lp}(2)), each $\mathcal{C}_k(z)$ equals $\int z\,d\nu_k$ for a finitely supported nonnegative measure $\nu_k$ on $\mathcal{A}_k$ satisfying $\int g_\alpha\,d\nu_k \in \mathcal{T}^\circ$ and $\int K_\alpha(\omega^{(e)})\,d\nu_k \le 1$ for all $e \in [E]$ (which forces total mass $\nu_k(\mathcal{A}) \le 1/I$). Consider the finite-dimensional aggregate vectors
\[
\psi(\alpha) := \big(K_\alpha(\omega^{(1)}), \dots, K_\alpha(\omega^{(E)}),\, g_\alpha,\, z(\alpha),\, 1\big) \in \mathbb{R}^{E + d + 2}.
\]
Because $\alpha \mapsto \psi(\alpha)$ is continuous on compact $\mathcal{A}$, the set $\mathcal{S} := \operatorname{conv}\{\psi(\alpha) : \alpha \in \mathcal{A}\}$ is compact, and every $\int \psi\,d\nu_k$ lies in the compact set $[0, 1/I] \cdot \mathcal{S}$. Passing to a convergent subsequence yields a limit in $[0, 1/I]\cdot \mathcal{S}$, which by Carath\'eodory's theorem is represented as $\int \psi\,d\nu^*$ for a nonnegative measure $\nu^*$ supported on at most $E + d + 3$ points of $\mathcal{A}$ satisfying $\int g_\alpha\,d\nu^* \in \mathcal{T}^\circ$, $\int K_\alpha(\omega)\,d\nu^* \le 1$ for all $\omega \in \mathcal{M}(P)$, and $\int z\,d\nu^* = \mathcal{C}_{\mathcal{A}}(z)$. Weak duality guarantees $\int z\,d\nu \le \mathcal{C}_{\mathcal{A}}(z)$ for every dual-feasible measure $\nu$; normalizing any nonzero $\nu$ into $\mathcal{R}_{\mathcal{A}}$ establishes the second identity in \eqref{eq:app_cont_dual}. The identical finite-approximation and Carath\'eodory argument (with fixed total mass $1$) yields the first identity in \eqref{eq:app_cont_dual} and the pointwise comparison $[s_{\mathcal{A}}(z)]_+/\bar{d}_{\mathcal{A}} \le \mathcal{C}_{\mathcal{A}}(z) \le [s_{\mathcal{A}}(z)]_+/I$.
\end{proof}

\subsection{Low-Information Fibers and Exact Residual-Variance Criterion}
\label{app:cont_var}

\paragraph{Vertex reduction for offline fibers.}
Because transition rows are independent across stages, states, and actions, the failure function $f_a(w, c, u) = V_{(c,u)}(a) - V_{(c,u)}(w) - \epsilon$ is multilinear across the uncovered transition rows $(u_\iota)_{\iota \in \mathcal{U}}$ (affine in each row $u_\iota$ individually, though not jointly affine across stages). Let $\mathcal{V}_{\mathrm{unc}} := \prod_{\iota \in \mathcal{U}} \operatorname{ext}(\Theta_\iota)$ be the finite vertex set of the product polytope $\Theta_{\mathrm{unc}} = \prod_{\iota \in \mathcal{U}} \Theta_\iota$. Expressing each row $u_\iota \in \Theta_\iota$ as a convex combination $u_\iota = \sum_{v_\iota \in \operatorname{ext}(\Theta_\iota)} q_{\iota, v_\iota} v_\iota$ and forming the product interpolation weights $Q_u(v) := \prod_{\iota \in \mathcal{U}} q_{\iota, v_\iota}$ ($v = (v_\iota) \in \mathcal{V}_{\mathrm{unc}}$) yields the exact multilinear expansion
\[
f_a(w, c, u) = \sum_{v \in \mathcal{V}_{\mathrm{unc}}} Q_u(v)\, f_a(w, c, v)
\qquad (\forall w \in \mathcal{W},\; c \in \Theta_{\mathrm{cov}}),
\]
where $Q_u \in \Delta(\mathcal{V}_{\mathrm{unc}})$ depends only on $u$. Fixing $(w, c)$, $\max_{u \in \Theta_{\mathrm{unc}}} f_a(w, c, u)$ is therefore attained on $\mathcal{V}_{\mathrm{unc}}$, and if $f_a(w^*, c, v) \le 0$ for all $v \in \mathcal{V}_{\mathrm{unc}}$, then any point $u \in \Theta_{\mathrm{unc}}$ on the active fiber ($f_a(w^*, c, u) = 0$) must have $Q_u$ supported strictly on the active vertex subset $\mathcal{V}_{\mathrm{act}}(a, c) := \{v \in \mathcal{V}_{\mathrm{unc}} : f_a(w^*, c, v) = 0\}$. Differentiating the product expansion in $(c, w)$ at $(w^*, c)$ and projecting onto the minimal covered face subspace $E_c$ (Lemma~\ref{lem:app_kkt}), suppose every $v \in \mathcal{V}_{\mathrm{act}}(a, c)$ satisfies covered-face transversality with positive multiplier $\mu_v > 0$ (which implies $\operatorname{proj}_{E_c}\nabla D(c) \neq 0$). Then every $u$ on the active fiber satisfies
\[
\operatorname{proj}_{E_c}\nabla_c f_a(w^*, c, u)
= \sum_{v \in \mathcal{V}_{\mathrm{act}}(a,c)} Q_u(v)\, \operatorname{proj}_{E_c}\nabla_c f_a(w^*, c, v)
= \left(\sum_{v \in \mathcal{V}_{\mathrm{act}}(a,c)} \frac{Q_u(v)}{\mu_v}\right) \operatorname{proj}_{E_c}\nabla D(c) \neq 0,
\]
confirming covered-face transversality along $d_{(a,c,u)} := \operatorname{proj}_{E_c}\nabla D(c) \in E_c$ with multiplier $\mu_{(a,c,u)} = \bigl(\sum_{v} Q_u(v)/\mu_v\bigr)^{-1} > 0$ and evidence gradient
\[
g_{(a,c,u)} = -\mu_{(a,c,u)}\nabla_w f_a(w^*, c, u)
= \frac{\sum_{v \in \mathcal{V}_{\mathrm{act}}(a,c)} (Q_u(v)/\mu_v)\, g_{(a,c,v)}}{\sum_{v \in \mathcal{V}_{\mathrm{act}}(a,c)} Q_u(v)/\mu_v}.
\]
Because $g_{(a,c,u)}$ lies in the convex hull of $\{g_{(a,c,v)} : v \in \mathcal{V}_{\mathrm{act}}(a,c)\}$, covered-face transversality and the first-order cusp can be verified directly on the active fiber vertices (while online trajectory KL remains nonlinear in $u$ and retains the full fiber $\mathcal{A}$ in \eqref{eq:app_cont_prog}).

\paragraph{Exact criterion for positive $\sqrt{L}$-scale cost.}
Let $\mathcal{D}_{\mathcal{A}}$ denote the set of dual-feasible nonnegative measures $\nu$ on $\mathcal{A}$ satisfying $\int K_\alpha(\omega)\,d\nu \le 1$ for all $\omega \in \mathcal{M}(P)$ and $\int g_\alpha\,d\nu \in \mathcal{T}^\circ$. For each $\nu \in \mathcal{D}_{\mathcal{A}}$, define its residual historical variance
\begin{equation}
\label{eq:app_res_var}
\sigma_\nu^2 := \frac{1}{I}\operatorname{Var}_{O \sim P_\theta^b}\!\left(\int_{\mathcal{A}} \ell_c(O)\,d\nu(\alpha)\right).
\end{equation}
By Theorem~\ref{thm:app_continuous}, $\mathcal{C}_{\mathcal{A}}(z) = \max_{\nu \in \mathcal{D}_{\mathcal{A}}} \int z\,d\nu$. At $\kappa = 0$ ($z = -G$),
\begin{equation}
\label{eq:app_var_crit}
\mathbb{E}\big[\mathcal{C}_{\mathcal{A}}(-G)\big] > 0
\qquad\Longleftrightarrow\qquad
\exists\, \nu \in \mathcal{D}_{\mathcal{A}}:\ \sigma_\nu^2 > 0.
\end{equation}
Indeed, if $\sigma_\nu^2 > 0$ for some $\nu \in \mathcal{D}_{\mathcal{A}}$, then $0 \in \mathcal{D}_{\mathcal{A}}$ gives $\mathcal{C}_{\mathcal{A}}(-G) \ge [-\int G\,d\nu]_+$, whose expectation is $\sigma_\nu/\sqrt{2\pi} > 0$. Conversely, if $\sigma_\nu^2 = 0$ for all $\nu \in \mathcal{D}_{\mathcal{A}}$, then $\int G\,d\nu = 0$ a.s.\ for every $\nu$ in the separable dual set, so $\mathcal{C}_{\mathcal{A}}(-G) = 0$ a.s. More generally, for any fixed $\kappa \in \mathbb{R}$, Jensen's inequality gives $\mathbb{E}[\mathcal{C}_{\mathcal{A}}(-\kappa I - G)] \ge \mathcal{C}_{\mathcal{A}}(-\kappa I\mathbf{1})$, with strict inequality if and only if $\sigma_\nu^2 > 0$ for at least one $\nu \in \mathcal{D}_{\mathcal{A}}$ (either an optimal mean-problem dual measure has positive variance, creating a strict Jensen gap against $0 \in \mathcal{D}_{\mathcal{A}}$, or another dual measure with positive variance exceeds the deterministic optimum with positive probability). Historical statistical noise thus generates a $\sqrt{L}$-scale online cost precisely along residual directions with positive variance.

\section{Additional Numerical Verification and Implementation Details}
\label{app:exp_details}

This appendix documents the implementation of our numerical suite and presents mechanism-level diagnostics and twin-environment controls complementing Section~\ref{sec:experiments} ($21{,}000$ additional trajectories beyond the $34{,}500$ runs in Figure~\ref{fig:experiments}, for $55{,}500$ trajectories in total on the minimal separation family, with $0$ empirical PAC errors throughout).

\subsection{Exact Certificate Verification and Baseline Implementation}
\label{app:exp_impl}

\begin{figure*}[t]
\centering
\includegraphics[width=\textwidth]{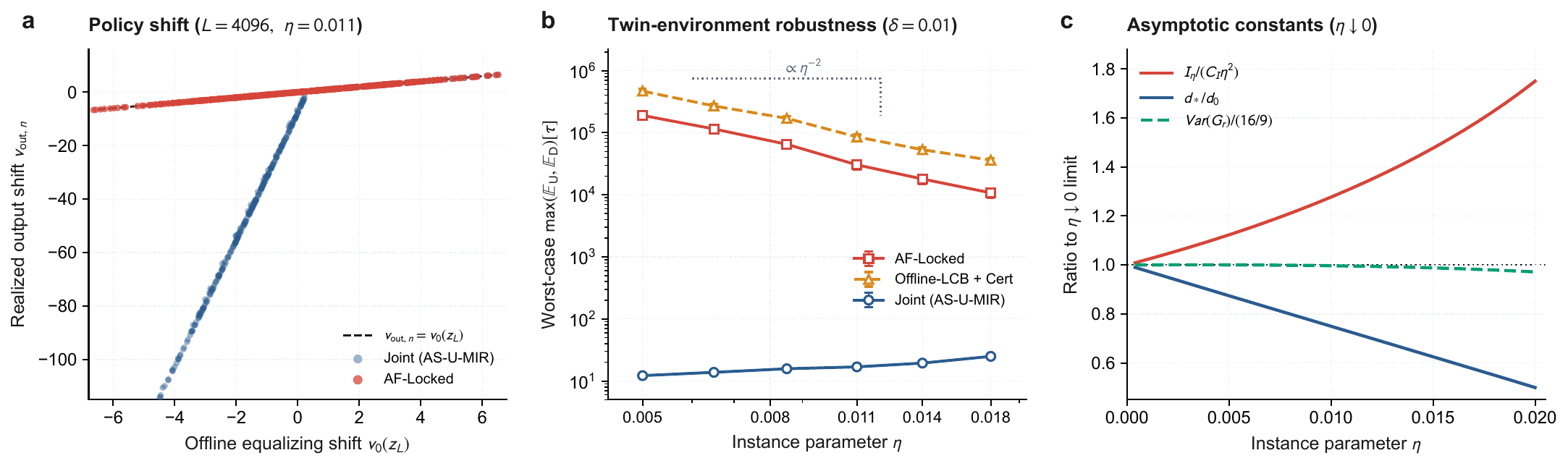}
\caption{Mechanism diagnostics and twin-environment robustness on $\Theta = [1/10, 9/10]^2$, $\epsilon = 1/10$. \textbf{(a)}~Realized output shift $v_{\mathrm{out},n} = n(\widehat{w} - w^*)/\sqrt{L}$ versus the offline equalizing shift $v_0(z_L)$ across $500$ paired runs at $L = 4096$, $\eta = 0.011$: \textsc{AF-Locked} collapses tightly onto the equalization line $v_{\mathrm{out},n} = v_0(z_L)$, whereas \textsc{Joint} shifts actively downward to leverage action~$2$. \textbf{(b)}~Worst-case twin-environment cost $\max(\mathbb{E}_{\mathrm{U}}, \mathbb{E}_{\mathrm{D}})[\tau]$ at $\delta = 0.01$ ($500$ paired runs per environment and $\eta$; 95\% CIs): both decoupled rules diverge as $\Theta(\eta^{-2})$, while \textsc{Joint} stays below $25$ episodes. \textbf{(c)}~Exact analytical ratios $I_\eta/(C_I\eta^2)$, $d_*/d_0$, and $\operatorname{Var}(r^\top G)/(16/9)$ converging to $1$ as $\eta \downarrow 0$ (Appendix~\ref{app:separation}).}
\label{fig:app_diagnostics}
\end{figure*}

\paragraph{Budgets, checkpoints, and relation to Algorithm~\ref{alg:as_u_mir}.}
In Algorithm~\ref{alg:as_u_mir}, the asymptotic main-phase cap $M = 2m + \lceil L\log(L+e)\rceil$ is chosen for $L \to \infty$ (ensuring $M \gg \sqrt{L\log L}$); at small fixed confidence such as $\delta = 0.01$ ($L = \ln 100 \approx 4.61$), $M = 16$ would trigger fallback before revealing the main-phase $\Theta(\eta^{-2})$ certification bottleneck. By Lemma~\ref{lem:app_pac_safety}, however, the full-sample $\operatorname{Beta}(1,1)$ mixture certificate \eqref{eq:main_cert} at $B = L + \log 2$ plus fresh fallback remains globally $(\epsilon,\delta)$-PAC for \emph{any} pre-specified deterministic cap $M_{\mathrm{emp}}$. Accordingly, our numerical suite executes pilot-free adaptive schedules under the pre-specified experimental cap and per-action fresh fallback budget
\[
M_{\mathrm{emp}} = s_{\mathrm{cap}}\left\lceil \frac{20 L}{I} + 5000 \right\rceil,
\qquad
m_f = \left\lceil \frac{2(L + \log 8)}{\epsilon^2} \right\rceil + 1,
\]
where $I$ is the configuration's analytic offline rate (used solely as a simulation horizon cap and never entering the stopping certificate or sampling rules), and triggering fallback executes $m_f$ fresh episodes per route ($2 m_f$ total; e.g., $m_f = 1{,}338$, $2 m_f = 2{,}676$ at $\delta = 0.01, \epsilon = 0.1$) and outputs the higher empirical-mean pure route (ties broken to route~$1$). Crucially, \textsc{Joint} achieves $0.0\%$ fallback across the entire $85{,}500$-trajectory suite, and \textsc{AF-Locked} achieves $0.0\%$ fallback across every run in Figure~\ref{fig:experiments}a--c, Table~\ref{tab:convergence}, Table~\ref{tab:twin_L1024}, and environment~U of Figure~\ref{fig:app_diagnostics}b; thus their reported trajectories are completely invariant to replacing $M_{\mathrm{emp}}$ with any larger $I$-independent constant cap. Whenever suboptimal locked baselines do hit $M_{\mathrm{emp}}$ (small-$L$ \textsc{AF-Repeat}, or locked policies that are strictly $\epsilon$-suboptimal in twin environment~D), triggering the $2m_f$ fresh fallback preserves $0$ empirical PAC errors while conservatively truncating main-phase stalls. We set $s_{\mathrm{cap}} = 1$ with checkpoints every $5$ episodes in Figures~\ref{fig:experiments}a--b (a conservative speedup whose $\le 4$-episode quantization slightly penalizes short-horizon \textsc{Joint}), $s_{\mathrm{cap}} = 4$ with per-episode checkpoints in Figure~\ref{fig:experiments}c, Figure~\ref{fig:app_diagnostics}a--b, Table~\ref{tab:twin_L1024}, and Table~\ref{tab:horizon_emp}, and $s_{\mathrm{cap}} = 1$ with per-episode checkpoints in Table~\ref{tab:pilot_ablation} (always checking \eqref{eq:main_cert} at $t = 0$ and upon reaching $M_{\mathrm{emp}}$).

\paragraph{Implemented sampling rules.}
All reported methods share the exact same certificate threshold $B = L + \log 2$ (verified via 128-bit MPFR directed-rounding lower bounds), cap $M_{\mathrm{emp}}$, and fallback $m_f$, with sampling rules matched to each problem's geometry:
\begin{itemize}
\item \textbf{\textsc{Joint} (pilot-free optimistic weighted-KL + \eqref{eq:main_cert}):} Because free policy shifts linearize the optimal exploration rate over $\mathcal{M}(P)$ (attained at extreme routes), at each checkpoint \textsc{Joint} selects $w \in \mathcal{W}$ maximizing the full-sample certificate score \eqref{eq:main_cert}, computes local branch weights from the two-sided certificate slopes at $w$, evaluates optimistic weighted KL rates for both routes using empirical confidence-interval endpoints, and plays the higher-rate route (splitting $1/2$ on ties) until the next checkpoint.
\item \textbf{\textsc{AF-Locked} and \textsc{Offline-LCB+Cert}:} Lock their respective offline recommendations ($w_{\mathrm{off}}$ and a pessimistic offline lower-confidence policy computed from $D_n$) prior to online interaction. Because locking $w$ requires balancing both failure branches simultaneously, they share an adaptive minimax mixture rule: at each checkpoint, choose the route-$1$ probability $x \in [0, 1]$ minimizing the larger across the two failure branches of (remaining evidence deficit $\div$ optimistic mixture KL rate), comparing $x \in \{0, 0.5, 1\}$ and any interior branch-intersection point.
\item \textbf{\textsc{AF-Repeat}, \textsc{Uniform+Joint Cert}, \textsc{Fixed Menu}, and \textsc{Joint+Alternating Pilot}:} \textsc{AF-Repeat} locks $w_{\mathrm{off}}$ and plays route~$1$ exclusively; \textsc{Uniform+Joint Cert} samples both routes with probability $1/2$ under the \textsc{Joint} certificate; \textsc{Fixed Menu} uses the \textsc{Joint} sampler but restricts certification to $w \in \{0, 0.5, 1\}$; and \textsc{Joint+Alternating Pilot} prepends Algorithm~\ref{alg:as_u_mir}'s alternating pilot before adaptive sampling (evaluated in Table~\ref{tab:pilot_ablation}).
\end{itemize}

\subsection{Policy-Shift Diagnostics, Twin Controls, and Additional Ablations}
\label{app:exp_diag}

\paragraph{Direct verification of \textsc{AF} equalization (Figure~\ref{fig:app_diagnostics}a).}
On the $500$ paired runs at $L = 4096$, $\eta = 0.011$ ($n = 1{,}712{,}561$), we compute the theoretical offline equalizing shift $v_0(z_L)$ from each realized historical success count $S_n^{\mathrm{off}}$ and compare it with the realized output shift $v_{\mathrm{out},n} = n(\widehat{w} - w^*)/\sqrt{L}$. Confirming Lemma~\ref{lem:app_af_equalize} (\eqref{eq:app_vout_equalize}), \textsc{AF-Locked} (and identically \textsc{AF-Repeat}) adheres tightly to the $45^\circ$ equalization line with $v_{\mathrm{out},n} - v_0(z_L) = -0.0031 \pm 0.0040$ (mean $\pm$ SD; maximum absolute deviation $0.0242$). By contrast, whenever the historical log leaves a positive residual deficit, \textsc{Joint} actively shifts downward (mean $v_{\mathrm{out},n} = -28.99$, mean deviation $-28.96 \pm 35.98$) to trade negative-branch slack against positive-branch information from action~$2$.

\paragraph{Twin-environment robustness (Figure~\ref{fig:app_diagnostics}b and Table~\ref{tab:twin_L1024}).}
To confirm that the decoupling penalty does not rely on the unknown action~$2$ being superior to action~$1$ (Corollary~\ref{cor:twin_offline}), we pair each instance $\theta_{\eta,\mathrm{U}} = (p_\eta, b_0 - \eta^2)$ with a twin environment $\theta_{\eta,\mathrm{D}} = (p_\eta, a + \eta^2)$ sharing the \emph{identical} offline distribution on action~$1$ (and identical offline logs per repeat) while flipping the unobserved arm~$2$ to the opposite boundary. Across the $\delta = 0.01$ sweep in Figure~\ref{fig:app_diagnostics}b ($18{,}000$ trajectories), worst-case cost $\max(\mathbb{E}_{\mathrm{U}}, \mathbb{E}_{\mathrm{D}})[\tau]$ for \textsc{Joint} decreases from $24.95 \pm 0.66$ ($\eta = 0.018$) to $12.22 \pm 0.25$ ($\eta = 0.005$, with $0.0\%$ fallback in both U and D), whereas \textsc{AF-Locked} climbs from $10{,}748.9 \pm 958.9$ to $190{,}006.3 \pm 13{,}778.9$ ($15{,}554\times$, with $0.0\%$ fallback in U and $10.6\%$--$14.4\%$ fallback in D, where $5.6\%$--$7.2\%$ of locked $w_{\mathrm{off}}$ are strictly $\epsilon$-suboptimal under~D) and \textsc{Offline-LCB+Cert} climbs from $36{,}071.1 \pm 1{,}498.5$ to $468{,}451.2 \pm 19{,}245.7$ ($38{,}347\times$, triggering $45.0\%$--$53.6\%$ fallback in~D, where $40.0\%$--$47.6\%$ of locked policies are $\epsilon$-suboptimal).

Table~\ref{tab:twin_L1024} reports the complementary high-confidence twin control at $L = 1024$, $\eta = 0.011$ ($3{,}000$ trajectories, $0.0\%$ fallback and $0$ PAC errors across every method and environment). In environment~D, where $d_* = 1.721$ gives $c_J = 0.31$, \textsc{Joint} achieves $0.36 \pm 0.02$ normalized episodes (closely matching theory), whereas \textsc{AF-Locked} requires $471.8 \pm 24.5$ and \textsc{Offline-LCB+Cert} requires $2{,}209.5 \pm 155.5$; in worst-case cost $\max(\mathbb{E}_{\mathrm{U}}, \mathbb{E}_{\mathrm{D}})[\tau]/\sqrt{L}$, \textsc{AF-Locked} and \textsc{Offline-LCB+Cert} incur $59.5\times$ and $278.6\times$ the cost of \textsc{Joint}, respectively. Finally, Figure~\ref{fig:app_diagnostics}c plots the exact closed-form ratios from Appendix~\ref{app:separation}, verifying that $I_\eta/(C_I\eta^2)$, $d_*/d_0$, and $\operatorname{Var}(r^\top G)/(16/9)$ all converge smoothly to $1$ as $\eta \downarrow 0$.

\begin{table}[t]
\centering
\caption{High-confidence twin-environment control at $\eta = 0.011$, $L = 1024$, $n = 428{,}140$ ($500$ paired runs per environment; $3{,}000$ trajectories total). Values report normalized online episodes $\tau/\sqrt{L}$ (mean $\pm$ SE, median, and 90th percentile). Empirical PAC error is $0$ and fallback rate is $0.0\%$ across all rows.}
\label{tab:twin_L1024}
\vspace{3pt}
\begin{tabular}{llccccc}
\toprule
Env. & Method & Mean $\pm$ SE & Median & P90 & Theory ($c_J$ / $c_{\mathrm{AF}}$) & Worst-Case Ratio \\
\midrule
U ($q = 0.8999$) & \textsc{Joint} & $7.93 \pm 0.38$ & $3.88$ & $19.19$ & $14.57$ & $1.0\times$ \\
                 & \textsc{AF-Locked} & $437.74 \pm 21.77$ & $352.27$ & $1122.97$ & $221.9$ & --- \\
                 & \textsc{Offline-LCB+Cert} & $414.48 \pm 19.98$ & $357.66$ & $1047.80$ & --- & --- \\
\midrule
D ($q = 0.1001$) & \textsc{Joint} & $0.36 \pm 0.02$ & $0.09$ & $1.09$ & $0.31$ & --- \\
                 & \textsc{AF-Locked} & $471.80 \pm 24.53$ & $376.61$ & $1282.02$ & $221.9$ & $59.5\times$ \\
                 & \textsc{Offline-LCB+Cert} & $2209.48 \pm 155.52$ & $0.09$ & $6932.64$ & --- & $278.6\times$ \\
\bottomrule
\end{tabular}
\end{table}

\paragraph{Multi-step horizon amplification and pilot/menu ablations (Tables~\ref{tab:horizon_emp}--\ref{tab:pilot_ablation}).}
Beyond the $55{,}500$ trajectories on the minimal two-arm family, we run $30{,}000$ additional certified trajectories ($85{,}500$ total, with $0$ empirical PAC errors throughout). First, Table~\ref{tab:horizon_emp} evaluates the multi-step chain family of Theorem~\ref{thm:sharpness}(2) ($H = 2m + 1 \in \{3, 5, 9, 13, 17, 21\}$, $\epsilon = 0.22$, $p \approx 0.5925$, $q_i = 0.9$, fixed offline rate $I \approx 0.0071$, $n = 648$, $\delta = 0.01$; $12{,}000$ runs). As $H$ increases, \textsc{Joint} drops from $5.75$ to $0.98$ episodes ($0.0\%$ fallback), closely halved relative to \textsc{Uniform+Joint Cert} ($11.41$ to $1.98$, $0.0\%$ fallback), whereas \textsc{AF-Locked} and \textsc{Offline-LCB+Cert} surge from $1.8\times 10^3$ to $2.9\times 10^4$ episodes ($29{,}213\times$ over \textsc{Joint} at $H = 21$; fallback at most $0.6\%$ and $2.0\%$, respectively), reflecting both the $\Theta(H)$ asymptotic rate gap and the growing finite-sample coding cost along route~$2$. Second, Table~\ref{tab:pilot_ablation} isolates the effect of Algorithm~\ref{alg:as_u_mir}'s alternating pilot and continuous policy simplex on a symmetric boundary instance ($\epsilon = 0.25$, $p = q = 0.5$, $I \approx 0.1438$, $L \in [5, 240]$, $1{,}000$ paired runs per $L$; $18{,}000$ runs, $0.0\%$ fallback everywhere). Prepending the alternating pilot adds at most $1.15\%$ to mean episodes over \textsc{Pilot-Free Joint} across all $L$, confirming that the pilot-free practical schedule tracks the piloted variant closely, whereas restricting certification to a discrete \textsc{Fixed Menu} $\{0, 0.5, 1\}$ inflates cost by $2.26\times$ to $4.07\times$.

\begin{table}[t]
\centering
\caption{Fixed-$I$ multi-step chain horizon sweep ($H = 2m+1$, $\epsilon = 0.22$, $I \approx 0.0071$, $n = 648$, $\delta = 0.01$; $500$ paired runs per $H$, $12{,}000$ trajectories total, $0$ PAC errors). Values report mean online episodes $\pm$ SE; Ratio is \textsc{AF-Locked}/\textsc{Joint}.}
\label{tab:horizon_emp}
\vspace{3pt}
\begin{tabular}{lccccc}
\toprule
Horizon $H$ ($m$) & \textsc{Joint} & \textsc{Uniform+Joint Cert} & \textsc{AF-Locked} & \textsc{Offline-LCB+Cert} & Ratio \\
\midrule
$3$ ($1$)   & $5.75 \pm 0.08$ & $11.41 \pm 0.21$ & $1{,}794.3 \pm 47.0$  & $1{,}755.1 \pm 48.7$  & $312\times$ \\
$5$ ($2$)   & $3.37 \pm 0.04$ & $6.84 \pm 0.15$  & $3{,}843.0 \pm 94.8$  & $3{,}761.4 \pm 99.3$  & $1{,}141\times$ \\
$9$ ($4$)   & $2.05 \pm 0.02$ & $4.03 \pm 0.09$  & $8{,}875.9 \pm 204.5$ & $8{,}825.8 \pm 219.3$ & $4{,}334\times$ \\
$13$ ($6$)  & $1.36 \pm 0.02$ & $2.67 \pm 0.08$  & $14{,}247.3 \pm 302.7$ & $14{,}332.7 \pm 351.0$ & $10{,}445\times$ \\
$17$ ($8$)  & $1.06 \pm 0.01$ & $2.28 \pm 0.08$  & $22{,}141.6 \pm 489.8$ & $22{,}603.7 \pm 565.3$ & $20{,}810\times$ \\
$21$ ($10$) & $0.98 \pm 0.01$ & $1.98 \pm 0.06$  & $28{,}687.2 \pm 613.2$ & $28{,}836.5 \pm 658.3$ & $29{,}213\times$ \\
\bottomrule
\end{tabular}
\end{table}

\begin{table}[t]
\centering
\caption{Alternating-pilot and discrete-menu ablation ($\epsilon = 0.25$, $p = q = 0.5$, $I \approx 0.1438$; $1{,}000$ paired runs per $L$, $18{,}000$ trajectories total, $0$ PAC errors and $0.0\%$ fallback across all rows). Values report mean online episodes $\pm$ SE.}
\label{tab:pilot_ablation}
\vspace{3pt}
\begin{tabular}{cccccc}
\toprule
$L$ & \textsc{Pilot-Free Joint} & \textsc{Joint+Alt.\ Pilot} & Pilot Overhead & \textsc{Fixed Menu} & Menu / Pilot-Free \\
\midrule
$5$   & $18.20 \pm 0.28$ & $18.41 \pm 0.28$ & $+1.15\%$ & $41.20 \pm 0.48$  & $2.26\times$ \\
$15$  & $24.75 \pm 0.27$ & $24.96 \pm 0.27$ & $+0.84\%$ & $63.75 \pm 0.87$  & $2.58\times$ \\
$30$  & $28.36 \pm 0.28$ & $28.62 \pm 0.29$ & $+0.92\%$ & $82.85 \pm 1.29$  & $2.92\times$ \\
$60$  & $32.58 \pm 0.28$ & $32.90 \pm 0.29$ & $+0.99\%$ & $104.28 \pm 1.72$ & $3.20\times$ \\
$120$ & $36.79 \pm 0.30$ & $37.19 \pm 0.31$ & $+1.09\%$ & $135.68 \pm 2.33$ & $3.69\times$ \\
$240$ & $41.88 \pm 0.31$ & $42.30 \pm 0.31$ & $+0.99\%$ & $170.42 \pm 3.03$ & $4.07\times$ \\
\bottomrule
\end{tabular}
\end{table}

\section{Scope, Open Directions, and Literature Audit}
\label{app:limitations}

\subsection{Asymptotic Regime and Offline Scaling}
\label{app:lim_asymp}

Theorems~\ref{thm:main} and~\ref{thm:sharpness} characterize the instance-dependent expected \emph{additional online} episode complexity in the fixed-instance high-confidence limit $\delta \downarrow 0$ along $n = \lfloor L/I + \kappa\sqrt{L} \rfloor$. In Theorem~\ref{thm:sharpness}, the sharpness limits ($\eta \downarrow 0$ for $\Theta(1/I)$ divergence and $m \to \infty$ for $\Theta(H)$ amplification) are sequential limits taken after $\delta \downarrow 0$ at each fixed instance, capturing how the exact critical constants scale across the problem class rather than uniform asymptotics along drifting sequences $\eta = \eta(L)$. Along the $\eta \downarrow 0$ family, $I_\eta \sim C_I \eta^2$ implies that the critical free offline budget scales as $n = \Theta(L/\eta^2)$, reflecting our objective of minimizing paid online interaction when historical logs are available at zero marginal cost. Under general multi-residual geometries ($|\mathcal{R}| > 1$), Theorem~\ref{thm:main}(2) establishes the universal ceiling $1 \le c_{\mathrm{AF}}/c_J \le \bar{d}/I \le H\log(1/p_{\min})/I$, while exact equality $c_{\mathrm{AF}} = m_\kappa/d_{\mathrm{bal}}$ is established under \textsc{SR} (Theorem~\ref{thm:main}(3)); characterizing exact multi-residual \textsc{AF} constants when $\mathcal{V}(z)$ is set-valued is a natural analytical extension.

\subsection{Regularity Assumptions, Statistical Oracles, and Future Directions}
\label{app:lim_model}

To isolate exact information-theoretic constants in general partially covered tabular MDPs, our framework assumes known rewards, a known common support with positive lower bound $p_{\min} > 0$, and the covered-face regularity and first-order cusp condition (\textsc{BPC-F} / \textsc{BPC-C}). Removing $p_{\min} > 0$ (unknown support boundaries) or analyzing non-unique / flat offline optima where the cusp vanishes requires higher-order local expansions beyond the $\sqrt{L}$ regime and remains an open theoretical direction.

On the algorithmic side, \textsc{AS-U-MIR} and its locked variant (Algorithm~\ref{alg:as_u_mir}) establish statistical attainability of the exact critical limits without requiring prior knowledge of $(\theta, I, \kappa)$ or minimum state reachability, using finite-horizon optimistic Bellman recursion for pilot exploration and fallback alongside exact certification \eqref{eq:main_cert} and occupancy-flow planning \eqref{eq:plan_oracle} oracles. While exact interval certification is directly tractable in low-dimensional compact boxes (Appendix~\ref{app:exp_details}), developing polynomial-time approximation oracles for high-dimensional continuous alternative sets and sharpening sub-leading $o_\theta(\sqrt{L})$ excess-cost remainders are promising directions for future algorithmic work.

\subsection{Theorem-Level Literature Audit}
\label{app:lim_lit}

To position Theorems~\ref{thm:main}--\ref{thm:sharpness} and Proposition~\ref{prop:upper} precisely relative to the closest literature on hybrid pure exploration and multi-answer identification, Table~\ref{tab:lit_audit} provides a theorem-level comparison across four uniform criteria: (i)~exact expected critical-window complexity under realized free offline logs, (ii)~continuous randomized policy recommendations, (iii)~partial or zero offline coverage in episodic MDPs, and (iv)~exact comparison against the realized-score \textsc{AF} class.

\begin{table}[t]
\centering
\caption{Theorem-level positioning relative to the closest literature on offline-aided bandits, hybrid RL, and multi-answer pure exploration.}
\label{tab:lit_audit}
\vspace{3pt}
\small
\begin{tabular}{p{2.9cm}p{3.4cm}p{9.1cm}}
\toprule
Reference & Inspected Theorems & Relationship to Theorems~\ref{thm:main}--\ref{thm:sharpness} \\
\midrule
\cite{agrawal2023optimal} & \S2, Thms.~2.1--2.2, Thm.~3.1, Thm.~3.3 \& Eq.~(8) & Establishes first-order $\Theta(L)$ optimal online sample complexity for unique best-arm identification with same-source offline logs (allowing unbalanced or zero offline counts) via joint offline--online KL allocation. Because unique best-arm identification has no continuous recommendation tangent cone, it does not capture zero-cost evidence reallocation, residual duality, or the \textsc{AF} decoupling price. \\
\midrule
\cite{wagenmaker2023leveraging} & Defs.~4.1--4.2, Thms.~1--2, App.~F.1 Thm.~5 & Formulates online exploration compensating for incomplete offline coverage in $\epsilon$-optimal RL via minimax lower bounds (Thm.~1), up-to-constant high-probability upper bounds (Thm.~2), and expected lower bounds under known dynamics / exact identification (Thm.~5). Our results complement this minimax coverage framework with exact instance-dependent $\sqrt{L}$-scale constants and the decoupling penalty at the certification boundary. \\
\midrule
\cite{poiani2026pure} & \S2, \S3.2 Thm.~2, \S5.1 Thm.~3 & Establishes joint answer--allocation information design and first-order matching for pure-online multiple/infinite-answer bandits (extending \cite{degenne2019pure}) at the $\Theta(L)$ scale, without realized stochastic offline deficits, covered-face boundary transport, or the \textsc{AF} decoupling comparison. \\
\midrule
 \cite{bandyopadhyay2025optimal} & STCS~2025 symposium abstract & Studies zero-additional-sample thresholds, boundary statistical noise, GLR challenges, and top-two algorithms in offline-assisted unique-arm BAI. Our work addresses a distinct continuous-recommendation regime in partially covered MDPs, characterizing residual-direction duality, the universal decoupling ceiling $\bar{d}/I \le H\log(1/p_{\min})/I$, and its dual sharpness in $1/I$ and $H$. \\
\bottomrule
\end{tabular}

\end{table}

\end{document}